\documentclass[10pt,letterpaper]{article}
\usepackage[T1]{fontenc}
\usepackage[utf8]{inputenc}
\usepackage{iclr_preprint,times}
\usepackage{amsmath,amssymb,amsthm,mathtools}
\usepackage{graphicx,booktabs,longtable,array,calc,multirow}
\usepackage{adjustbox,needspace,float,wrapfig}
\usepackage{tikz,subcaption}
\usepackage{natbib}
\setcitestyle{authoryear,round,citesep={;},aysep={,},yysep={;}}
\usepackage[hidelinks,pdfencoding=unicode]{hyperref}
\hypersetup{
  pdftitle={Fisher-Informed Neural Operators for PDE-Constrained Inversion},
  pdfauthor={Jeongjin (Jayjay) Park, Grant Bruer, Huseyin Tuna Erdinc, Richard Rex Arockiasamy, Nisha Chandramoorthy, Felix J. Herrmann}
}

\DeclareMathOperator*{\argmin}{arg\,min}

\newtheorem{theorem}{Theorem}
\newtheorem{corollary}{Corollary}
\newtheorem{proposition}{Proposition}
\newtheorem{lemma}{Lemma}
\newcommand{\R}{\mathbb R}
\newcommand{\E}{\mathbb E}
\newcommand{\op}{\mathrm{op}}
\newcommand{\nn}{\mathrm{nn}}

\title{Fisher-Informed Neural Operators for PDE-Constrained Inversion}
\author{\bfseries Jeongjin (Jayjay) Park\textsuperscript{1},\quad Grant Bruer\textsuperscript{1},\quad Huseyin Tuna Erdinc\textsuperscript{1} \\[2pt]
        \bfseries Richard Rex Arockiasamy\textsuperscript{2},\quad Nisha Chandramoorthy\textsuperscript{3},\quad Felix J. Herrmann\textsuperscript{1} \\[5pt]
        \normalfont\small \textsuperscript{1}Georgia Institute of Technology\qquad
        \textsuperscript{2}Terra AI\qquad
        \textsuperscript{3}University of Chicago}
\date{}

\begin{document}
\addtocontents{toc}{\protect\setcounter{tocdepth}{-1}}
\maketitle

\begin{abstract}
Scientific inverse problems often require repeated evaluations of high-dimensional PDE forward models, motivating neural surrogates as efficient alternatives to accurate numerical solvers. However, even when a surrogate closely approximates a numerical solver in $L^2$, using it as the forward model can yield highly inaccurate parameter estimates. Here, we study gradient-based minimization of observation error for parameter inversion and propose training neural surrogates using the leading eigenvectors of an amortized Fisher information matrix. The resulting Fisher-informed Neural Operator (FINO) is a derivative-informed neural operator that learns the forward model Jacobian only along directions relevant to maximum likelihood optimization. For computational efficiency, FINO uses randomized SVD to obtain an amortized set of Fisher-information eigenvectors. Our theoretical analysis relates Fisher directions to maximum-likelihood estimate recovery and characterizes how the effective rank of the inverse problem Jacobian enters through spectral truncation and conditioning.
{
We evaluate FINO across seven inverse problems spanning
Darcy flow, Navier--Stokes at different Reynolds numbers,
Burgers at multiple grid resolutions, and seismic imaging.
The results highlight the value of derivative supervision at
high effective Fisher rank, where inverse sensitivity spans
many parameter directions. On Navier--Stokes at $Re=100$,
FINO reduces mean parameter RMSE by $42.8\%$ relative to
FNO trained only with $L^2$ and achieves lower RMSE than all five baselines. Controlled spectral decay experiments support this mechanism, while training set sweeps show that informative supervision
directions enable better recovery from fewer training examples.
The seismic study demonstrates sparse directional supervision
on $256\times256$ velocity fields. The additional offline cost
can be spread across repeated inversions.
}

\end{abstract}

\section{Introduction}

PDE-constrained inverse problems infer physical parameters from
noisy indirect measurements. Neural operators can amortize the
repeated forward PDE solves that inversion requires, but accurate prediction of the solution field (forward) does not necessarily imply accurate parameter recovery: a gradient-based inverse method also depends on the surrogate's sensitivity to its input. This distinction matters especially when many parameter perturbations are weakly observed. The question is therefore not only how accurately a surrogate
predicts the field, but also which parameter derivatives it must learn when derivative labels are costly.

\begin{figure}
    \centering
\includegraphics[width=1\linewidth]{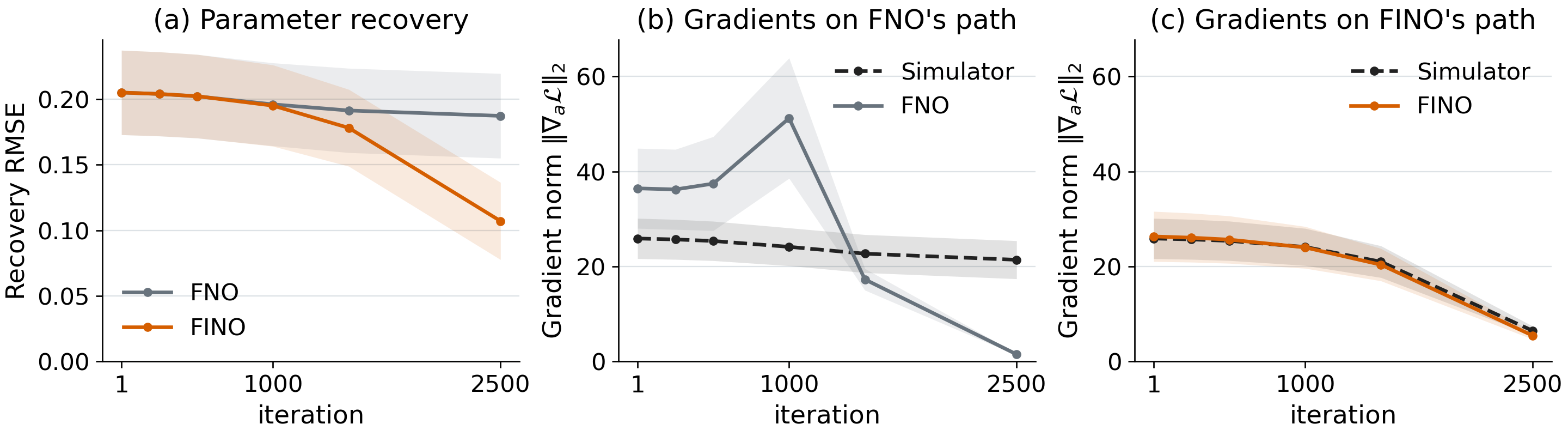}
\caption{\textbf{Similar forward accuracy, different inverse behavior.} FNO and FINO have nearly identical Navier--Stokes test relative $L^2$ error (Table~\ref{tab:main-results}), yet FINO attains lower recovery RMSE (a).  Panels (b) and (c) follow each surrogate's own inverse trajectory and evaluate, at the same saved iterates, the likelihood-gradient norm under the surrogate (solid) and under the simulator (dashed). FNO's gradient norm vanishes while the simulator's remains large, so FNO stalls at a point that is not stationary for the true likelihood (b); FINO's gradient norm tracks the simulator's throughout (c). Lines show means over 100 targets; bands denote one standard deviation.}
\label{fig:main-motivation}
    \label{fig:ns-inverse-trajectories}
\vspace{-1.0\baselineskip}
\end{figure}

Derivative-informed surrogates improve sensitivity accuracy by augmenting value fitting with selected Jacobian information \citep{czarnecki2017sobolev,dino,dedeep,difno}. Existing methods use several dimensionality reduction and sensitivity geometries. FINO derives its supervision geometry from the downstream observation likelihood. Full-field sensitivity measures how strongly a parameter perturbation changes the complete solution, whereas likelihood-informed sensitivity measures its effect after observation and noise weighting \citep{lis,cui2021datafree,cao2025dino}. Physics-informed operators offer a complementary approach: they constrain predicted solutions using the governing PDE \citep{raissi2019pinn, li2024physics}. However, neither low field error nor a small PDE residual identifies
which input derivatives control the accuracy of the resulting
maximum-likelihood estimate. Figure~\ref{fig:main-motivation} illustrates this: comparable forward error can still yield substantially different inverse solutions.

 We propose Fisher-informed neural operators (FINO), which use an amortized Fisher basis to allocate full-field directional derivative labels. Fisher information plays two distinct roles. First, its leading eigenvectors determine \emph{which} parameter directions receive the limited derivative-supervision budget. Second, the decay of its eigenvalues indicates \emph{how broadly}
observation-relevant sensitivity is distributed and, consequently, how
many directions may benefit from supervision. The Fisher subspace
serves only to allocate labels: FINO retains the full parameter-to-field map. This separation preserves a reusable full-field representation while adapting derivative supervision to the
observation model. Thus, FINO repurposes likelihood-informed geometry from dimension reduction to observation-aware derivative supervision.

\textbf{Contributions.}
\begin{itemize}
\item We introduce Fisher-Informed Neural Operators: a type of derivative-informed neural operator that is trained with directional derivatives of the Jacobian along a matrix-free amortized Fisher basis.
\item {We derive recovery bounds for maximum-likelihood inversion in terms of surrogate forward and derivative errors in the Fisher subspace. Under affine assumptions, we establish conditions when we can exactly recover the MLE, quantify errors from finite sample Fisher subspace estimation, and extend the analysis to full-dimensional parameter recovery. We also provide a conditional local recovery bound for nonlinear inversion.}

\item We separate the directional and spectral roles of Fisher information: its eigenvectors select where derivatives are supervised, while its eigenvalues weight how errors in those directions affect likelihood-gradient accuracy. A controlled
    spectral-decay experiment supports this distinction.
\item { We demonstrate recovery gains on Navier--Stokes (both 2D and 3D) and Burgers, whose spectra suggest high effective Fisher rank. Comparisons on Navier--Stokes and Darcy show that nearly matched forward validation $L^2$ errors ($\pm 0.2\%$ difference) can yield different inversion accuracy. We also demonstrate improved velocity recovery in high-dimensional
seismic image-domain inversion using only 64 supervised derivative
directions.}
\item { We assess direction selection through random-subspace ablations, Fisher-basis estimation through sampling-budget studies, and local alignment and gradient accuracy along inversion trajectories.}

\end{itemize}

\section{Preliminaries}
\label{sec:preliminaries}

\subsection{Observation model and maximum likelihood}

Let $\boldsymbol a\in\mathbb R^{d_{\rm in}}$ denote the parameter vector optimized during inversion, expressed in the chosen computational coordinates, and let $\mu$ denote its reference distribution used for training and basis construction. Let $\boldsymbol m_0$ be a fixed reference physical-parameter field and let $\boldsymbol L$ be a fixed linear map from these coordinates to physical-parameter perturbations. The corresponding physical parameter field is $\boldsymbol m(\boldsymbol a):= \boldsymbol m_0+\boldsymbol L\boldsymbol a.$ If $\mathcal F_{\rm phys}$ denotes the PDE solution operator, we define the parameter-to-field map $\mathcal F(\boldsymbol a) := \mathcal F_{\rm phys}\!\left(\boldsymbol m(\boldsymbol a)\right),$ whose output is the full discretized solution field. For a native physical parameterization, $\boldsymbol L=\boldsymbol I$. For a whitened Gaussian parameterization, $\boldsymbol a\sim\mu=\mathcal N(\boldsymbol 0, \boldsymbol I)$; consequently, the induced physical parameter satisfies $ \boldsymbol m\sim \mathcal N\!\left(\boldsymbol m_0, \boldsymbol L\boldsymbol  L^\top\right) $. Let $\boldsymbol a^\star$ denote the unknown true parameter coordinates, $\mathcal R$ the observation operator, and $\boldsymbol\Sigma_{\rm obs}\succ0$ the observation-noise covariance. With $\boldsymbol\epsilon\sim \mathcal N(\boldsymbol 0,\boldsymbol\Sigma_{\rm obs})$, the observed data are $\boldsymbol d_{\rm obs} = \mathcal R\mathcal F(\boldsymbol a^\star) +\boldsymbol\epsilon.$ Up to an additive constant, the negative log-likelihood is
\begin{equation}
\mathcal L(\boldsymbol a;\boldsymbol d_{\rm obs})
=
\frac12
\left\|
\boldsymbol\Sigma_{\rm obs}^{-1/2}
\left(
\mathcal R\mathcal F(\boldsymbol a)
-\boldsymbol d_{\rm obs}
\right)
\right\|_2^2.
\label{eq:mle}
\end{equation}

\subsection{Sensitivity metrics and Fisher information}
\label{sec:sensitivity-metrics}

\begin{figure}
    \centering
    \includegraphics[width=1\linewidth]{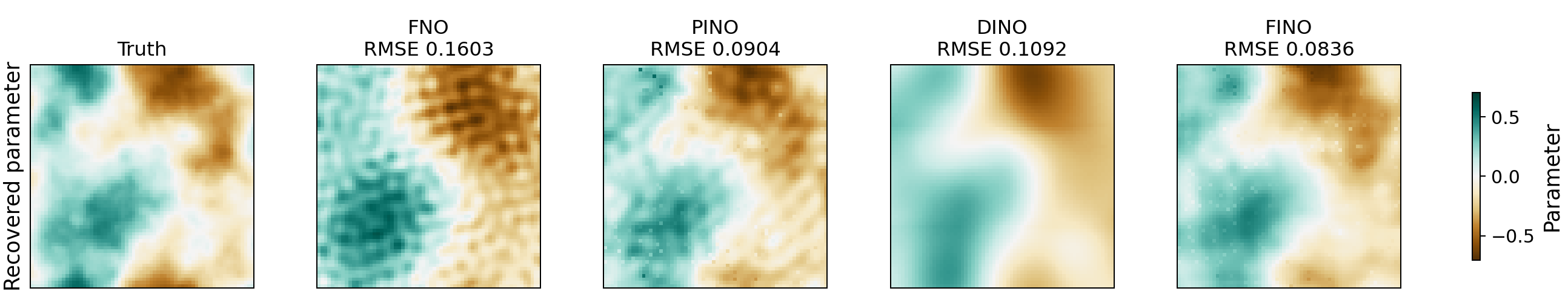}
    \caption{\textbf{Navier--Stokes parameter recovery.} FNO and FINO are evaluated under the same inversion setting and differ
by less than $0.2\%$ in validation $L^2$ error. FINO reduces mean RMSE of parameter error by $42.8\%$ relative to FNO (Table~\ref{tab:main-results}). Titles report parameter RMSE for this representative target;
Table~\ref{tab:main-results} reports aggregate results over
100 paired targets.}
    \label{fig:ns-model}
\vspace{-1.0\baselineskip}
\end{figure}

The likelihood~\eqref{eq:mle} weights observed changes by their noise
precision, so directions that strongly perturb the full solution field
need not be most informative for inversion. Define
$
\boldsymbol J_{\mathcal F}(\boldsymbol a)
:=D_{\boldsymbol a}\mathcal F(\boldsymbol a),
\:
\widetilde{\boldsymbol J}(\boldsymbol a)
:=
\boldsymbol\Sigma_{\rm obs}^{-1/2}
\mathcal R\boldsymbol J_{\mathcal F}(\boldsymbol a),
$
where $D_{\boldsymbol a}$ denotes differentiation with respect to the
parameter coordinates. For a direction $\delta \boldsymbol a\in\R^{d_{\rm in}}$,
$\boldsymbol L\delta \boldsymbol a$ is the corresponding physical-parameter
perturbation,
$\boldsymbol J_{\mathcal F}(\boldsymbol a)\delta\boldsymbol a$ is its
first-order full-field effect, and
$\widetilde{\boldsymbol J}(\boldsymbol a)\delta \boldsymbol a$ is its noise-whitened observed effect. Writing $\boldsymbol r(\boldsymbol a)
:=
\boldsymbol\Sigma_{\rm obs}^{-1/2}
\bigl(
\mathcal R\mathcal F(\boldsymbol a)-\boldsymbol d_{\rm obs}
\bigr),$
the likelihood gradient is
$\nabla_{\boldsymbol a}\mathcal L
=
\widetilde{\boldsymbol J}(\boldsymbol a)^\top
\boldsymbol r(\boldsymbol a).$ Under the additive Gaussian observation model above, let
$
\boldsymbol y\mid\boldsymbol a
\sim
\mathcal N\!\left(
\mathcal R\mathcal F(\boldsymbol a),
\boldsymbol\Sigma_{\rm obs}
\right),
$
where $\boldsymbol d_{\rm obs}$ is one realization. The pointwise
Fisher information is then
\[
\boldsymbol H_{\rm F}(\boldsymbol a)
:=
\E_{\boldsymbol y\mid\boldsymbol a}
\!\left[
\nabla_{\boldsymbol a}\log p(\boldsymbol y\mid\boldsymbol a)
\nabla_{\boldsymbol a}\log p(\boldsymbol y\mid\boldsymbol a)^\top
\right]
=
\widetilde{\boldsymbol J}(\boldsymbol a)^\top
\widetilde{\boldsymbol J}(\boldsymbol a).
\]

For an output mass or quadrature matrix
$\boldsymbol M_{\rm out}\succ0$, define
\begin{equation}
\begin{aligned}
\boldsymbol H_{\rm field}
:=
\E_{\boldsymbol a\sim\mu}
\!\left[
\boldsymbol J_{\mathcal F}(\boldsymbol a)^\top
\boldsymbol M_{\rm out}
\boldsymbol J_{\mathcal F}(\boldsymbol a)
\right], \:
\bar{\boldsymbol H}_{\rm F}
:=
\E_{\boldsymbol a\sim\mu}
[\boldsymbol H_{\rm F}(\boldsymbol a)]
=
\E_{\boldsymbol a\sim\mu}
\!\left[
\widetilde{\boldsymbol J}(\boldsymbol a)^\top
\widetilde{\boldsymbol J}(\boldsymbol a)
\right].
\end{aligned}
\label{eq:metrics}
\end{equation}
The subscripts $\mathrm{field}$ and $\mathrm F$ distinguish
full-field and Fisher sensitivity. Unlike $\boldsymbol H_{\rm field}$, $\bar{\boldsymbol H}_{\rm F}$ assigns zero weight to perturbations invisible to the sensors and downweights noisy measurements. Thus, $\bar{\boldsymbol H}_{\rm F}$ is the Fisher information averaged over the reference parameter distribution $\mu$. Only
the outer expectation over $\boldsymbol a\sim\mu$ is approximated by sampling. Because
$\bar{\boldsymbol H}_{\rm F}$ depends on the forward model,
acquisition, noise, and $\mu$, but not on a realized dataset, it can be constructed offline and reused.

Both quantities in~\eqref{eq:metrics} are Jacobian second-moment
matrices; $\bar{\boldsymbol H}_{\rm F}$ applies this construction to the noise-whitened observation map. When related metrics are used as dimension-reduction basis \citep{dedeep,lis}, FINO uses this
geometry to allocate full-output directional derivative labels and analyzes their effect on parameter recovery. If $\boldsymbol\Sigma_{\rm obs}\succ0$, whitening preserves rank:
\[
\operatorname{rank}\boldsymbol H_{\rm F}(\boldsymbol a)
=
\operatorname{rank}\widetilde{\boldsymbol J}(\boldsymbol a)
=
\operatorname{rank}\!\left(
\mathcal R\boldsymbol J_{\mathcal F}(\boldsymbol a)
\right)
\leq
\min\!\left\{
\operatorname{rank}\boldsymbol J_{\mathcal F}(\boldsymbol a),
\operatorname{rank}\mathcal R
\right\}.
\]
Thus, Fisher rank counts observation-visible parameter effects, whereas its eigenvalues measure their noise-weighted strength. Figure~\ref{fig:mechanism} and Appendix
Figure~\ref{fig:app-full-vs-fisher} visualize the two metrics.
Appendix~\ref{app:selection-example} gives an illustrative, rather
than universal, two-mode example in which field-sensitive supervision
lowers forward error while Fisher-directed supervision lowers inverse
error. Appendices~\ref{app:notation},
\ref{app:output-metrics}, \ref{app:sensitivity-constructions}, and
\ref{app:field-measurement} provide notation, discretization details,
connections to related subspaces, and rank bounds; Section
\ref{sec:rank-inverse-space} connects the spectrum to inversion
uncertainty.

\section{Fisher-informed derivative supervision}
\label{sec:fino}

FINO uses the amortized Fisher basis only to select derivative labels,
not to reduce the operator or inverse search space. Equations~\eqref{eq:metrics}--\eqref{eq:fino-loss} assume that the
operator-input and inversion coordinates coincide;
Appendix~\ref{par:darcy-parameterization} describes the Darcy setting,
where supervision uses ambient field-space directions and inversion
uses a separate parameterization.

\subsection{Matrix-free basis and derivative targets}
\label{sec:matrix-free}

To select directions for derivative supervision without forming the
full Jacobian or Fisher information matrix (FIM), we estimate the leading Fisher subspace using random observation-space probes and vector--Jacobian products (VJP). Choose a supervision rank $m$, draw independent inputs for basis constructions $\boldsymbol a_i\overset{\mathrm{iid}}{\sim}\mu$, $i=1,\ldots,M$, and use $\ell$ independent observation-space probes per input, with $M\ell\geq m$. For each $i$, draw $\boldsymbol Z_i\in\R^{d_{\rm obs}\times\ell}$ with independent $\mathcal N(0,1)$ entries and form:
\begin{equation}
\boldsymbol Q_i
:=
\widetilde{\boldsymbol J}(\boldsymbol a_i)^\top\boldsymbol Z_i
=
\boldsymbol J_{\mathcal F}(\boldsymbol a_i)^\top
\mathcal R^\top
\boldsymbol\Sigma_{\rm obs}^{-1/2}\boldsymbol Z_i,
\qquad
\boldsymbol Q
:=
\frac{1}{\sqrt{M\ell}}
[\boldsymbol Q_1\;\cdots\;\boldsymbol Q_M].
\label{eq:fisher-score-sketch}
\end{equation}
Since
$\E[\boldsymbol Z_i\boldsymbol Z_i^\top/\ell]=\boldsymbol I$,
$\widehat{\boldsymbol H}_{\rm F}:=\boldsymbol Q\boldsymbol Q^\top$
is an unbiased Monte Carlo estimator of
$\bar{\boldsymbol H}_{\rm F}$. Its leading $m$ eigenvectors are the
leading left singular vectors of $\boldsymbol Q$, denoted
$\hat{\boldsymbol V}_m\in\R^{d_{\rm in}\times m}$, with
$\hat{\boldsymbol V}_m^\top\hat{\boldsymbol V}_m=\boldsymbol I_m$.

Each column of $\boldsymbol Q_i$ is computed by one VJP with cotangent
$\mathcal R^\top
\boldsymbol\Sigma_{\rm obs}^{-1/2}\boldsymbol z$.
Thus, basis acquisition forms neither a full Jacobian nor the
$d_{\rm in}\times d_{\rm in}$ Fisher matrix. The construction requires samples from
$\mu$, not its density, and the Gaussian probes are algorithmic rather
than an assumption on $\mu$.
Appendix~\ref{app:fisher-acquisition} derives the estimator and gives its computation and storage costs.

For a training input $\boldsymbol a_n \overset{\mathrm{iid}}{\sim}\mu$, $n = 1, \ldots N$, let $\boldsymbol m_n=\boldsymbol m_0+\boldsymbol L\boldsymbol a_n$. Its
directional derivative target is
\begin{equation}
\boldsymbol T_n
:=
\boldsymbol J_{\mathcal F}(\boldsymbol a_n)\hat{\boldsymbol V}_m
=
D_{\boldsymbol m}\mathcal F_{\rm phys}(\boldsymbol m_n)
\bigl(\boldsymbol L\hat{\boldsymbol V}_m\bigr)
\in\R^{d_{\rm out}\times m}.
\label{eq:directional-targets}
\end{equation}
The columns of $\boldsymbol T_n$ are full-dimensional output responses along the selected physical directions
$\boldsymbol L\hat{\boldsymbol V}_m$. These directions are formed once and reused across training inputs. Here $M\ell$ is the number of VJP probe directions used to construct the basis, whereas $m$ is the number of JVP derivative targets generated at each labeled training input. { Derivative labels separately use $N_Lm$ JVPs and $O(N_Ld_{\rm out}m)$ entries, when full Jacobians cost $O(N_Ld_{\rm out}d_{\rm in})$.
These counts do not imply wall-clock speedups over baselines. Appendix~\ref{rev:app:fisher-estimation} analyzes how independent input draws ($M$) and probing budgets ($l$) affect estimation of the amortized Fisher matrix.\par}

\subsection{FINO training objective}
\label{sec:loss}

Having computed the Fisher-selected derivative targets in
Section~\ref{sec:matrix-free}, we train FINO to match both the
simulator's forward outputs and its directional derivatives.
Let $\boldsymbol J_{\mathcal F,\nn}
:=D_{\boldsymbol a}\mathcal F_{\nn}$. For training pairs
$(\boldsymbol a_n,\boldsymbol u_n)$, with
$\boldsymbol u_n=\mathcal F(\boldsymbol a_n)$, let
$\mathcal I_D\subseteq\{1,\ldots,N\}$ contain the $N_L$ inputs
with derivative targets. We minimize
\begin{equation}
\mathcal L_{\rm train}
=
\frac{1}{N}\sum_{n=1}^{N}
\frac{\|\mathcal F_{\nn}(\boldsymbol a_n)-\boldsymbol u_n\|_2^2}
     {\|\boldsymbol u_n\|_2^2}
+
\frac{\lambda_{\rm der}}{N_L}
\sum_{n\in\mathcal I_D}
\left\|
\boldsymbol J_{\mathcal F,\nn}(\boldsymbol a_n)
\hat{\boldsymbol V}_m-\boldsymbol T_n
\right\|_{\mathrm F}^2,
\label{eq:fino-loss}
\end{equation}
where $\lambda_{\rm der}>0$ controls the derivative-loss weight.
The first term measures mean squared relative forward-prediction
error. The second averages, over derivative-labeled inputs, the summed squared errors along the $m$ selected directions. When prior work like DINO applies value and full Jacobian losses to a reduced input--output map, FINO retains full-output JVP targets and selects only the input directions receiving derivative supervision. Appendix~\ref{app:protocol}
specifies the normalization used to set $\lambda_{\rm der}$. We assume $\|\boldsymbol u_n\|_2>0$ for every training input.

\section{Theory: recovery in measurement-supported directions}
\label{sec:theory}

The analysis addresses three questions. First, which
$r$-dimensional parameter subspace is best conditioned by the
observations? Second, how do surrogate forward and derivative errors within that subspace affect parameter recovery? Third, how do the Fisher eigenvectors, eigenvalues, and amortized-to-local subspace alignment determine the value of derivative supervision?
Sections~\ref{sec:rank-inverse-space} and
\ref{sec:recovery-error} address the first two questions, while
Section~\ref{sec:fisher-roles} separates the directional, spectral, and transfer roles of Fisher information.

\subsection{Inverse-space stability}
\label{sec:rank-inverse-space}

We begin with least-squares inversion using the numerical simulator in the affine setting, restricted to an $r$-dimensional Fisher subspace. Let the observed map have constant whitened Jacobian
$\widetilde{\boldsymbol J}$, with Fisher eigenvalues
$\lambda_1\geq\cdots\geq\lambda_{d_{\rm in}}\geq0$. Let
$\boldsymbol V\in\R^{d_{\rm in}\times r}$ contain the leading orthonormal eigenvectors, where $\lambda_r>0$. For a reference
$\boldsymbol a_{\rm ref}$, define the restricted MLE by
$$
\widehat{\boldsymbol a}_{\rm MLE}
=\boldsymbol a_{\rm ref}+\boldsymbol V\widehat{\boldsymbol z}_{\rm MLE},
\qquad
\widehat{\boldsymbol z}_{\rm MLE}
:=\argmin_{\boldsymbol z\in\R^r}
\mathcal L(\boldsymbol a_{\rm ref}+\boldsymbol V\boldsymbol z).
$$
Among all parameter subspaces of dimension $r$, the following
proposition identifies the one that minimizes the largest variance due to measurement noise in the restricted estimate.

\begin{proposition}[Minimum worst case variance in restricted inversion]
\label{prop:fisher-stability-subspace}
For $1\leq r\leq\operatorname{rank}\widetilde{\boldsymbol J}$,
\[
\max_{\dim(\mathcal S)=r}
\min_{\substack{\boldsymbol v\in\mathcal S\\\|\boldsymbol v\|_2=1}}
\|\widetilde{\boldsymbol J}\boldsymbol v\|_2^2
=\lambda_r,
\]
attained by $\mathcal S=\operatorname{range}\boldsymbol V$. Equivalently, under Gaussian observation noise, the leading Fisher
subspace minimizes the largest directional variance of the restricted
estimate, which equals $\lambda_r^{-1}$.
\end{proposition}

Thus, $\sqrt{\lambda_r}$ is the weakest retained observed sensitivity. Appendix~\ref{app:stability-proof} proves the proposition, and Appendix~\ref{app:rank-selection} discusses variance and spectral energy based choices of $r$.

\begin{wrapfigure}{r}{0.5\textwidth}
    \centering
    \vspace{-1\baselineskip}
    \includegraphics[
        width=0.98\linewidth
    ]{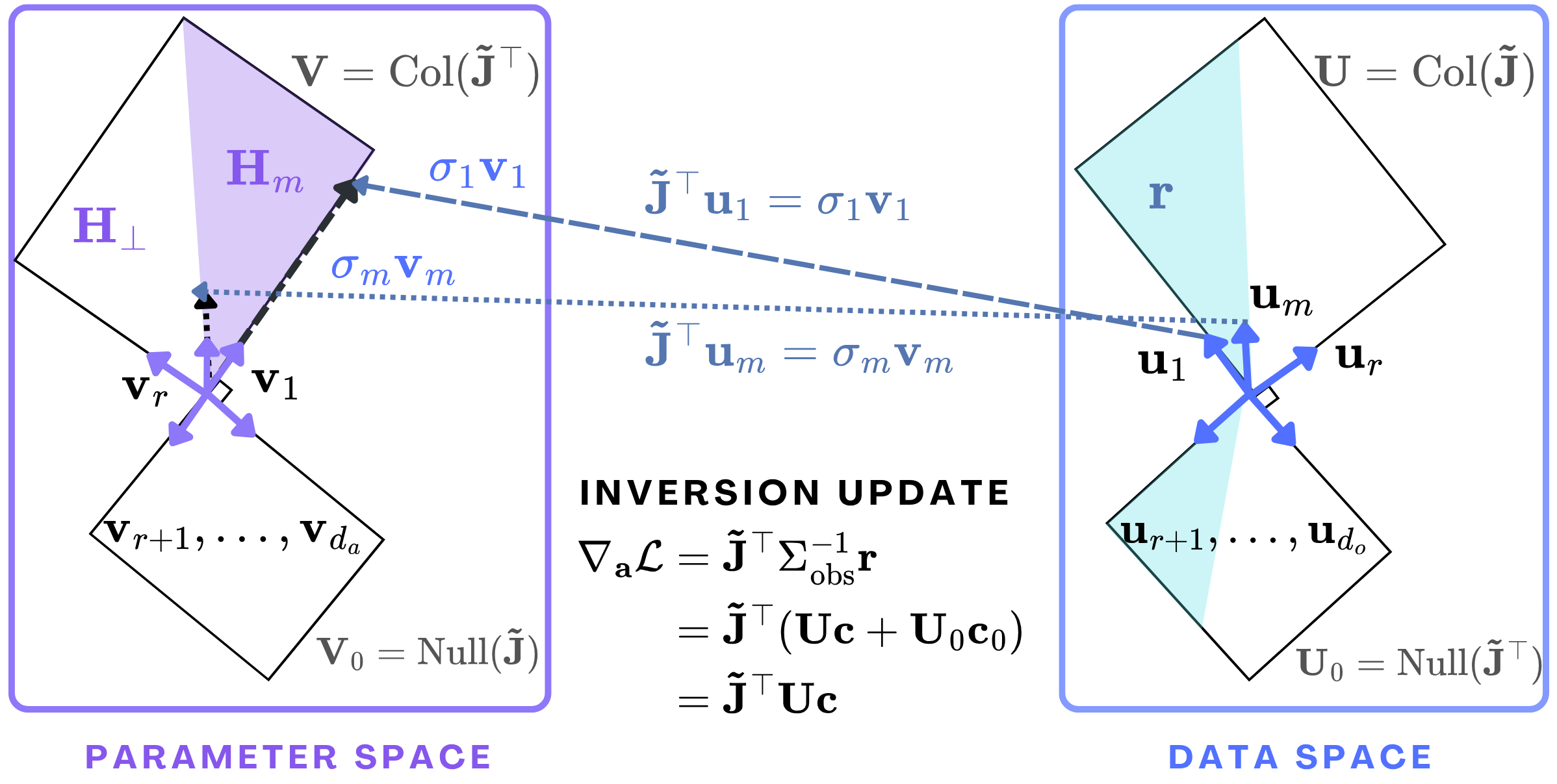}
    \caption{
    \textbf{Only measurement-supported directions drive a local inverse update.} For the noise-whitened Jacobian $\widetilde{\boldsymbol J}=\boldsymbol U\boldsymbol\Sigma\boldsymbol V^\top$, each observable data direction $\boldsymbol u_i$ maps to $\boldsymbol v_i$ with strength $\sigma_i$. Residual components in $\operatorname{Null}(\widetilde{\boldsymbol J}^{\top})$ do not enter $\nabla_{\boldsymbol a}\mathcal L=\widetilde{\boldsymbol J}^{\top} \boldsymbol r$; parameter directions in $\operatorname{Null}(\widetilde{\boldsymbol J})$ are locally unidentifiable.
    The shaded space contains the leading Fisher directions.
    }
    \label{fig:inverse-geometry}
    \vspace{-7\baselineskip}
\end{wrapfigure}

\subsection{Recovery error}
\label{sec:recovery-error}

Let
$\boldsymbol Q:=\boldsymbol I-\boldsymbol V\boldsymbol V^\top$,
$\boldsymbol t_{\rm trunc}:=\boldsymbol Q
(\boldsymbol a^\star-\boldsymbol a_{\rm ref})$, and
$\boldsymbol\xi:=\boldsymbol\Sigma_{\rm obs}^{-1/2}\boldsymbol\epsilon$.
Write $\widehat{\boldsymbol a}:=\widehat{\boldsymbol a}_{\rm MLE}$ and
$\widehat{\boldsymbol a}_{\nn}:=\widehat{\boldsymbol a}_{\rm MLE,\nn}$
for simulator and surrogate MLEs on the same restricted space. Define
\[
\begin{aligned}
\widetilde{\boldsymbol J}_{\nn}
&:=\boldsymbol\Sigma_{\rm obs}^{-1/2}\mathcal R
D_{\boldsymbol a}\mathcal F_{\nn},
\\
\varepsilon_{\rm sim}&:=\|\boldsymbol r(\widehat{\boldsymbol a})\|_2,
\\
\varepsilon_{\rm nn,forward}
&:=\|\boldsymbol\Sigma_{\rm obs}^{-1/2}\mathcal R
(\mathcal F_{\nn}-\mathcal F)(\widehat{\boldsymbol a})\|_2,\\
\varepsilon_{\rm nn,Fisher}
&:=\|[\widetilde{\boldsymbol J}_{\nn}
-\widetilde{\boldsymbol J}](\widehat{\boldsymbol a})\boldsymbol V\|_{\op}.
\end{aligned}
\]

\begin{theorem}[Recovery within and beyond a Fisher subspace]
\label{thm:restricted-fisher-recovery}
Assume that the simulator's observed map is affine and $\lambda_r>0$.

\textbf{(i) Restricted simulator.}
The restricted simulator MLE is unique and
\begin{equation}
\|\widehat{\boldsymbol a}-\boldsymbol a^\star\|_2^2
=\underbrace{\|\boldsymbol t_{\rm trunc}\|_2^2}_\mathrm{truncation}
+\underbrace{\|(\widetilde{\boldsymbol J}\boldsymbol V)^\dagger
\boldsymbol\xi\|_2^2}_\mathrm{noise}.
\label{eq:restricted-truth-identity}
\end{equation}

\textbf{(ii) Restricted surrogate.}
If the surrogate observed map is affine on the restricted space and
$\varepsilon_{\rm nn,Fisher}<\sqrt{\lambda_r}$, set
$\delta_r:=\sqrt{\lambda_r}-\varepsilon_{\rm nn,Fisher}>0$. Then its
restricted MLE is unique and
\begin{equation}
\|\widehat{\boldsymbol a}_{\nn}-\widehat{\boldsymbol a}\|_2
\leq E_{\nn}
:=\underbrace{\frac{\varepsilon_{\rm nn,forward}}{\delta_r}}_\mathrm{forward \: error}
+\underbrace{\frac{\varepsilon_{\rm nn,Fisher} \: \varepsilon_{\rm sim}}{\delta_r^2}}_\mathrm{derivative \: error \: in \: Fisher \: subspace}.
\label{eq:restricted-surrogate-error}
\end{equation}

\textbf{(iii) Full space.}
Under the assumptions of part (ii), if both observed maps are affine on
the full space, define, for any
$\boldsymbol a_t$,
\[
\boldsymbol q_t:=\boldsymbol Q(\boldsymbol a_t-\boldsymbol a_{\rm ref}),
\quad
c_r:=\|(\widetilde{\boldsymbol J}_{\nn}\boldsymbol V)^\dagger
\widetilde{\boldsymbol J}_{\nn}\boldsymbol Q\|_{\op},
\quad
g_{\rm F,t}:=\|\boldsymbol V^\top
\nabla\mathcal L_{\nn}(\boldsymbol a_t)\|_2.
\]
Then
\begin{equation}
\begin{aligned}
\|\boldsymbol a_t-\boldsymbol a^\star\|_2^2
&\leq\underbrace{\|\boldsymbol q_t-\boldsymbol t_{\rm trunc}\|_2^2}_\mathrm{off \: subspace \: error}
\:+ \: \left(
\|(\widetilde{\boldsymbol J}\boldsymbol V)^\dagger\boldsymbol\xi\|_2
+E_{\nn}+
\underbrace{c_r\|\boldsymbol q_t\|_2}_\mathrm{cross-coupling}
+\underbrace{g_{\rm F,t}/\delta_r^2}_\mathrm{optimization \: error}
\right)^2.
\end{aligned}
\label{eq:full-space-recovery}
\end{equation}
\end{theorem}

The bound identifies the two surrogate errors that directly affect recovery: forward error, amplified by $\delta_r^{-1}$ and directional-derivative error, amplified by $\delta_r^{-2}$. Thus, as shown in Table~\ref{tab:main-results}, even forward-error-matched surrogates can produce substantially different parameter estimates when the inverse problem is weakly conditioned. FINO supplements value fitting by directly reducing the directional-derivative term. If both surrogate errors vanish while $\delta_r$ remains bounded away
from zero, the surrogate estimate converges to the simulator estimate
in the supervised Fisher coordinates. When
$r=\operatorname{rank}(\widetilde{\boldsymbol J})$, these coordinates
span all observation-sensitive directions, so the limit agrees with the identifiable component of a full-space simulator MLE (Appendix Corollary \ref{cor:surrogate-MLE}). Full-space convergence additionally requires the error term from unsupervised subspace, coupling, and
optimization terms to vanish. Refer to Appendix ~\ref{app:recovery-proof} for the full proof. { Appendix~\ref{rev:app:nonlinear-stability} provides a local extension to nonlinear inversion under a strong-convexity assumption. \par}

\subsection{Directional and spectral roles of Fisher information}
\label{sec:fisher-roles}

\textbf{Derivative supervision controls an otherwise unconstrained
error.} The leading Fisher eigenvectors identify parameter perturbations that produce the largest noise-weighted changes in the observations. FINO uses these directions to allocate a limited derivative-label budget. This targets the retained observed-Jacobian error $\varepsilon_{\rm nn,Fisher}$ appearing in Theorem~\ref{thm:restricted-fisher-recovery}. If \(\varepsilon_{\rm nn,Fisher}\leq\sqrt{\lambda_r}/2\), then Theorem~\ref{thm:restricted-fisher-recovery} gives:
$
\left\|
\widehat{\boldsymbol a}_{\rm MLE,\nn}
-
\widehat{\boldsymbol a}_{\rm MLE}
\right\|_2
\leq
\frac{2\varepsilon_{\rm nn,forward}}{\sqrt{\lambda_r}}
+
\frac{
4\varepsilon_{\rm nn,Fisher}\varepsilon_{\rm sim}
}{
\lambda_r
}.$

Thus, as the weakest selected sensitivity $\lambda_r$ decreases, both surrogate errors are amplified, with derivative error receiving
the stronger factor, amplified by $\delta_r^{-2}$. Value fitting alone does not control this term: surrogates can agree at all training inputs while having different directional derivatives. Appendix~\ref{app:value-derivatives} formalizes this distinction.

\begin{figure}
    \centering
    \includegraphics[width=1.0\linewidth]{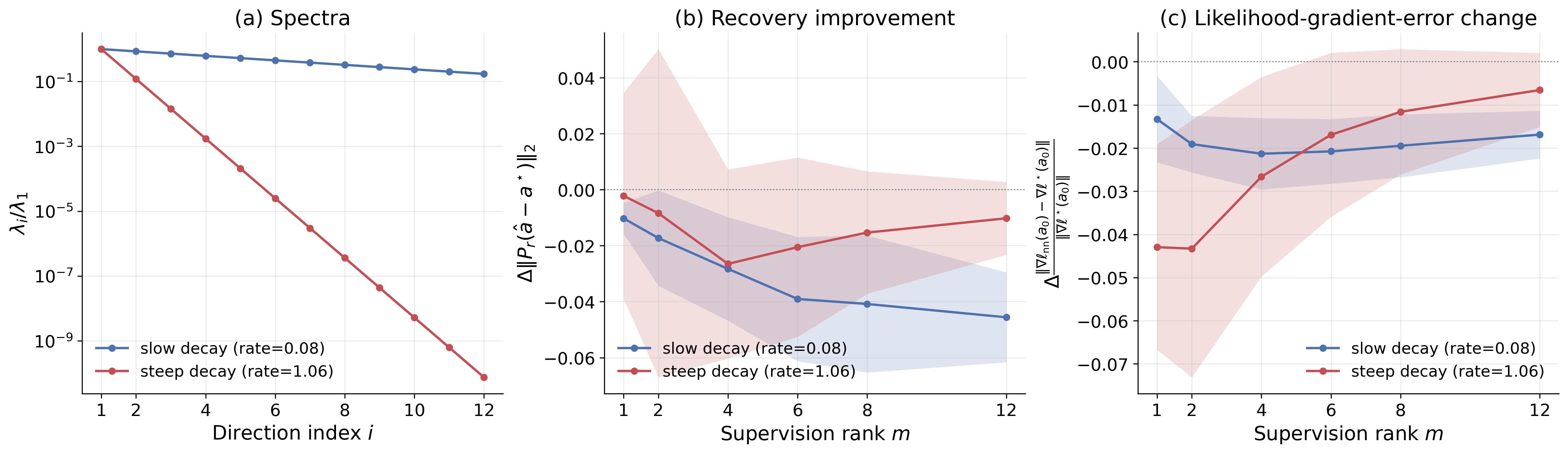}

    \caption{\textbf{Supervision rank under controlled observed-sensitivity decay.} Two 16-dimensional maps share a four-dimensional exact null space and differ in singular-value decay. (a) Normalized Fisher spectra. (b) Paired change in observable-subspace recovery error relative to value-only training ($m=0$), with each model inverted on its own path.
    (c) Paired change in relative likelihood-gradient error at the same initial parameter for each case. Negative changes favor derivative supervision. Curves average 64 paired targets in each of three training seeds; bands are 95\% intervals from the three seed-level means. Construction and uncertainty details are in Appendix~\ref{app:spectral-decay-toy-definition}.}
    \label{fig:PDErank-recovery}
\vspace{-1.5\baselineskip}
\end{figure}

\textbf{Fisher spectral decay determines the effective dimension of inverse sensitivity.} Direction selection and spectral decay answer different questions. The Fisher eigenvectors determine \emph{which} parameter derivatives receive supervision, whereas the eigenvalues quantify the observation strength of those directions. A slowly decaying spectrum distributes observation-relevant sensitivity across more directions; a rapidly decaying spectrum concentrates it in fewer directions. To quantify the contribution of each retained direction, consider a point where a baseline and a derivative-trained surrogate both match the simulator's observed value. For \(b\in\{\mathrm{base},\mathrm{deriv}\}\), define the following error metrics:
$
e_{b,i}
:=
\frac{
\left\|
(\widetilde{\boldsymbol J}_b-\widetilde{\boldsymbol J})
\boldsymbol v_i
\right\|_2
}{
\sqrt{\lambda_i}
},
\quad
\mathcal G_b
:=
\E\left\|
\boldsymbol V\boldsymbol V^\top
(\nabla\mathcal L_b-\nabla\mathcal L)
\right\|_2^2
$.
For $b\in\{\mathrm{base},\mathrm{deriv}\}$, let $e_{b,i}$ measure the
relative observation-weighted Jacobian error along the Fisher
direction $\boldsymbol v_i$, and let $\mathcal G_b$ measure the corresponding
projected likelihood-gradient error. Under standardized residuals,
\begin{equation}
\mathcal G_{\rm base}-\mathcal G_{\rm deriv}
=
\sum_{i=1}^{r}
\lambda_i
\left(
e_{\rm base,i}^2-e_{\rm deriv,i}^2
\right).
\label{eq:spectral-gradient-benefit}
\end{equation}

Derivative improvements therefore reduce likelihood-gradient error in
proportion to the corresponding Fisher eigenvalues. Under slow spectral
decay, errors across many directions can contribute, creating more
opportunity for FINO.
When the FIM is effectively low-rank and value-only training already
captures its dominant directions, FINO has limited room to help.
Consistent with this interpretation, Darcy exhibits faster decay as shown in Figure~\ref{fig:app-PDErank} and shows no corresponding recovery gain. Slow decay creates an opportunity rather than a guarantee:
recovery also depends on forward error, noise, movement outside the
selected subspace, and optimization. Accordingly, Figure~\ref{fig:PDErank-recovery}
shows that recovery need not improve monotonically with supervision
rank. Proposition~\ref{prop:spectral-gradient-benefit} and
Corollary~\ref{cor:rank-recovery-tradeoff} provide the corresponding
spectral and noise-amplification results.

\paragraph{Subspace alignment transfers supervision to inversion.}

FINO supervises derivatives along the amortized basis
$\widehat{\boldsymbol V}_m$, whereas the recovery bound depends on the
local Fisher basis $\boldsymbol V$ encountered during inversion.
Derivative accuracy in the training basis therefore transfers to
recovery only when the amortized and local subspaces remain
sufficiently aligned. For \(m=r\), define
$
\delta_V
:=
\left\|
\hat{\boldsymbol V}_m\hat{\boldsymbol V}_m^\top
-
\boldsymbol V\boldsymbol V^\top
\right\|_{\op},
\:
\Delta\boldsymbol J
:=
\boldsymbol J_{\mathcal F,\nn}
-
\boldsymbol J_{\mathcal F}.$ If, at the recovery point,
$\left\|
\Delta\boldsymbol J\hat{\boldsymbol V}_m
\right\|_{\mathrm F}
\leq\varepsilon_D,
\:
\left\|
\Delta\boldsymbol J
\right\|_{\op}
\leq\varepsilon_{\rm all},$ then
\begin{equation}
\varepsilon_{\rm nn,Fisher}
\leq
\left\|
\boldsymbol\Sigma_{\rm obs}^{-1/2}\mathcal R
\right\|_{\op}
\left(
\varepsilon_D+\varepsilon_{\rm all}\delta_V
\right).
\label{eq:training-to-local-derivative}
\end{equation}
The bound separates derivative error in the supervised directions,
$\varepsilon_D$, from the cost of amortized-to-local subspace
mismatch, $\varepsilon_{\rm all}\delta_V$. Because training controls
an empirical average at labeled inputs rather than accuracy along an
inverse trajectory, held-out directional error and local subspace
alignment are complementary transfer diagnostics. Appendix
~\ref{app:training-transfer} proves the result.

\section{Numerical Experiments}
\label{sec:experiments}

\begin{table*}[t]
\centering
\caption{{
\textbf{Accurate forward predictions do not guarantee accurate inversion.} Theorem~1 relates parameter recovery to both forward and
derivative error along Fisher eigendirections.
The broader Fisher spectra of Navier--Stokes and Burgers motivate supervision across more inverse-sensitive directions, consistent with the larger recovery gains observed than on Darcy
(Figure~\ref{fig:app-PDErank}). Inverse metrics are means over 100 test targets. The Navier--Stokes ($\mathrm{Re}=100$) and Darcy
FNO--FINO pairs have forward validation errors matched within $0.2\%$; the remaining settings use the same training epoch count across methods within each setting. $m$ denotes the number of supervised directions. NIO \citep{rev:nio2023} predicts parameters directly, so forward metrics are not applicable.}}
\label{tab:main-results}
\begingroup
\footnotesize
\setlength{\tabcolsep}{2pt}
\renewcommand{\arraystretch}{0.8}

\def\metricvalues#1#2#3#4#5#6{%
  {#1} & {#2} & {#3} &
  {#4} & {#5} & {#6}}

\begin{tabular}{@{}llcccc|ccc@{}}
\toprule
& & &
\multicolumn{3}{c|}{\textbf{Forward error}} &
\multicolumn{3}{c}{\textbf{Inverse recovery}} \\
\cmidrule(lr){4-6}\cmidrule(lr){7-9}
\textbf{PDE} & \textbf{Model} &
{$d_{\mathrm{phys}}$} &
\shortstack{Val $L^2\downarrow$} &
\shortstack{Test $L^2\downarrow$} &
\shortstack{Spatial $H^1\downarrow$} &
RMSE $\downarrow$ & SSIM $\uparrow$ &
\shortstack{Data residual $\downarrow$} \\
\midrule

\multirow{6}{*}{\shortstack[l]{Navier--\\Stokes (2D)\\
($\mathrm{Re}=100$)}}
& FNO & \multirow{6}{*}{{$64^2$}}
& 0.0595 & 0.0624 & 0.1822
& 0.1873 & 0.2909 & 0.1403 \\
& DINO &
& 0.2760 & 0.2652 & 0.4709
& 0.1430 & 0.4091 & 0.0952 \\
& PINO &
& \textbf{0.0378} & \textbf{0.0384} & \textbf{0.1166}
& 0.1226 & 0.4868 & 0.0562 \\
& {NIO} &
& \metricvalues{---}{---}{---}{0.1618}{0.2965}{0.1434} \\
& {Rand ($m=400$)} &
& \metricvalues{0.0509}{0.0536}{0.1399}{0.1247}{0.4826}{0.0582} \\
& FINO ({$m=400$}) &
& 0.0594 & 0.0615 & 0.1681
& \textbf{0.1071} & \textbf{0.5734} & \textbf{0.0490} \\
\midrule

\multirow{6}{*}{{\shortstack[l]{Navier--\\Stokes (2D)\\
($\mathrm{Re}=500$)}}}
& {FNO}
& \multirow{6}{*}{{$64^2$}}
& \metricvalues{0.1614}{0.1819}{0.5347}
           {0.1558}{0.7203}{0.1510} \\
& {DINO} &
& \metricvalues{0.3658}{0.4163}{0.6700}
           {0.2682}{0.3023}{0.2714} \\
& {PINO} &
& \metricvalues{0.1855}{0.1995}{0.5220}
           {0.0557}{0.7152}{0.0489} \\
& {NIO} &
& \metricvalues{---}{---}{---}{0.1942}{0.1207}{0.1870} \\
& {Rand ($m=8$)} &
& \metricvalues{0.0596}{0.0736}{0.1883}
           {0.2328}{0.8419}{0.2226} \\
& {FINO ($m=8$)} &
& \metricvalues{\textbf{0.0293}}
           {\textbf{0.0360}}{\textbf{0.1295}}
           {\textbf{0.0262}}{\textbf{0.9078}}{\textbf{0.0189}} \\
\midrule

\multirow{6}{*}{{\shortstack[l]{Navier--\\Stokes (3D)\\
($\mathrm{Re}=500$)}}}
& {FNO}
& \multirow{6}{*}{{$3\times24^3$}}
& \metricvalues{0.7756}{0.7722}{0.9761}
           {0.1926}{0.3687}{0.2184} \\
& {DINO} &
& \metricvalues{\textbf{0.6506}}
           {\textbf{0.6390}}{\textbf{0.7683}}
           {0.1921}{0.3364}{0.2377} \\
& {PINO} &
& \metricvalues{0.8434}{0.8352}{1.0255}
           {0.1917}{0.3609}{0.2244} \\
& {NIO} &
& \metricvalues{---}{---}{---}{0.2343}{0.2822}{0.2727} \\
& {Rand ($m=32$)} &
& \metricvalues{0.6694}{0.6658}{0.8472}
           {0.1987}{0.3588}{0.2182} \\
& {FINO ($m=32$)} &
& \metricvalues{0.6738}{0.6570}{0.8432}
           {\textbf{0.1829}}{\textbf{0.4027}}{\textbf{0.1880}} \\
\midrule

\multirow{6}{*}{Darcy}
& FNO & \multirow{6}{*}{{$128^2$}}
& 0.0092 & 0.0086 & 0.2336
& \textbf{0.1997} & \textbf{0.5549} & 0.0049 \\
& DINO &
& 0.0088 & 0.0086 & 0.0908
& 0.2724 & 0.3559 & 0.0046 \\
& PINO &
& \textbf{0.0086} & \textbf{0.0078} & \textbf{0.0514}
& 0.2113 & 0.5314 & 0.0046 \\
& {NIO} &
& \metricvalues{---}{---}{---}{0.3493}{0.1560}{0.0159} \\
& {Rand ($m=200$)} &
& \metricvalues{0.0097}{0.0091}{0.2207}
           {0.2119}{0.5357}{\textbf{0.0042}} \\
& FINO ({$m=200$}) &
& 0.0092 & 0.0088 & 0.2196
& 0.2094 & 0.5422 & 0.0053 \\
\midrule

\multirow{6}{*}{{Burgers}}
& {FNO}
& \multirow{6}{*}{{$64^2$}}
& \metricvalues{0.0721}{0.0678}{0.2643}{0.2280}{0.4493}{0.0552} \\
& {DINO} &
& \metricvalues{0.2055}{0.2025}{0.5781}{0.3424}{0.1393}{0.1648} \\
& {PINO} &
& \metricvalues{0.0755}{0.0696}{0.2583}{0.2241}{0.4722}{0.0572} \\
& {NIO} &
& \metricvalues{---}{---}{---}{0.5003}{0.0236}{0.2610} \\
& {Rand ($m=8$)} &
& \metricvalues{0.0575}{0.0530}{0.1941}{0.2099}{0.5122}{0.0414} \\
& {FINO ($m=8$)} &
& \metricvalues{\textbf{0.0454}}{\textbf{0.0433}}{\textbf{0.1624}}
           {\textbf{0.1868}}{\textbf{0.5689}}{\textbf{0.0264}} \\
\midrule

\multirow{6}{*}{{Burgers}}
& {FNO}
& \multirow{6}{*}{{$128^2$}}
& \metricvalues{0.0567}{0.0566}{0.5431}{0.2269}{0.3906}{0.0482} \\
& {DINO} &
& \metricvalues{0.2218}{0.2259}{0.5825}{0.3547}{0.1107}{0.1816} \\
& {PINO} &
& \metricvalues{0.0651}{0.0671}{0.3122}{0.2782}{0.3721}{0.0866} \\
& {NIO} &
& \metricvalues{---}{---}{---}{0.4720}{0.0378}{0.2460} \\
& {Rand ($m=8$)} &
& \metricvalues{0.0515}{0.0510}{0.1930}{0.2142}{0.4190}{0.0434} \\
& {FINO ($m=8$)} &
& \metricvalues{\textbf{0.0469}}{\textbf{0.0462}}{\textbf{0.1692}}
           {\textbf{0.1872}}{\textbf{0.4759}}{\textbf{0.0320}} \\
\bottomrule
\end{tabular}
\endgroup
\vspace{-1.5\baselineskip}
\end{table*}

The experiments examine three distinct questions. First, can two surrogates with comparable forward accuracy produce different parameter recovery? We test this through forward-error-matched FNO and FINO comparisons on Navier--Stokes and Darcy. Second, how does the Fisher spectrum affect the breadth of useful derivative supervision? We isolate this using controlled maps in {Figure \ref{fig:PDErank-recovery}} with different spectral-decay rates. Third, can sparse directional supervision extend to a substantially higher-dimensional wave-imaging problem?

\subsection{Experiment setup}
\label{sec:setup}

{
\textbf{Benchmarks.}
We evaluate two-dimensional Navier--Stokes at $\mathrm{Re}=100$ and $500$ on $64^2$ grids~\citep{li2024physics}, three-dimensional Navier--Stokes at $\mathrm{Re}=500$ on a $24^3$ grid, Darcy on $128^2$~\citep{Beskos_2017}, and Burgers on $64^2$ and $128^2$. Darcy inversion optimizes 64 Karhunen--Lo\`eve/cosine coefficients. The three-dimensional Navier--Stokes experiment uses divergence-free
Fourier perturbations and a Gaussian-prior penalty.
Table~\ref{tab:benchmark-dimensions} specifies field dimensions,
inverse coordinates, supervision ranks, and inversion budgets.
Appendix~\ref{app:benchmarks} gives the PDE definitions, and Appendix~\ref{app:spectral-decay-toy-definition} defines the controlled spectral-decay experiment.
\par}

\textbf{Comparison methods.} FNO is trained only on relative $L^2$ error in the predicted solution~\citep{li2021fourier}; FINO adds supervision of the simulator's derivatives along selected Fisher directions across the full output dimension, as in~\eqref{eq:fino-loss}. For a broader comparison, we include two baseline methods from prior work. DINO~\citep{dino} learns a map between reduced input and output
coefficients and supervises its Jacobian; we follow the DINO architecture and training procedure of~\citet{dedeep}. Our PINO baseline~\citep{li2024physics} uses the FNO architecture with an additional PDE residual loss. {Neural Inverse Operators (NIO)~\citep{rev:nio2023} predict parameters directly. Details on the architectures are in Appendix~\ref{rev:app:protocols}.}

\textbf{Inverse evaluation.} Table~\ref{tab:main-results} reports means over the same 100 unseen inverse targets. Within each PDE, FNO and FINO use the same inversion experiment setting; their checkpoints at the different epoch are saved such that selected validation errors differ by less than $0.2\%$ relatively. This controls forward accuracy when assessing the effect of directional derivative supervision. DINO, PINO and NIO are evaluated as complete methods because their representations and training objectives differ. All methods use the same paired targets, observations, noise realizations, initializations, and inversion budgets. Table~\ref{tab:main-results} reports noiseless recovery, while Appendix Tables~\ref{tab:noise-results} and ~\ref{rev:tab:burgers-noise-results} give additional recovery results under noise. Appendix Table~\ref{tab:cost-scaling}--\ref{tab:break-even} report cost scaling, measured runtimes, and break-even inversion runs.

\textbf{Evaluation metrics.}
Validation and test $L^2$ errors average the relative solution error
over samples. Test $H^1$ error similarly uses a relative spatial norm,
with derivatives computed by finite differences. For inverse target
$t$, let $\boldsymbol m_t^\star$ and $\widehat{\boldsymbol m}_t$ be
the true and recovered physical parameter fields, and let
$d_{\rm phys}$ be the number of scalar grid values. We report
parameter RMSE~\citep{chai2014rmse} and the data residual~\citep{peherstorfer2018survey}: $\operatorname{RMSE}_t
=\frac{\|\widehat{\boldsymbol m}_t-\boldsymbol m_t^\star\|_2}
{\sqrt{d_{\rm phys}}},
\quad
D_t
=\frac{\|\mathcal R\mathcal F(\widehat{\boldsymbol m}_t)
-\boldsymbol d_{{\rm obs},t}\|_2}{\sqrt{d_{\rm obs}}}.
$
The residual uses the numerical PDE solver $\mathcal F$. We also report
$\operatorname{SSIM}(\widehat{\boldsymbol m}_t,
\boldsymbol m_t^\star)$ using $7\times7$ windows and a parameter
range fixed from the training data for each benchmark and shared
across methods~\citep{wang2004ssim}.

\begin{figure}
    \centering
    \includegraphics[width=0.32\linewidth]{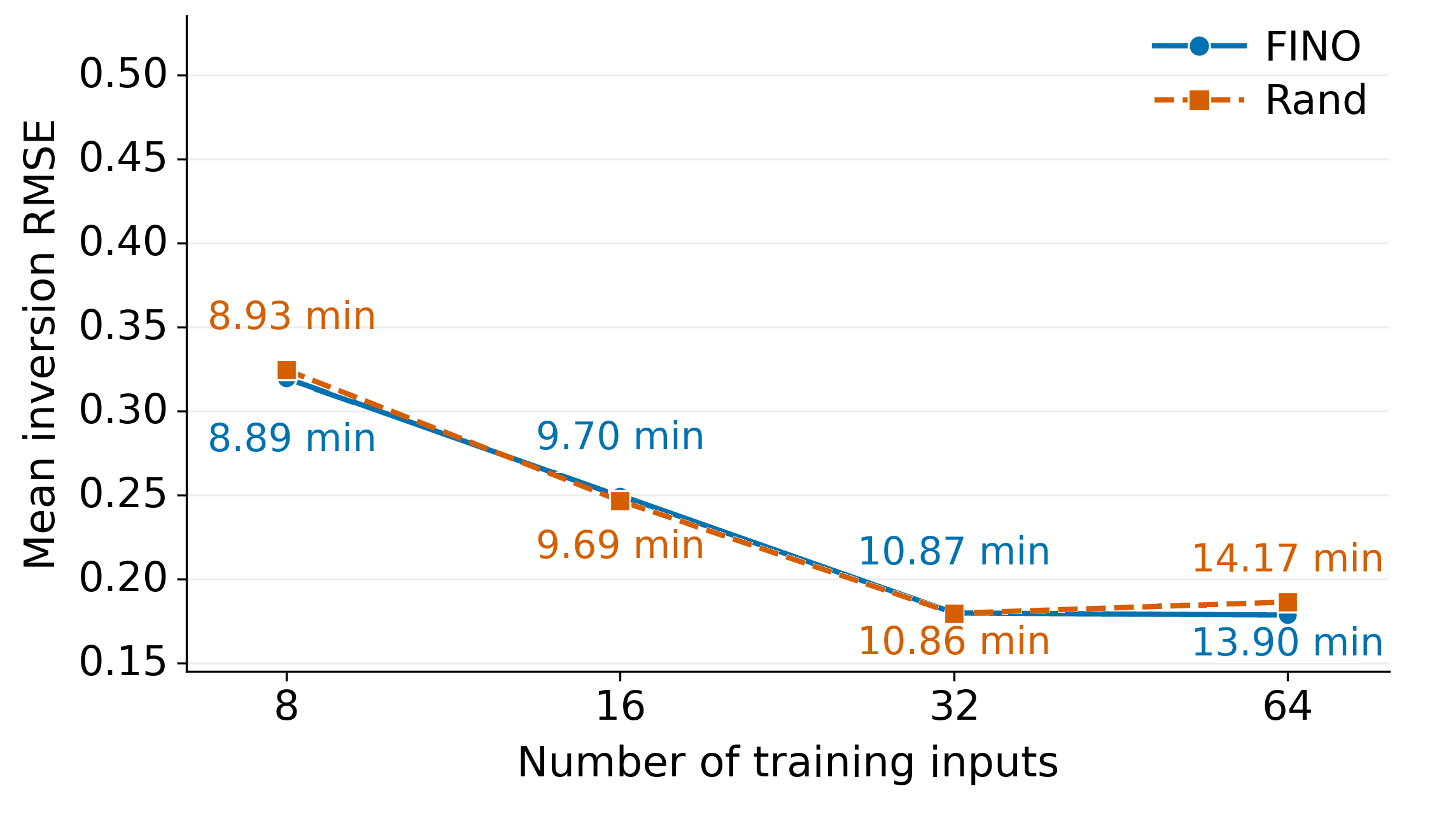}
    \includegraphics[width=0.32\linewidth]{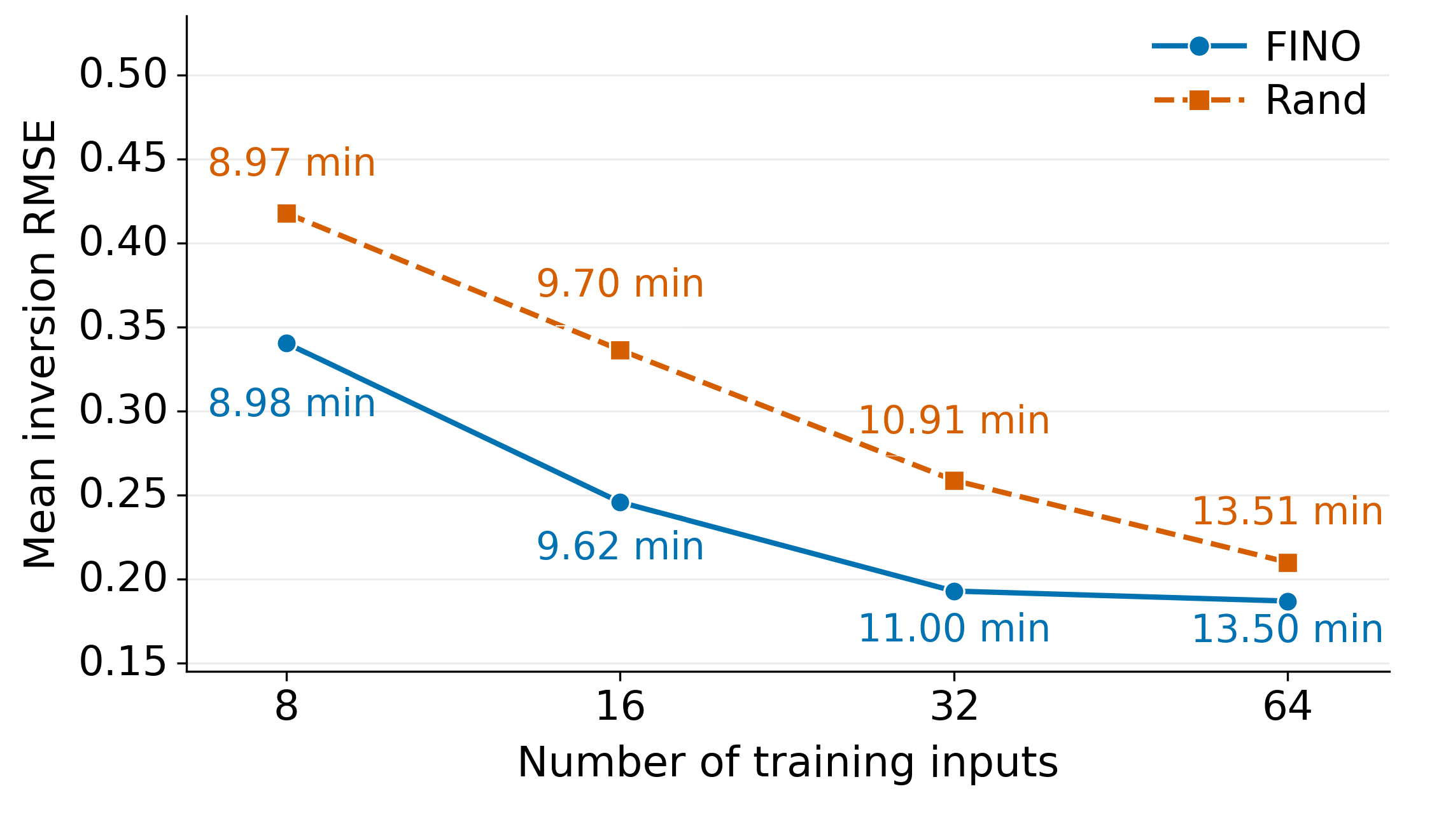}
    \includegraphics[width=0.32\linewidth]{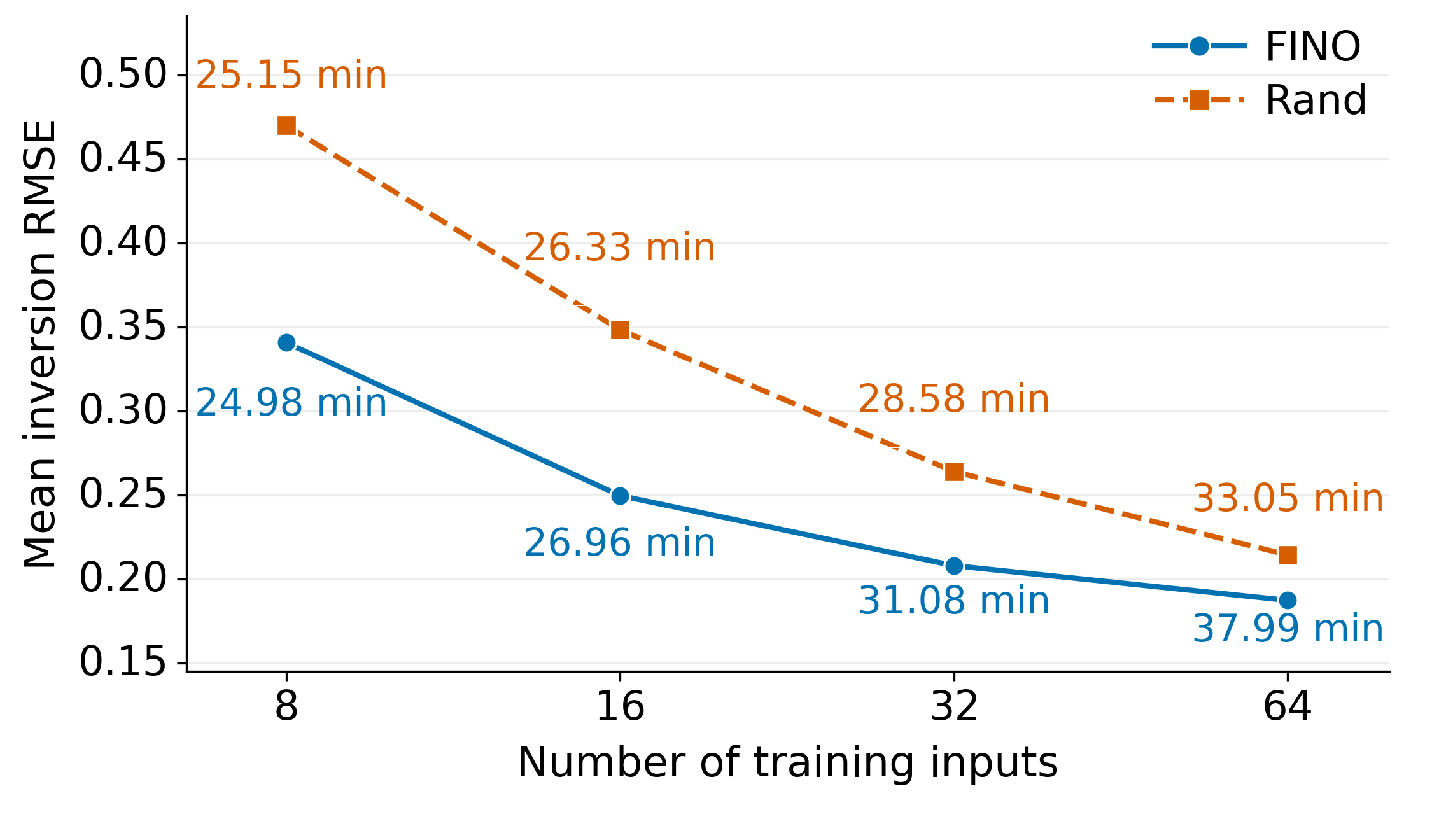}

    \caption{\textbf{Direction selection matters with limited data and high-dimensional parameters.} Left to right: Burgers on $32^2$, $64^2$, and $128^2$ grids.
    Both methods supervise eight directions; curves show mean inversion RMSE
    over 100 test targets as the training-set size increases. FINO outperforms Rand (derivative supervision on FNO along the orthonormal Gaussian random direction) at every tested training-set size on the $64^2$ and $128^2$ grids, while results are closer on $32^2$. Point labels report allocated wall-clock offline costs in minutes. Table~\ref{tab:cost-scaling}--\ref{tab:break-even} report offline cost for Navier--Stokes (Re=100).}
    \label{fig:burgers-direction-cost}
\vspace{-1.5\baselineskip}
\end{figure}

\subsection{Results}

\textbf{Forward accuracy does not determine inversion quality.} Table~\ref{tab:main-results} shows that similar forward accuracy need not yield similar inverse recovery. On Navier--Stokes, FNO and FINO have nearly identical validation
relative $L^2$ errors (0.0595 and 0.0594), yet FINO reduces the
mean noiseless recovery RMSE from 0.1873 to 0.1071 ($42.8\%$) and
the simulator data residual from 0.1403 to 0.0490 ($65.1\%$), while
increasing SSIM from 0.2909 to 0.5734. Appendix Figures~\ref{fig:app-main-fig} and
\ref{fig:app-ns-result2} illustrate this contrast on representative
targets: similar forward predictions can produce different recovered
parameters and gradients. Across 100 targets, FINO more closely tracks the simulator gradient norm
(Appendix Figure~\ref{fig:ns-gradient-norms}) and has lower relative
gradient error than all three baselines along their respective
trajectories
(Appendix Figure~\ref{fig:ns-own-trajectories}). Nonetheless, the benefit does not extend uniformly to Darcy. FNO and FINO again
have similar forward test errors ($0.0086$ and $0.0088$), but FINO
does not improve mean recovery RMSE ($0.2094$ for FINO versus
$0.1997$ for FNO). Appendix Figure~\ref{fig:app-result-darcy} shows a representative reconstruction. FINO's benefit therefore depends on the problem. We next further examine their observed sensitivity and inversion gradients, then use a controlled synthetic experiment to test the role of spectral decay.

\begin{wrapfigure}{r}{0.60\textwidth}
    \centering
    \vspace{-2\baselineskip}
    \centering
    \includegraphics[width=1\linewidth]{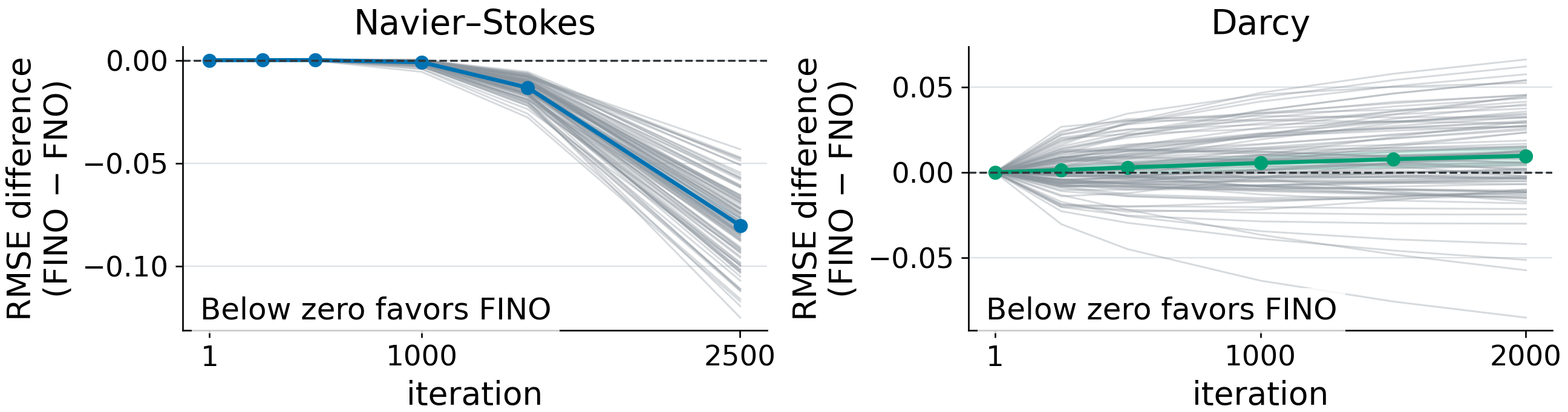}
    \caption{
    { \textbf{Greater FINO recovery gains at higher effective Fisher rank of the inverse problem.} Difference in parameter RMSE relative to $\boldsymbol{m}^{\star}$ across 100 test samples per PDE. Negative values favor FINO. Thin lines show individual targets, thick lines their mean.
    }}
    \label{fig:paired-rmse}
    \vspace{-1.5\baselineskip}
\end{wrapfigure}

{
\textbf{Fisher spectral decay helps explain where derivative supervision is useful.} The broader displayed Fisher spectra of Navier--Stokes and Burgers indicate that inverse sensitivity extends across more parameter
directions (Figure~\ref{fig:app-PDErank}), motivating derivative accuracy of neural surrogates. Darcy's steeper decay concentrates sensitivity in fewer directions, consistent with the smaller benefit observed. The controlled experiment in Figure~\ref{fig:PDErank-recovery} isolates spectral decay as one mechanism behind this dependence
and shows that increasing supervision rank need not improve recovery monotonically.

\textbf{Recovery across resolutions and three-dimensional flow.} The comparisons extend the evaluation to finer Burgers grids and Navier--Stokes at $\mathrm{Re}=500$. On Burgers, FINO reduces RMSE relative to FNO by $18.1\%$ on $64^2$ and $17.5\%$ on $128^2$, and relative to rank-matched
random supervision by $11.0\%$ and $12.6\%$, respectively. On two-dimensional Navier--Stokes at $\mathrm{Re}=500$, FINO improves both forward prediction and recovery, reducing RMSE
from $0.1558$ to $0.0262$ relative to FNO. In the three-dimensional experiment, DINO has lower forward test error than FINO, yet FINO achieves lower reconstruction RMSE ($0.1829$ versus $0.1921$). Thus, the best forward predictor again need not yield the best inverse reconstruction.
\par}

\textbf{Application to realistic inverse problem.}
Seismic velocity recovery is a consequential inverse problem in exploration: wave-equation solves are expensive, and the acquisition geometry illuminates only part of the subsurface. We extended the Fisher-informed supervision principle to learn reverse-time migration operator \citep{park2026seismic}. On $256\times256$ velocity grids, supervising only 8 or 64 directions improved reconstruction and the reported data fit over a forward-only FNO over 20 test samples (Appendix Table~\ref{tab:seismic-case}). Figure~\ref{fig:seismic-summary} summarizes the dataset and visually compare reconstructions. Details are available in Appendix~\ref{app:seismic}.

{
\textbf{Ablation study: direction selection matters with limited and high-dimensional training data.}
Figure~\ref{fig:burgers-direction-cost} compares Fisher eigendirection and random derivative supervision using eight directions. FINO achieves lower mean reconstruction RMSE at every tested
training-set size on the $64^2$ and $128^2$ Burgers grids, while the methods perform similarly on $32^2$.
On $64^2$, FINO trained on 32 inputs outperforms Rand trained on 64 inputs (approximately $0.193$ versus $0.210$ RMSE). These results demonstrate that selecting informative derivative directions can extract more useful inversion information from
a limited training set.}

\section{Related Work}

Sobolev training augments value fitting with Jacobian information \citep{czarnecki2017sobolev}. \citet{dino} compresses Jacobian information and emphasizes reduced-basis operators; \citet{dedeep} selects input directions using full-field sensitivity; and \citet{difno} applies directional-derivative training to a full-field FNO. \citet{li2024physics} instead imposes PDE-residual constraints \citep{raissi2019pinn}. Likelihood-informed methods use Fisher or Gauss--Newton geometry to reduce parameter or posterior representations during inference \citep{lis,cui2021datafree}, while DINO-based analyses bound MAP error for reduced input--output surrogates \citep{cao2025dino,go2025accurate}. FINO repurposes this geometry for derivative-label allocation, not dimension-reduction: an amortized, noise-weighted Fisher basis determines where a limited budget of full-field JVP labels is spent. Our analysis expands recovery error in the same basis. For affine observed maps, the positive-eigenvalue Fisher subspace contains all likelihood-sensitive directions, and the discrepancy between surrogate and simulator maximum-likelihood solutions is controlled by forward error and directional-derivative error. As both errors vanish, the surrogate solution converges to the simulator solution in the retained coordinates; if they span the complete positive Fisher eigenspace, the limit recovers the identifiable component of a full-space simulator MLE. A full-space extension quantifies error from outside of the eigenspace and optimization error.

\section{Discussion and conclusion}

FINO uses Fisher geometry to allocate full-field derivative labels without reducing the learned operator or the inverse search space. For affine observed maps, the positive Fisher eigenspace contains all likelihood-sensitive parameter directions. Our bounds show that
two types of neural surrogate-induced error, forward and directional-derivative errors, control the discrepancy between surrogate- and simulator-based maximum-likelihood solutions; under identifiability, this discrepancy vanishes with both errors. Value-only training directly constrains
only the former, whereas FINO targets both. The empirical benefit is dependent on the inverse problem's effective rank. At comparable forward accuracy, FINO reduces Navier--Stokes parameter RMSE by approximately $43\%$ relative to FNO, and { the Burgers comparison improves both forward and inverse accuracy,}  but provides no comparable gain on Darcy. The spectral diagnostics and controlled spectral-decay experiment
help explain this problem dependence, while the trained
Fisher-versus-random comparisons demonstrate the value of selecting
informative directions when training data are limited.
The seismic study further demonstrates sparse directional
supervision at high dimension. Controlled experiments (Figure~\ref{fig:PDErank-recovery} and Figure~\ref{fig:paired-rmse}) support spectral decay as one mechanism behind this problem dependence, while the trained Fisher-versus-random comparisons demonstrate the value of selecting
informative directions when training data are limited.
The seismic study and three-dimensional flow further demonstrate sparse directional supervision at high dimension. \textbf{Limitations.} The exact analysis is affine; nonlinear applications require local Jacobian stability and amortized-to-local subspace alignment. Derivative labels incur offline cost and depend on the observation model. Future work should examine adaptive bases, trajectory-level gradient capture, and matched-cost comparisons with reduced-basis derivative-informed operators.

\newpage

\subsubsection*{AI Use Statement}
During preparation of the work, the authors used generative AI (Claude, Anthropic; Codex, OpenAI) tools to refine sentence structure, improve readability and get support with the implementation code related tasks. The main theoretical derivations and results are not based on Generative AI tools.  The authors have reviewed, verified and edited all AI-assisted text and implementation changes and take full responsibility for the manuscript.

\subsubsection*{Ethics Statement}

We do not identify any ethical concerns specific to this work.

\subsubsection*{Reproducibility Statement}

The main paper and Appendices~\ref{app:field-measurement},
\ref{app:rank-selection}, \ref{app:recovery-proof},
\ref{app:value-derivatives}, \ref{app:spectral-results}, and
\ref{app:training-transfer} provide the definitions, assumptions,
derivations, and complete proofs of the theoretical results, and
Appendix~\ref{app:sensitivity-constructions} relates the Fisher
construction to existing sensitivity subspaces.
Appendices~\ref{app:benchmarks} and \ref{app:results} describe the
benchmark PDEs, the Fisher-basis construction, the training and
inversion protocol, all hyperparameters, and the full experimental
results, including the seismic case study and recorded computational
costs. Specifically, Appendix~\ref{app:spectral-decay-toy-definition}
defines the controlled spectral-decay experiment, and
Appendix~\ref{app:selection-example} gives a closed-form two-mode
example that illustrates the mechanism analyzed in the theory.
Together, these materials provide the information needed to reproduce
both the theoretical and empirical results reported in this work.

An anonymous Git repository containing the implementation of FINO and
of all comparison methods, together with the data-generation, training,
and inversion scripts, is available at
\url{https://anonymous.4open.science/r/FINO_MWE-7EB4}.

All models were trained and evaluated on a single NVIDIA DGX node
equipped with eight NVIDIA A100 GPUs (40\,GB each) and dual-socket AMD
EPYC processors (64 cores per socket, 512\,GB of RAM per socket).

\newpage
\bibliography{references}
\bibliographystyle{references}

\newpage
\appendix

\addtocontents{toc}{\protect\setcounter{tocdepth}{2}}
\begingroup
\renewcommand{\contentsname}{Appendix Contents}
\hypersetup{pdfborder={0 0 0}}%
\makeatletter
\renewcommand*\l@section[2]{%
  \ifnum \c@tocdepth >\z@
    \addpenalty\@secpenalty
    \addvspace{0.45em \@plus\p@}%
    \setlength\@tempdima{1.6em}%
    \begingroup
      \parindent \z@ \rightskip \@pnumwidth
      \parfillskip -\@pnumwidth
      \leavevmode \bfseries
      \advance\leftskip\@tempdima
      \hskip -\leftskip
      #1\nobreak
      \leaders\hbox{$\m@th\mkern \@dotsep mu\hbox{.}\mkern \@dotsep mu$}\hfill
      \nobreak\hb@xt@\@pnumwidth{\hss #2}\par
    \endgroup
  \fi}
\renewcommand*\l@subsection{\@dottedtocline{2}{1.6em}{2.4em}}
\makeatother
\tableofcontents
\endgroup
\newpage

\section{Notation}
\label{app:notation}

\begin{center}
\small\setlength{\tabcolsep}{4pt}
\begin{tabular}{@{}p{0.27\linewidth}p{0.69\linewidth}@{}}
\toprule
Symbol & Meaning\\
\midrule

$\boldsymbol m,\boldsymbol a,\boldsymbol L$ & Physical input, sampling coordinates,
and covariance root; $\boldsymbol m=\boldsymbol m_0+\boldsymbol L\boldsymbol a$,
$\boldsymbol C=\boldsymbol L\boldsymbol L^\top$.\\

$\mathcal F,\boldsymbol J_{\mathcal F}$ & Full-field map and its Jacobian
$\boldsymbol J_{\mathcal F}=(D_{\boldsymbol m}\mathcal F_{\rm phys})\boldsymbol L$.\\

$\mathcal R,\boldsymbol\Sigma_{\rm obs}$ & Observation map and noise covariance.\\

$\widetilde{\boldsymbol J},\boldsymbol r,\mathcal L$ &
$\boldsymbol\Sigma_{\rm obs}^{-1/2}\mathcal R\boldsymbol J_{\mathcal F}$,
$\boldsymbol\Sigma_{\rm obs}^{-1/2}(\mathcal R\mathcal F-\boldsymbol d_{\rm obs})$, and
likelihood $\|\boldsymbol r\|^2/2$.\\

$\mu,\boldsymbol M_{\rm out}$ & input distribution and full-field metric.\\

$\boldsymbol H_{\rm field},\bar{\boldsymbol H}_{\rm F}$ & full-field sensitivity and amortized Fisher matrices in~\eqref{eq:metrics}; hats denote empirical estimates.\\
$\boldsymbol H_{\rm F}(\boldsymbol a),\lambda_i$ & Pointwise Fisher matrix
$\widetilde{\boldsymbol J}(\boldsymbol a)^\top\widetilde{\boldsymbol J}(\boldsymbol a)$
and its ordered eigenvalues at the simulator estimate.\\
$r,\boldsymbol V,\boldsymbol Q$ & Inverse rank, local Fisher basis, and complementary projector $\boldsymbol I-\boldsymbol V\boldsymbol V^\top$.\\
$\varepsilon_{\rm nn,forward},\varepsilon_{\rm sim},\varepsilon_{\rm nn,Fisher}$ & Observed forward error, simulator residual, and retained observed-Jacobian error.\\
$d_{\rm in},d_{\rm out},d_{\rm obs},N,M,N_L$ & Input/output/observation dimensions, training count, construction count,
and number of fields receiving derivative labels.\\
$m,\ell,\hat{\boldsymbol V}_m$
&
Supervision rank, number of observation-space probes per construction
input, and acquired amortized Fisher basis.
\\
$\lambda_D,E_{\rm train}$ & Derivative-loss weight and centered training-field energy.\\
$\|\cdot\|,\|\cdot\|_F,\|\cdot\|_{\op}$ & Euclidean, Frobenius, and induced operator norms.\\
\bottomrule
\end{tabular}
\end{center}

\section{Benchmark PDEs and experiment setup}
\label{app:benchmarks}

\begin{figure}[htbp]

\centering
\includegraphics[width=\linewidth]{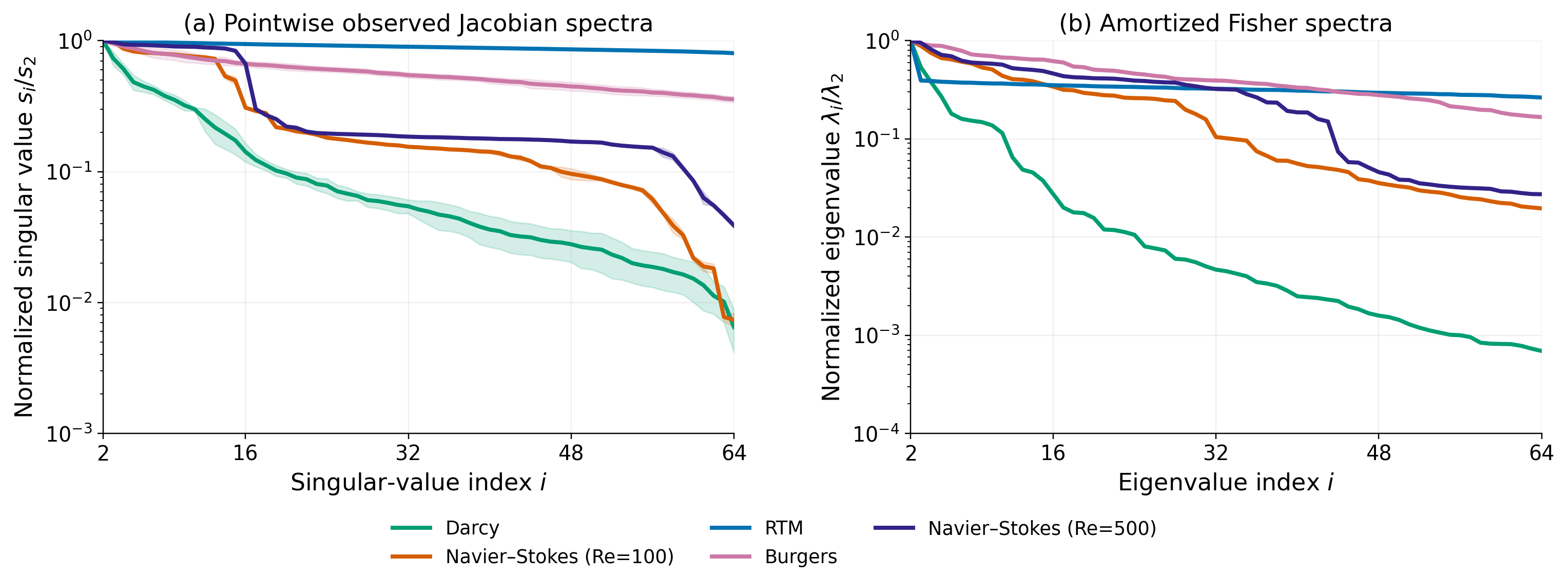}
\caption{\textbf{Spectral decay reveals the inverse sensitivity.} (a) Pointwise observed-Jacobian singular values $s_i/s_2$ and
(b) amortized Fisher eigenvalues $\lambda_i/\lambda_2$ for Darcy, Navier--Stokes, Burgers, and the RTM operator.
Indices 2--64 are shown; normalization by the second mode
highlights relative spectral decay.
Slower decay indicates sensitivity distributed across more
of the displayed directions, motivating broader derivative supervision. Lines and bands in (a) summarize the mean and one standard deviation across evaluated inputs/probe blocks; (b) shows the aggregate Fisher spectra.}
\label{fig:app-PDErank}
\end{figure}

This section shows the physical benchmark definitions and experiment setup used in the main paper. All reported parameter errors are in the physical domain, $\boldsymbol{m}$, not in coordinates, $\boldsymbol{a}$.

\begin{figure}
    \centering
    \includegraphics[width=1\linewidth]{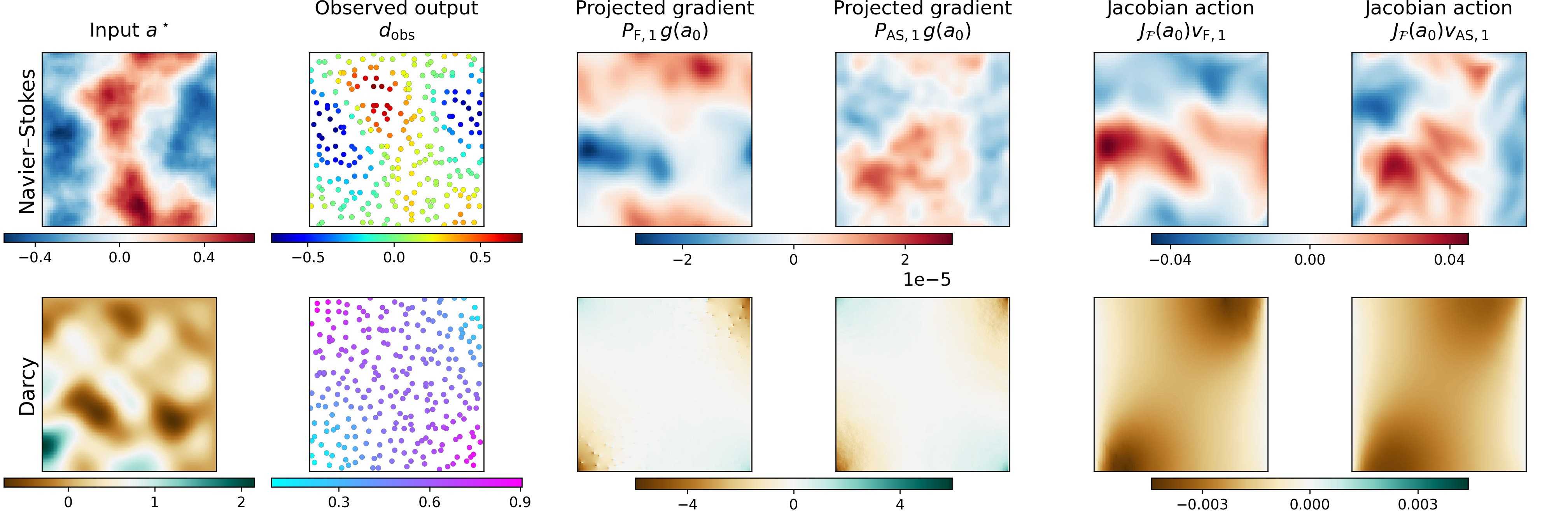}
\caption{\textbf{Field and Fisher geometries select different
sensitivity directions.}
Representative Navier--Stokes and Darcy inputs are shown by row.
Columns display the input, noisy observations, the initial likelihood
gradient projected onto the leading Fisher and full-field sensitivity subspaces, and
the full-field Jacobian actions along the leading Fisher and full-field sensitivity
directions. Color limits are shared within each corresponding pair.
The figure visualizes how the output metric changes the selected
parameter directions and their field responses; it does not by itself
imply that either basis yields superior inversion performance.}
    \label{fig:app-full-vs-fisher}
\end{figure}

\subsection{Controlled spectral-decay toy in Figure~\ref{fig:PDErank-recovery}}\label{app:spectral-decay-toy-definition}

Fix orthogonal $\boldsymbol U,\boldsymbol V\in\R^{16\times16}$, shared across every
seed and both regimes below, and rank $r=12$ (a 4-dimensional exact null
space). For decay rate $\rho\in\{\rho_{\rm slow},\rho_{\rm steep}\}
=\{0.08,1.06\}$, let $\sigma_i(\rho)=e^{-\rho(i-1)}$ for $i=1,\dots,r$, and
define the mildly nonlinear map
\[
\mathcal F_\rho(\boldsymbol a)=\boldsymbol U_{:,1:r}\operatorname{diag}
(\boldsymbol\sigma(\rho))\,\mathcal C\!\left(\boldsymbol V_{:,1:r}^\top
\boldsymbol a\right),\qquad
\mathcal C(\boldsymbol z)=\boldsymbol z+\gamma\boldsymbol z^{\circ2},\quad
\gamma=0.1,
\]
with $\boldsymbol z^{\circ2}$ the elementwise square and
$\boldsymbol a\sim\mathcal N(\boldsymbol0,\boldsymbol I_{16})$. Observations
are $\boldsymbol d_{\rm obs}=\mathcal F_\rho(\boldsymbol a^\star)
+\boldsymbol\epsilon$, $\boldsymbol\epsilon\sim
\mathcal N(\boldsymbol0,\sigma_{\rm obs}^2\boldsymbol I_{16})$,
$\sigma_{\rm obs}=0.005$. Because the noise is isotropic, the sensitivity
matrix $\boldsymbol H[\mathcal F_\rho,\sigma_{\rm obs}^{-2}\boldsymbol I;\mu]$
of Section~\ref{sec:sensitivity-metrics} has $\boldsymbol V_{:,1:r}$ as its
exact top-$r$ eigenvectors, with eigenvalues $\sigma_i(\rho)^2/
\sigma_{\rm obs}^2$; the top-$m$ supervision directions are therefore the
first $m$ columns of $\boldsymbol V$, known analytically rather than
estimated. Write $P_r=\boldsymbol V_{:,1:r}\boldsymbol V_{:,1:r}^\top$ and
$P_{\rm null}=\boldsymbol I-P_r$.

A surrogate $\mathcal F_{\nn}$ (two hidden tanh layers, width 64) is trained
by minimizing
\[
\mathcal L_{\rm train}(m)=\E\|\mathcal F_\nn(\boldsymbol a)
-\mathcal F_\rho(\boldsymbol a)\|^2+\lambda\cdot\frac1m\sum_{j=1}^m
\E\left\|D\mathcal F_\nn(\boldsymbol a)\boldsymbol v_j
-D\mathcal F_\rho(\boldsymbol a)\boldsymbol v_j\right\|^2,\qquad
\boldsymbol v_j=\boldsymbol V_{:,j},
\]
with derivative weight $\lambda=0.8$; $m=0$ (empty sum) is the value-only
baseline. For each $m\in\{0,1,2,4,6,8,12\}$ and 3 independent training
seeds, otherwise-identical networks are trained on 400 samples (200 held
out for validation).

For 64 inverse targets per seed (with the same truth, noise, and
initialization reused across every $m$), each full-space surrogate inverse estimate $\widehat{\boldsymbol a}_m$ minimizes
$\|\mathcal F_{\nn,m}(\boldsymbol a)-\boldsymbol d_{\rm obs}\|^2$ by 500 Adam steps from $\boldsymbol a_0\sim0.1\cdot\mathcal N(\boldsymbol0, \boldsymbol I_{16})$. We report the observable- and null-space recovery errors $\|\boldsymbol{P}_r(\widehat{\boldsymbol a}_m-\boldsymbol a^\star)\|_2$, $\|\boldsymbol{P}_{\rm null}(\widehat{\boldsymbol a}_m-\boldsymbol a^\star)\|_2$, and the surrogate/simulator likelihood-gradient relative error at
$\boldsymbol a_0$,
\[
E_{\rm grad}(m)=\frac{\|\nabla\ell_{\rm nn,m}(\boldsymbol a_0)
-\nabla\ell^\star(\boldsymbol a_0)\|}{\|\nabla\ell^\star(\boldsymbol a_0)\|},
\qquad
\ell_{\rm nn,m}(\boldsymbol a)=\|\mathcal F_{\nn,m}(\boldsymbol a)
-\boldsymbol d_{\rm obs}\|^2,
\]
$$
\ell^\star(\boldsymbol a)=\|\mathcal F_\rho(\boldsymbol a)
-\boldsymbol d_{\rm obs}\|^2.
$$
Panel (b) of Figure~\ref{fig:PDErank-recovery} reports paired
differences in $E_{\rm rec}(m)
:=\|\boldsymbol P_r(\widehat{\boldsymbol a}_m-\boldsymbol a^\star)\|_2$;
panel (c) reports paired differences in $E_{\rm grad}(m)$. Each
comparison reuses $\boldsymbol a^\star,\boldsymbol\epsilon$, and
$\boldsymbol a_0$ across ranks; differences are averaged first within seeds and then across the three seeds.

Shaded bands are 95\% confidence intervals built in two steps: within each of the 3 training seeds, we first average that seed's 64 paired differences down to a single seed-level mean, then compute the interval from the mean and standard error of those 3 seed-level means, using a Student-t critical value appropriate for only 2 degrees of freedom (t=4.303) rather than a large-sample normal approximation.

Under slow decay, recovery improves monotonically over the tested ranks, while gradient-error improvement is non-monotone. Steep decay peaks in benefit near rank 4 (close to its noise-floor crossover, $\sigma_i$ = noise at $i=6$) and then erodes as additional, near-noise-floor directions are supervised---consistent with those directions degrading the surrogate's overall value fit, not only its derivative accuracy. With only 3 seeds (df=2), these intervals are wide; treat the point estimates' qualitative trend (monotonic for slow, peak-then-erode for steep) as the primary evidence, not the interval width alone.

\subsection{PDE definitions}
\label{app:pde-definitions}

\paragraph{Transport geometry diagnostic.}
The transport diagnostic underlying Figure~\ref{fig:mechanism} is posed on
the periodic domain $[0,2\pi)^2$ and represents the spatially distributed
input in physical grid coordinates. The observation operator samples the
solution at the fixed sensor locations shown in the figure. The full-field and Fisher sensitivity constructions use identical inputs, sensors, and rank; only the output metric differs. The isotropic case uses a common sensor variance, whereas the
anisotropic case uses sensor standard deviations $0.01$ and $0.05$, indicated
by the two marker sizes. This controlled diagnostic isolates the effect of
observation noise on the selected parameter subspace.

\paragraph{Initial-field Burgers.} On the periodic domain $[0,2\pi)^2$, the scalar initial perturbation $m$ determines the velocity $\boldsymbol u=(u_1,u_2)$ through
  \begin{equation}
  \begin{aligned}
  \partial_t\boldsymbol u
  +(\boldsymbol u\cdot\nabla)\boldsymbol u
  &=0.04\,\Delta\boldsymbol u,\\
  \boldsymbol u(\boldsymbol x,0)
  &=\bigl(1+m(\boldsymbol x),
          \,0.5+0.35\sin(x_1)\cos(x_2)\bigr).
  \end{aligned}
  \label{eq:burgers-benchmark}
  \end{equation}
  The forward map returns both velocity components at $t=0.5$ and $t=1$ on a $32^2$ Fourier grid, using classical fourth-order Runge--Kutta time stepping with $\Delta t=0.01$ and dealiased quadratic products evaluated on a $50^2$ padded grid.
  Initial perturbations are drawn from a zero-spatial-mean
  Gaussian random field whose covariance-root Fourier multipliers are proportional to $(1+|\boldsymbol k|^2/9)^{-5/4}$ for nonzero modes.
  The constant mode is zero, and the normalization gives
  pointwise standard deviation $0.4$; this covariance root defines $\boldsymbol L$.

\paragraph{Initial-vorticity Navier--Stokes.}
On the periodic domain $[0,2\pi)^2$, the initial vorticity $m$ determines
the terminal vorticity through
\begin{equation}
\begin{aligned}
\partial_t\omega+\boldsymbol v\cdot\nabla\omega
&=100^{-1}\Delta\omega+f,
&\boldsymbol v&=(\partial_{x_2}\psi,-\partial_{x_1}\psi),\\
-\Delta\psi&=\omega,
&\omega(\boldsymbol x,0)&=m(\boldsymbol x),
\end{aligned}
\label{eq:ns-benchmark}
\end{equation}
with
$f(\boldsymbol x)=0.1[\sin(x_1+x_2)+\cos(x_1+x_2)]$.
The forward map returns $\omega(\cdot,2)$ on a $64^2$ Fourier grid, using
Crank--Nicolson/Heun time stepping with $\Delta t=0.01$. Initial conditions
are drawn from the zero-mean Gaussian random field with parameters
$\alpha=2.5$ and $\tau=7$ used by the simulator; the associated covariance
root, including its null constant Fourier mode, defines $\boldsymbol L$.
The restored recovery configuration observes 256 fixed terminal-vorticity
values with independent noise standard deviation $0.01$.

\paragraph{Darcy parameterization.}
\label{par:darcy-parameterization}

The numerical forward model is discretized on a $128\times128$ grid.
Each log-permeability field supplied to FNO and FINO is generated from
64 KL/cosine coefficients:
\[
    \boldsymbol a=\boldsymbol B\boldsymbol z,
    \qquad
    \boldsymbol B\in\mathbb R^{16{,}384\times64},
    \qquad
    \boldsymbol z\sim\mathcal N(\boldsymbol 0,\boldsymbol I_{64}).
\]
FNO and FINO therefore retain a full-grid neural-operator
representation, but the inverse problem optimizes
$\boldsymbol z\in\mathbb R^{64}$ rather than 16,384 independent field
values.

FINO's derivative labels are constructed in the operator-input
coordinates. Specifically,
\[
    \boldsymbol V_{\rm field}
    \in\mathbb R^{16{,}384\times200},
    \qquad
    \boldsymbol T
    =
    D_{\boldsymbol a}\mathcal F_{\rm phys}(\boldsymbol a)
    \boldsymbol V_{\rm field}.
\]
Thus, the 200 supervised directions are linearly independent
field-space directions, not KL-coordinate directions or randomized
score probes. During inversion, the optimized objective is
\[
    \min_{\boldsymbol z\in\mathbb R^{64}}
    \mathcal L_\theta(\boldsymbol B\boldsymbol z),
\]
and its gradient satisfies
\[
    \nabla_{\boldsymbol z}\mathcal L_\theta
    =
    \boldsymbol B^\top
    \nabla_{\boldsymbol a}\mathcal L_\theta .
\]
DINO's rank-16 input representation introduces a further reduction
within this 64-dimensional inverse parameterization.

\paragraph{Pullback to the inverse coordinates.}
Let
\[
    \widetilde{\boldsymbol J}_{\boldsymbol a}(\boldsymbol a)
    :=
    \boldsymbol\Sigma_{\rm obs}^{-1/2}
    \boldsymbol R
    D_{\boldsymbol a}\mathcal F(\boldsymbol a)
\]
denote the noise-whitened Jacobian with respect to the ambient
field input. Because
$\boldsymbol a(\boldsymbol z)=\boldsymbol B\boldsymbol z$,
the chain rule gives the inverse-coordinate Jacobian
\[
    \widetilde{\boldsymbol J}_{\boldsymbol z}(\boldsymbol z)
    =
    \widetilde{\boldsymbol J}_{\boldsymbol a}
    (\boldsymbol B\boldsymbol z)\boldsymbol B .
    \label{eq:darcy-pullback-jacobian}
\]
Consequently, the corresponding pointwise Fisher matrices satisfy
\[
\begin{aligned}
    \boldsymbol H_{\boldsymbol z}(\boldsymbol z)
    &:=
    \widetilde{\boldsymbol J}_{\boldsymbol z}(\boldsymbol z)^\top
    \widetilde{\boldsymbol J}_{\boldsymbol z}(\boldsymbol z) \\
    &=
    \boldsymbol B^\top
    \boldsymbol H_{\boldsymbol a}(\boldsymbol B\boldsymbol z)
    \boldsymbol B,
    \qquad
    \boldsymbol H_{\boldsymbol a}(\boldsymbol a)
    :=
    \widetilde{\boldsymbol J}_{\boldsymbol a}(\boldsymbol a)^\top
    \widetilde{\boldsymbol J}_{\boldsymbol a}(\boldsymbol a).
    \label{eq:darcy-pullback-fisher}
\end{aligned}
\]
Since $\boldsymbol B$ is fixed, the amortized Fisher matrices similarly
satisfy
\[
    \overline{\boldsymbol H}_{\boldsymbol z}
    =
    \boldsymbol B^\top
    \overline{\boldsymbol H}_{\boldsymbol a}
    \boldsymbol B .
\]
Thus, the field-space Fisher matrix governs sensitivity with respect
to perturbations of the full operator input, whereas
$\overline{\boldsymbol H}_{\boldsymbol z}$ governs sensitivity in the
64 coordinates optimized during Darcy inversion. The 200 supervised
directions and the ratio $200/16{,}384$ refer to the former.

\subsection{Field and observation metrics}
\label{app:output-metrics}

The full-field metric includes spatial quadrature weights:
$\boldsymbol M_{\rm out}=(2\pi/64)^2\boldsymbol I$ for scalar
Navier--Stokes output and $\boldsymbol M_{\rm out}=64^{-2}\boldsymbol I$ for the Darcy grid. The Fisher metric uses the observations and noise of the corresponding inverse problem,
$\mathcal R^\top\boldsymbol\Sigma_{\rm obs}^{-1}\mathcal R$.

\begin{figure}[t]
    \centering
    \includegraphics[width=1\linewidth]{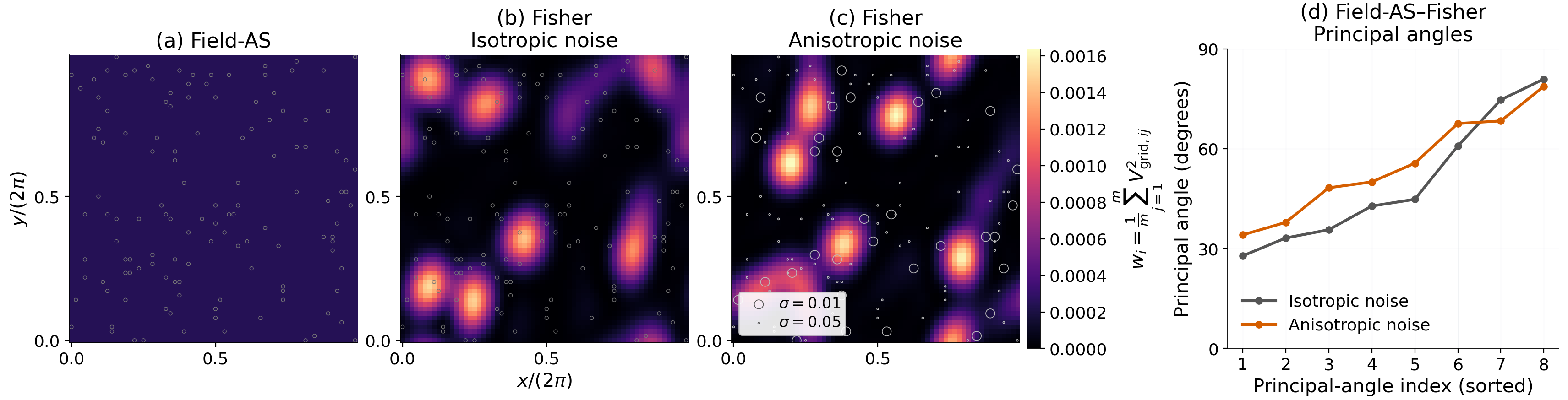}
    \caption{\textbf{Observation weighting changes the selected parameter
    directions.} For the advection--diffusion diagnostic, panels (a)--(c)
    plot the diagonal of the rank-$8$ input-subspace projector,
    $\ell_8(x)=\sum_{j=1}^{8}v_j(x)^2$, in spatial parameter coordinates.
    Brighter locations are more strongly represented in the selected
    subspace; circles mark observation sites. Panel (a) selects directions
    by solution-field sensitivity, whereas (b) and (c) use observed
    Fisher sensitivity with uniform and spatially varying noise.
    Panel (d) shows the principal angles between the field-sensitivity
    and Fisher subspaces. Even their smallest angles are about
    $28^\circ$ and $34^\circ$, respectively: observation weighting
    changes directions, not merely their scale. This geometric diagnostic
    does not itself compare inversion accuracy.}
    \label{fig:mechanism}
\end{figure}

For construction inputs $\boldsymbol a_i$, define
\[
\widehat{\boldsymbol H}_{\rm field}
=\frac1M\sum_{i=1}^M
\boldsymbol J_i^\top\boldsymbol M_{\rm out}\boldsymbol J_i,
\qquad
\widehat{\boldsymbol H}_{\rm F}
=\frac1M\sum_{i=1}^M
\boldsymbol J_i^\top\mathcal R^\top
\boldsymbol\Sigma_{\rm obs}^{-1}\mathcal R\boldsymbol J_i,
\]
where
$\boldsymbol J_i=D_{\boldsymbol a}\mathcal F(\boldsymbol a_i)
=(D_{\boldsymbol m}\mathcal F_{\rm phys})\boldsymbol L$.
Both matrices are estimated using the same construction inputs and coordinates, so Figures \ref{fig:app-full-vs-fisher} and \ref{fig:mechanism} isolate how the output metric changes the selected parameter subspace.

Pointwise and amortized spectra are not interchangeable. At any fixed input,
$\operatorname{rank}\boldsymbol H_{\rm F}(\boldsymbol a)
\leq d_{\rm obs}$, but the rank of
$\widehat{\boldsymbol H}_{\rm F}$ can exceed $d_{\rm obs}$ because observable
subspaces may rotate across construction inputs. Accordingly, plots of
sample-averaged pointwise singular values are labeled as local Jacobian
spectra; plots used to diagnose the acquired FINO basis report eigenvalues of
the empirical amortized matrices above.

\subsection{Data, training, and inversion protocol}
\label{app:protocol}

FNO and FINO share the full-field backbone, value data, optimizer, and training budget.DINO uses the reduced-basis formulation described in Section~\ref{sec:fino}. No inverse target or noisy observation is used for basis construction, training, or checkpoint selection.

Checkpoints are selected solely by held-out forward error; FNO and FINO validation errors differ by less than $0.2\%$ relatively, whereas DINO and PINO are not matched to that range. After selection, weights are frozen and methods are evaluated on paired targets, observations, noise, and optimization budgets. FNO and FINO use the same inverse variables within each benchmark. Navier--Stokes uses direct field coordinates, whereas Darcy optimizes the 64 KL/cosine coefficients defining its full-grid operator input \citep{Beskos_2017}. DINO instead performs inversion in its native learned reduced input coordinates. Ground truth parameter error is used only for evaluation, never for optimization or stopping. {Additional Burgers and trained-random protocols are specified in Appendix~\ref{rev:app:protocols}.}

Forward metrics are relative $L^2$ and spatial $H^1$ errors. Inverse metrics are physical-parameter RMSE and SSIM and the simulator-evaluated data residual defined in Section~\ref{sec:experiments}. Recovery and data fit are reported separately because a low observation residual
need not identify the physical parameter. Main-table uncertainty is across inverse targets; the synthetic rank study reports uncertainty across training seeds.

\begin{table*}[t]

\centering
\caption{\textbf{Benchmark dimensions and inversion settings.}
``Controlled study'' denotes forward-validation-matched FNO--FINO checkpoints. The FINO supervision ratio $m_{\rm field}/d_{\rm field}$ counts directions in the operator's field input, not the fraction of inverse variables supervised. The variable $d_{\rm inv}$ counts stored optimization coordinates.  L-BFGS budgets count outer steps. NIO predicts directly and has no inversion iterations.}
\label{tab:benchmark-dimensions}
\footnotesize
\setlength{\tabcolsep}{3pt}
\begin{adjustbox}{max width=\linewidth}
\begin{tabular}{@{}lcc|cccc@{}}
\toprule
Setting
& \shortstack{Navier--Stokes\\2D, Re=100}
& Darcy
& \shortstack{Burgers\\$64^2$}
& \shortstack{Burgers\\$128^2$}
& \shortstack{Navier--Stokes\\2D, Re=500}
& \shortstack{Navier--Stokes\\3D, Re=500} \\
\midrule
Controlled study
& Yes & Yes & No & No & No & No \\
Operator-input grid
& $64^2$ & $128^2$ & $64^2$ & $128^2$ & $64^2$ & $24^3$ \\
Field-input dimension, $d_{\rm field}$
& $4{,}096$ & $16{,}384$ & $4{,}096$ & $16{,}384$ & $4{,}096$ & $41{,}472$ \\
Field-space supervision rank, $m_{\rm field}$
& $400$ & $200$ & $8$ & $8$ & $8$ & $32$ \\
Supervision ratio, $m_{\rm field}/d_{\rm field}$
& $9.77\%$ & $1.22\%$ & $0.195\%$ & $0.049\%$ & $0.195\%$ & $0.077\%$ \\
Inverse-coordinate count, $d_{\rm inv}$
& $4{,}096$ & $64$ & $4{,}096$ & $16{,}384$ & $4{,}096$ & $3{,}993$ \\
Inversion optimizer
& GD & GD & L-BFGS & L-BFGS & Armijo GD & GD \\
Inversion update budget
& $2{,}501$ & $2{,}000$ & $80$ & $80$ & $500$ & $80$ \\
\bottomrule
\end{tabular}
\end{adjustbox}
\par\smallskip
\end{table*}

\begin{table*}[t]
\centering
\small
\caption{
\textbf{Notation and training configurations.}
Panel (a) distinguishes the number of value samples, derivative-labeled
inputs, Fisher-basis construction samples, score probes, and retained
supervision directions. Panel (b) reports the configurations used for
the two PDE benchmarks.
}
\label{tab:training-configurations}

\begin{tabular}{p{0.18\textwidth} p{0.76\textwidth}}
\toprule
\multicolumn{2}{l}{\textbf{(a) Definitions}} \\
\midrule
Quantity & Meaning \\
\midrule
$N$
& Number of value-training input--output pairs. \\

$N_L$
& Number of training inputs carrying derivative labels; this is not
  the number of supervised directions. \\

$M$
& Number of parameter samples used to construct the amortized Fisher
  basis. \\

$m$
& Number of retained Fisher directions supervised during training. \\

$\ell$
& Number of randomized score probes per basis-construction sample;
  this is distinct from $m$, $M$, and the number of sensors. \\

$\lambda_D^{\mathrm{raw}}$
& Coefficient multiplying the derivative term before normalization.
  Its value is meaningful only together with the normalization in the
  training loss. \\
\bottomrule
\end{tabular}

\vspace{0.8em}

\begin{tabular}{p{0.52\textwidth}cc}
\toprule
\multicolumn{3}{l}{\textbf{(b) Benchmark configurations}} \\
\midrule
Setting & Navier--Stokes & Darcy \\
\midrule
Discretization
& $64\times64$ & $128\times128$ \\

Value-training pairs, $N$
& 400 & 400 \\

Derivative-labeled inputs, $N_L$
& 400 & 400 \\

Supervision rank, $m$
& 400 & 200 \\

Directional derivative labels, $N_Lm$
& 160{,}000 & 80{,}000 \\

Fisher-basis parameter samples, $M$
& 200 & 200 \\

Score probes per basis sample, $\ell$
& 405 & 205 \\

Raw derivative coefficient,
$\lambda_D^{\mathrm{raw}}$ (\texttt{reg\_param})
& $10^{-4}$ & $10^{-3}$ \\

Batch size per GPU
& 100 & 50 \\

Number of GPUs
& 2 & 1 \\

Effective global batch size
& 200 & 50 \\

Optimizer
& AdamW & AdamW \\

Learning rate
& $8\times10^{-4}$ & $8\times10^{-4}$ \\

Weight decay
& $10^{-5}$ & $10^{-5}$ \\

Configured training duration
& 500 epochs & 200 epochs \\

Selected checkpoint epoch (zero-based)
& 210 & 198 \\

Optimizer updates at selected checkpoint
& 422 & 1{,}592 \\
\bottomrule
\end{tabular}

\vspace{0.4em}

\begin{minipage}{0.97\textwidth}
\footnotesize
Each derivative-labeled input contributes targets in $m$ directions, so $N_Lm$ is the total number of directional derivative labels.
Basis construction uses $M\ell$ score-probe VJPs under the notation
of Section~\ref{sec:fino}.
\end{minipage}
\end{table*}

Table~\ref{tab:benchmark-dimensions} summarizes the parameter dimensions, derivative-supervision ranks, and inversion budgets. Although both inputs are high-dimensional fields, the supervised Fisher directions constitute less than $10\%$ of the Navier--Stokes parameter space and less than $1.3\%$ of the ambient operator-input dimension for Darcy. For the controlled setting, to ensure that both FNO and FINO has almost the same validation error ($\pm 0.2\%$), we select checkpoint epochs (FNO/FINO), 146/198 for Darcy and 390/210 for Navier--Stokes.

\paragraph{Derivative-loss normalization.}
In the reported experiments, the effective weight in
\eqref{eq:fino-loss} is set to
$\lambda_{\rm der}=\lambda_D^{\rm raw}/E_{\rm train}$, where
\[
\bar{\boldsymbol u}_{\rm train}
:=\frac{1}{N}\sum_{n=1}^{N}\boldsymbol u_n,
\qquad
E_{\rm train}
:=\frac{1}{N}\sum_{n=1}^{N}
\|\boldsymbol u_n-\bar{\boldsymbol u}_{\rm train}\|_2^2.
\]
Here $\lambda_D^{\rm raw}$ is the unnormalized coefficient and
$E_{\rm train}>0$ measures variation in the simulated training
outputs. Both statistics are computed once from the training set
and remain fixed during optimization. This is algebraically
equivalent to using
$\lambda_D^{\rm raw}/(N_L E_{\rm train})$
in front of the derivative-error sum.

\paragraph{Observations and inversion (Darcy).}
The observation operator extracts pressure at the same 256 saved
sensor locations for every target and method.
The clean comparison uses the saved noise-free observations. Each inversion starts from $\boldsymbol\theta_0=\boldsymbol0$ and runs
2,000 ordinary fixed-step gradient-descent updates with $\eta=0.1$, retaining the final iterate.
The numerical objective is
\[
\mathcal L_{\rm num}(\boldsymbol\theta)=
\frac{1}{2n_{\rm obs}s_{\mathcal L}^2}
\|\mathcal R\mathcal F_{\rm phys}(\boldsymbol K\boldsymbol\theta)
-\boldsymbol d_{\rm obs}\|_2^2,
\qquad n_{\rm obs}=256,\quad s_{\mathcal L}=0.01,
\]
with the surrogate replacing $\mathcal F_{\rm phys}$ during surrogate
inversion.

\paragraph{Coordinate-dependent diagnostics (Darcy).}
For $\boldsymbol m=\boldsymbol K\boldsymbol\theta$, gradients satisfy
$\nabla_{\boldsymbol\theta}\mathcal L
=\boldsymbol K^\top\nabla_{\boldsymbol m}\mathcal L$.
A nonzero physical-field gradient can therefore coexist with a small
gradient in the actual optimization coordinates. Physical-field and
KL-coordinate diagnostics are reported separately.
The common-sensor spectral comparison is a separate
$64\times64$, 64-sensor diagnostic, not the discretization or observation
mask of this $128\times128$ inversion benchmark.

\paragraph{3D Navier--Stokes inversion setting.} For 3D Navier--Stokes inversion, we parameterize the initial velocity
as $a(z)=a_{\mathrm{TG}}+Lz$, where $L$ maps Gaussian white coordinates
to mean-zero, divergence-free Fourier perturbations with $|k_i|\leq5$,
evaluated on the $24^3$ grid. This uses $3\times11^3=3{,}993$ stored
coordinates, corresponding to $2{,}660$ independent physical degrees
of freedom. Starting from the Taylor--Green field ($z=0$), we minimize
the observation misfit plus the Gaussian-prior penalty
$\tfrac12\|z\|_2^2$; NIO instead predicts the field directly.

\paragraph{Experiment setting on Burgers} The Burgers study uses a $32\times32$ grid, 32 training inputs, 16 validation inputs and 16 forward-test inputs. Inversion observes 64 sites. Iterative methods use zero initialization and 80 L-BFGS steps; DINO has rank-16 input and rank-32 output-POD bottlenecks. Forward accuracy is not matched.

The rank-16 Random-JVP checkpoint uses 16 fixed orthonormal random directions and two sampled directions per minibatch, batch size four, 300 epochs (2,400 updates), and seed seven. The best validation checkpoint is at epoch 300: validation $L^2=0.0375003$, test $L^2=0.0389593$, and test spatial $H^1=0.151770$. The same frozen checkpoint is used for 100-target inversion.

\subsection{Score-probe Fisher construction and label cost}
\label{app:fisher-acquisition}

Let
$\boldsymbol h(\boldsymbol a):=\mathcal R\mathcal F(\boldsymbol a)$ and
\[
\widetilde{\boldsymbol J}(\boldsymbol a)
:=
\boldsymbol\Sigma_{\rm obs}^{-1/2}
D_{\boldsymbol a}\boldsymbol h(\boldsymbol a).
\]
Under the Gaussian observation model,
\[
\boldsymbol z
:=
\boldsymbol\Sigma_{\rm obs}^{-1/2}
\bigl(\boldsymbol y-\boldsymbol h(\boldsymbol a)\bigr)
\sim
\mathcal N(\boldsymbol 0,\boldsymbol I_{d_{\rm obs}}).
\]
The conditional score is
\begin{equation}
\boldsymbol s(\boldsymbol a,\boldsymbol y)
:=
\nabla_{\boldsymbol a}\log p(\boldsymbol y\mid\boldsymbol a)
=
\widetilde{\boldsymbol J}(\boldsymbol a)^\top\boldsymbol z,
\label{eq:score-probe}
\end{equation}
and therefore
\begin{equation}
\E_{\boldsymbol y\mid\boldsymbol a}
\left[
\boldsymbol s(\boldsymbol a,\boldsymbol y)
\boldsymbol s(\boldsymbol a,\boldsymbol y)^\top
\right]
=
\widetilde{\boldsymbol J}(\boldsymbol a)^\top
\widetilde{\boldsymbol J}(\boldsymbol a)
=
\boldsymbol H_{\rm F}(\boldsymbol a).
\label{eq:score-fisher-factorization}
\end{equation}
Thus, Gaussian score probes provide unbiased rank-one samples of the
pointwise Fisher matrix.

For construction inputs
$\boldsymbol a_1,\ldots,\boldsymbol a_M
\overset{\mathrm{iid}}{\sim}\mu$, draw independent matrices
\[
\boldsymbol Z_i
=
[\boldsymbol z_{i1},\ldots,\boldsymbol z_{i\ell}]
\in\R^{d_{\rm obs}\times\ell},
\qquad
\boldsymbol z_{ik}
\overset{\mathrm{iid}}{\sim}
\mathcal N(\boldsymbol0,\boldsymbol I_{d_{\rm obs}}),
\]
and define
\[
\boldsymbol q_{ik}
:=
\widetilde{\boldsymbol J}(\boldsymbol a_i)^\top
\boldsymbol z_{ik},
\qquad
\boldsymbol Q
:=
\frac{1}{\sqrt{M\ell}}
[\boldsymbol q_{11},\ldots,\boldsymbol q_{M\ell}].
\]
The resulting estimator is
\begin{equation}
\widehat{\boldsymbol H}_{\rm F}
:=
\boldsymbol Q\boldsymbol Q^\top
=
\frac{1}{M\ell}
\sum_{i=1}^{M}\sum_{k=1}^{\ell}
\boldsymbol q_{ik}\boldsymbol q_{ik}^\top.
\label{eq:score-probe-estimator}
\end{equation}
Conditioned on the construction inputs,
\begin{equation}
\E_{\boldsymbol Z}
\left[
\widehat{\boldsymbol H}_{\rm F}
\mid
\boldsymbol a_1,\ldots,\boldsymbol a_M
\right]
=
\frac{1}{M}
\sum_{i=1}^{M}
\boldsymbol H_{\rm F}(\boldsymbol a_i),
\label{eq:score-probe-conditional}
\end{equation}
and consequently
\begin{equation}
\E_{\boldsymbol a,\boldsymbol Z}
\left[
\widehat{\boldsymbol H}_{\rm F}
\right]
=
\bar{\boldsymbol H}_{\rm F}.
\label{eq:score-probe-unbiasedness}
\end{equation}

If
$\boldsymbol Q=\boldsymbol U\boldsymbol S\boldsymbol W^\top$, then
\[
\widehat{\boldsymbol H}_{\rm F}
=
\boldsymbol U\boldsymbol S^2\boldsymbol U^\top.
\]
Hence the acquired Fisher basis is
\[
\hat{\boldsymbol V}_m
:=
\boldsymbol U_{:,1:m}.
\]
A thin or randomized SVD may be used to compute these vectors
\citep{halko2011randomized,martinsson2011randomized}.
The observation-probe count $\ell$ controls Monte Carlo accuracy; it is
not the oversampling parameter of a randomized SVD.

Each $\boldsymbol q_{ik}$ requires one VJP with observation-space
cotangent
\[
\mathcal R^\top
\boldsymbol\Sigma_{\rm obs}^{-1/2}\boldsymbol z_{ik}.
\]
Thus, basis construction uses $M\ell$ VJP directions. If the physical
parameterization is
$\boldsymbol m=\boldsymbol m_0+\boldsymbol L\boldsymbol a$, then
\begin{equation}
\boldsymbol q_{ik}
=
\boldsymbol L^\top
D_{\boldsymbol m}\mathcal F_{\rm phys}(\boldsymbol m_i)^\top
\mathcal R^\top
\boldsymbol\Sigma_{\rm obs}^{-1/2}\boldsymbol z_{ik}.
\label{eq:physical-score-probe}
\end{equation}

After fixing $\hat{\boldsymbol V}_m$, generating the full-output
directional targets in~\eqref{eq:directional-targets} requires
$N_Lm$ JVP directions and stores $N_Ld_{\rm out}m$ derivative entries. These operation counts distinguish score-probe VJPs for basis construction from full-output JVPs for
label generation.

{
\paragraph{Factorization cost.}
Put $d=d_{\rm in}$ and $k=M\ell$, and let $t\geq m$ be the number of constructed basis directions. A dense thin SVD costs $O(dk\min(d,k))$. Randomized SVD with width
$b=t+s\leq\min(d,k)$, oversampling $s$, and $q$ power iterations costs
\[
O\bigl((q+1)dkb+(q+1)(d+k)b^2\bigr)
\]
for dense multiplication and orthogonalization
\citep{halko2011randomized,martinsson2011randomized}.
Materializing $Q$ still uses $O(dk)$ entries, with typical additional storage $O((d+k)b)$; streaming savings are not assumed. Enumerating the observed Jacobian requires $Md_{\rm obs}$ VJPs, so probing reduces this count only when $\ell<d_{\rm obs}$.
\par}

\subsection{Hyperparameter setting}
\label{sec:app-hyperparameter}

  \begin{table*}[t]
  \centering
  \caption{
  Neural-network architectures for Navier--Stokes
  ($64\times64$ discretization).
  FNO and FINO share the same architecture but differ in training loss.
  Parameter counts include trainable real scalars and exclude fixed
  coordinate features, input bases, and POD bases.
  }
  \label{tab:architecture-ns}
  \small
  \resizebox{\textwidth}{!}{
  \begin{tabular}{lcccc}
  \toprule
  Setting & FNO & FINO & DINO & PINO \\
  \midrule
  Backbone
  & PhysicsNeMo FNO & PhysicsNeMo FNO
  & Reduced residual MLP & Coordinate FNO \\
  Input field
  & Initial vorticity & Initial vorticity
  & Initial vorticity & Initial vorticity \\
  Output field
  & Final vorticity & Final vorticity
  & Final vorticity & Final vorticity \\
  Physical input/output channels
  & $1/1$ & $1/1$ & $1/1$ & $1/1$ \\
  Input/output reduction ranks
  & None & None & $16/64$ & None \\
  Fourier blocks
  & 5 & 5 & -- & 3 \\
  Retained Fourier modes per block
  & $32\times32$ & $32\times32$ & -- & $12\times12$ \\
  Hidden width
  & 64 & 64 & 256 & 16 \\
  Additional coordinate channels
  & 2 & 2 & 0 & 4 \\
  Input lifting / first affine map
  & $3\to32\to64$ & $3\to32\to64$
  & $16\to256$ & $5\to16$ \\
  Output decoder / last affine map
  & $64\to128\to1$ & $64\to128\to1$
  & $256\to64$ + fixed POD & $16\to1$ \\
  Hidden activation
  & GELU & GELU & ELU & $\tanh$ \\
  Decoder hidden activation
  & SiLU & SiLU & -- & -- \\
  Spatial padding
  & 0 & 0 & -- & 0 \\
  Dropout / batch normalization
  & None & None & None & None \\
  Derivative-supervision directions
  & 0 & 400 & 16 & 0 \\
  Trainable parameters used in inversion
  & 83,917,569 & 83,917,569 & 152,384 & 443,297 \\
  Total trainable parameters during training
  & 83,917,569 & 83,917,569 & 152,384 & 1,773,188 \\
  \bottomrule
  \end{tabular}
  }
  \end{table*}

  \begin{table*}[t]
  \centering
  \caption{
  Neural-network architectures for Darcy
  ($128\times128$ discretization).
  The parameter field is log-permeability, and the predicted state
  is the hydraulic-head field.
  Parameter counts follow Table~\ref{tab:architecture-ns}.
  }
  \label{tab:architecture-darcy}
  \small
  \resizebox{\textwidth}{!}{
  \begin{tabular}{lcccc}
  \toprule
  Setting & FNO & FINO & DINO & PINO \\
  \midrule
  Backbone
  & PhysicsNeMo FNO & PhysicsNeMo FNO
  & Reduced residual MLP & Coordinate FNO \\
  Input field
  & Log-permeability & Log-permeability
  & Log-permeability & Log-permeability \\
  Output field
  & Hydraulic head & Hydraulic head
  & Hydraulic head & Hydraulic head \\
  Physical input/output channels
  & $1/1$ & $1/1$ & $1/1$ & $1/1$ \\
  Input/output reduction ranks
  & None & None & $16/64$ & None \\
  Fourier blocks
  & 4 & 4 & -- & 4 \\
  Retained Fourier modes per block
  & $20\times20$ & $20\times20$ & -- & $20\times20$ \\
  Hidden width
  & 64 & 64 & 256 & 64 \\
  Additional coordinate channels
  & 2 & 2 & 0 & 4 \\
  Input lifting / first affine map
  & $3\to32\to64$ & $3\to32\to64$
  & $16\to256$ & $5\to64$ \\
  Output decoder / last affine map
  & $64\to256\to1$ & $64\to256\to1$
  & $256\to64$ + fixed POD & $64\to1$ \\
  Hidden activation
  & GELU & GELU & ELU & $\tanh$ \\
  Decoder hidden activation
  & SiLU & SiLU & -- & -- \\
  Spatial padding
  & 0 & 0 & -- & 0 \\
  Dropout / batch normalization
  & None & None & None & None \\
  Derivative-supervision directions
  & 0 & 200 & 16 & 0 \\
  Trainable parameters
  & 26,250,177 & 26,250,177 & 152,384 & 26,231,489 \\
  \bottomrule
  \end{tabular}
  }
  \end{table*}

  \paragraph{FNO and FINO.}
  Both methods use the same PhysicsNeMo FNO architecture within each
  benchmark. Two spatial coordinates in $[0,1]^2$ are concatenated
  with the scalar input field.
  The lifting network comprises two pointwise affine maps with
  an intervening GELU activation.
  Each Fourier block adds a spectral convolution to a learned
  pointwise linear transformation.
  GELU follows every Fourier block except the last.
  The pointwise output decoder has one SiLU hidden layer and a
  linear scalar output.
  The archived FNO and FINO models use unnormalized physical
  input and output fields.

\paragraph{DINO.}
DINO~\citep{dino, dedeep} uses a rank-16 input basis and a rank-64 POD output basis.
Its reduced network has three hidden layers of width 256, ELU
activations, and one residual connection:
\[
\begin{aligned}
\boldsymbol h_1&=\operatorname{ELU}(\boldsymbol W_1\boldsymbol z+\boldsymbol b_1),&
\boldsymbol h_2&=\operatorname{ELU}(\boldsymbol W_2\boldsymbol h_1+\boldsymbol b_2),\\
\boldsymbol h_3&=\operatorname{ELU}(\boldsymbol h_1+
\boldsymbol W_3\boldsymbol h_2+\boldsymbol b_3),&
\widehat{\boldsymbol c}&=\boldsymbol W_4\boldsymbol h_3+\boldsymbol b_4.
\end{aligned}
\]
The full-field prediction is
\[
\widehat{\boldsymbol u}
=\bar{\boldsymbol u}+s_u\boldsymbol U_{\rm POD}\widehat{\boldsymbol c},
\qquad
s_u=\max\left\{
\left(\frac{1}{N d_{\rm out}}\sum_{i=1}^N
\|\boldsymbol u_i-\bar{\boldsymbol u}\|_2^2\right)^{1/2},10^{-8}
\right\},
\]
where the mean, scalar scale, and POD basis are computed from training
outputs only. For Navier--Stokes, the physical input is whitened by
the prior-root pseudoinverse and projected onto the rank-16 input
basis. For Darcy, the encoder is
$\boldsymbol z=\boldsymbol V_{\rm AS}^{\top}
\boldsymbol K^\dagger\boldsymbol m$, where
$\boldsymbol K\in\mathbb R^{128^2\times64}$ maps KL coefficients to the
log-permeability field and
$\boldsymbol V_{\rm AS}\in\mathbb R^{64\times16}$ is the input basis.
This encoding is linear; it does not apply a tanh transformation.

\paragraph{PINO.}
PINO~\citep{li2024physics} uses a coordinate-augmented Fourier network with a pointwise
linear lifting layer, spectral-plus-pointwise hidden blocks with
tanh activations, and a single linear output projection.
For Navier--Stokes, the four coordinate features are
$(\sin x_1,\cos x_1,\sin x_2,\cos x_2)$.
Four independent networks predict the states at
$t\in\{0.5,1,1.5,2\}$, while the state at $t=0$ is the given input.
Each network uses width 16, three Fourier blocks, and 12 retained
modes per spatial axis; inversion uses the terminal-time network.
The Darcy network uses width 64, four Fourier blocks, and 20 modes
per axis. Its coordinate features are
$(\xi_1,\xi_2,\xi_1^2,\xi_2^2)$, with
$\xi_j=2(j+\tfrac12)/128-1$ for grid indices $j=0,\ldots,127$;
input and output normalization constants are computed from training
data. Thus, FNO and FINO form the architecture-matched comparison;
DINO and PINO are architectural references rather than additional
architecture-matched ablations.

\section{Results}
\label{app:results}

\begin{table*}[t]
\centering
\small
\setlength{\tabcolsep}{3.5pt}
\caption{
\textbf{Inverse recovery with and without observation noise.}
Values are mean $\pm$ sample standard deviation over 100 unseen inverse
targets paired across methods. The noisy observations use
$\epsilon\sim\mathcal N(0,\sigma^2 I)$ with $\sigma=0.01$, corresponding
to $1\%$ of the RMS training-observation scale; $\sigma=0$ denotes
noiseless observations. Checkpoints, targets, initializations, and
inversion settings are unchanged between noise levels. Validation
$L^2$ errors are included to document checkpoint selection.
Bold indicates the best inverse-recovery mean for each PDE and noise level.
}
\label{tab:noise-results}
\resizebox{\textwidth}{!}{
\begin{tabular}{llc|ccc|ccc}
\toprule
& & &
\multicolumn{3}{c|}{Noiseless, $\sigma=0$} &
\multicolumn{3}{c}{Noisy, $\sigma=0.01$} \\
\cmidrule(lr){4-6}\cmidrule(lr){7-9}
PDE & Method &
Validation $L^2\downarrow$ &
RMSE $\downarrow$ & SSIM $\uparrow$ & Residual $\downarrow$ &
RMSE $\downarrow$ & SSIM $\uparrow$ & Residual $\downarrow$ \\
\midrule
Navier--Stokes
& FNO
& 0.05947
& $0.1873\pm0.0323$ & $0.2909\pm0.0801$ & $0.1403\pm0.0244$
& $0.1873\pm0.0323$ & $0.2909\pm0.0801$ & $0.1403\pm0.0244$ \\
& DINO
& 0.27604
& $0.1430\pm0.0272$ & $0.4091\pm0.1008$ & $0.0952\pm0.0127$
& $0.1430\pm0.0272$ & $0.4091\pm0.1008$ & $0.0952\pm0.0127$ \\
& PINO
& 0.03776
& $0.1226\pm0.0323$ & $0.4868\pm0.1111$ & $0.0562\pm0.0117$
& $0.1226\pm0.0323$ & $0.4866\pm0.1111$ & $0.0563\pm0.0117$ \\
& FINO
& 0.05939
& $\mathbf{0.1071\pm0.0294}$ &
  $\mathbf{0.5734\pm0.1183}$ &
  $\mathbf{0.0490\pm0.0067}$
& $\mathbf{0.1071\pm0.0294}$ &
  $\mathbf{0.5733\pm0.1182}$ &
  $\mathbf{0.0491\pm0.0067}$ \\
\midrule
Darcy
& FNO
& 0.009236
& $\mathbf{0.1997\pm0.0344}$ &
  $\mathbf{0.5549\pm0.0887}$ &
  $0.00487\pm0.00110$
& $\mathbf{0.2146\pm0.0352}$ &
  $\mathbf{0.5176\pm0.0876}$ &
  $\mathbf{0.00736\pm0.00077}$ \\
& DINO
& 0.008804
& $0.2724\pm0.0359$ &
  $0.3559\pm0.0890$ &
  $\mathbf{0.00456\pm0.00081}$
& $0.2739\pm0.0372$ &
  $0.3536\pm0.0901$ &
  $0.00737\pm0.00062$ \\
& PINO
& 0.008558
& $0.2113\pm0.0387$ &
  $0.5314\pm0.0846$ &
  $0.00457\pm0.00255$
& $0.2266\pm0.0394$ &
  $0.4910\pm0.0871$ &
  $\mathbf{0.00736\pm0.00217}$ \\
& FINO
& 0.009222
& $0.2094\pm0.0394$ &
  $0.5422\pm0.0792$ &
  $0.00530\pm0.00116$
& $0.2259\pm0.0419$ &
  $0.4960\pm0.0837$ &
  $0.00767\pm0.00090$ \\
\bottomrule
\end{tabular}
}
\end{table*}

\subsection{Inversion Results from Table~\ref{tab:main-results}}

\begin{figure}
    \centering
    \includegraphics[width=1\linewidth]{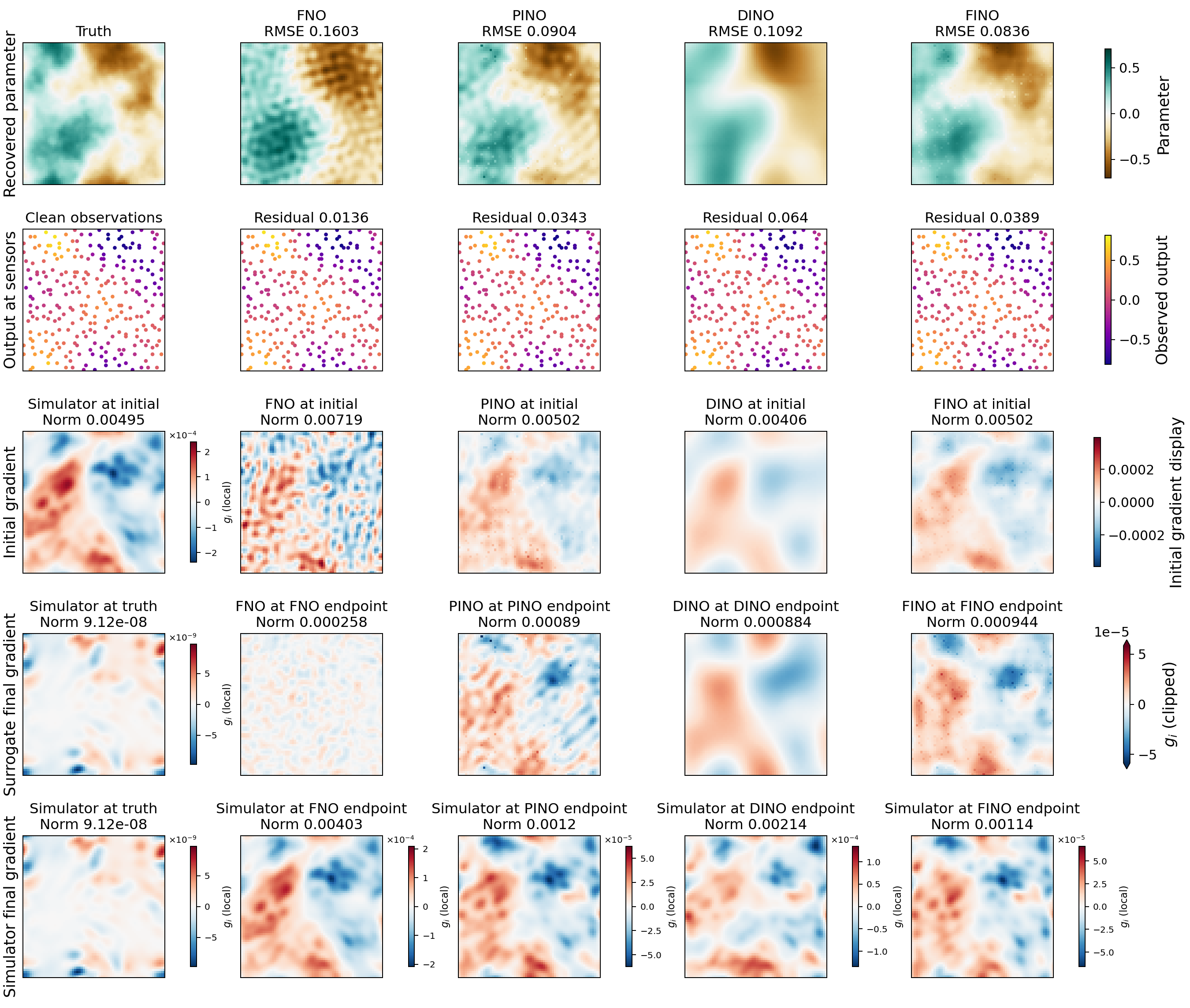}
    \caption{\textbf{Representative Navier--Stokes inversion.}
    Columns: truth or simulator, then FNO, PINO, DINO, and FINO.
    \emph{Row~1:} recovered initial vorticity with parameter RMSE; FINO is
    lowest (0.0836), FNO highest (0.1603). \emph{Row~2:} predicted outputs
    at the 256 sensors with data residual; FNO fits the data best (0.0136)
    while recovering the parameter worst. \emph{Row~3:} likelihood gradient
    at the common initial iterate under the simulator (left) and each
    surrogate; FNO's gradient is high-frequency noise with norm 0.00719
    against the simulator's 0.00495, whereas FINO's matches in structure
    and norm (0.00502). \emph{Rows~4 and~5:} gradient at each method's own
    endpoint, under the surrogate (row~4, shared clipped scale) and under
    the simulator at the same point (row~5); the left column shows the
    simulator at the truth. FNO's own gradient nearly vanishes (0.000258)
    while the simulator gradient at its endpoint is the largest of all
    methods (0.00403), so FNO stops where the true likelihood is not
    stationary. At FINO's endpoint the two gradients agree (0.000944 and
    0.00114) and the simulator gradient is the smallest. Norms are
    Euclidean over the grid. Values are for this target; Table~\ref{tab:main-results} reports means over 100 targets.}
    \label{fig:app-main-fig}
\end{figure}

\begin{figure}
    \centering
    \includegraphics[width=1\linewidth]{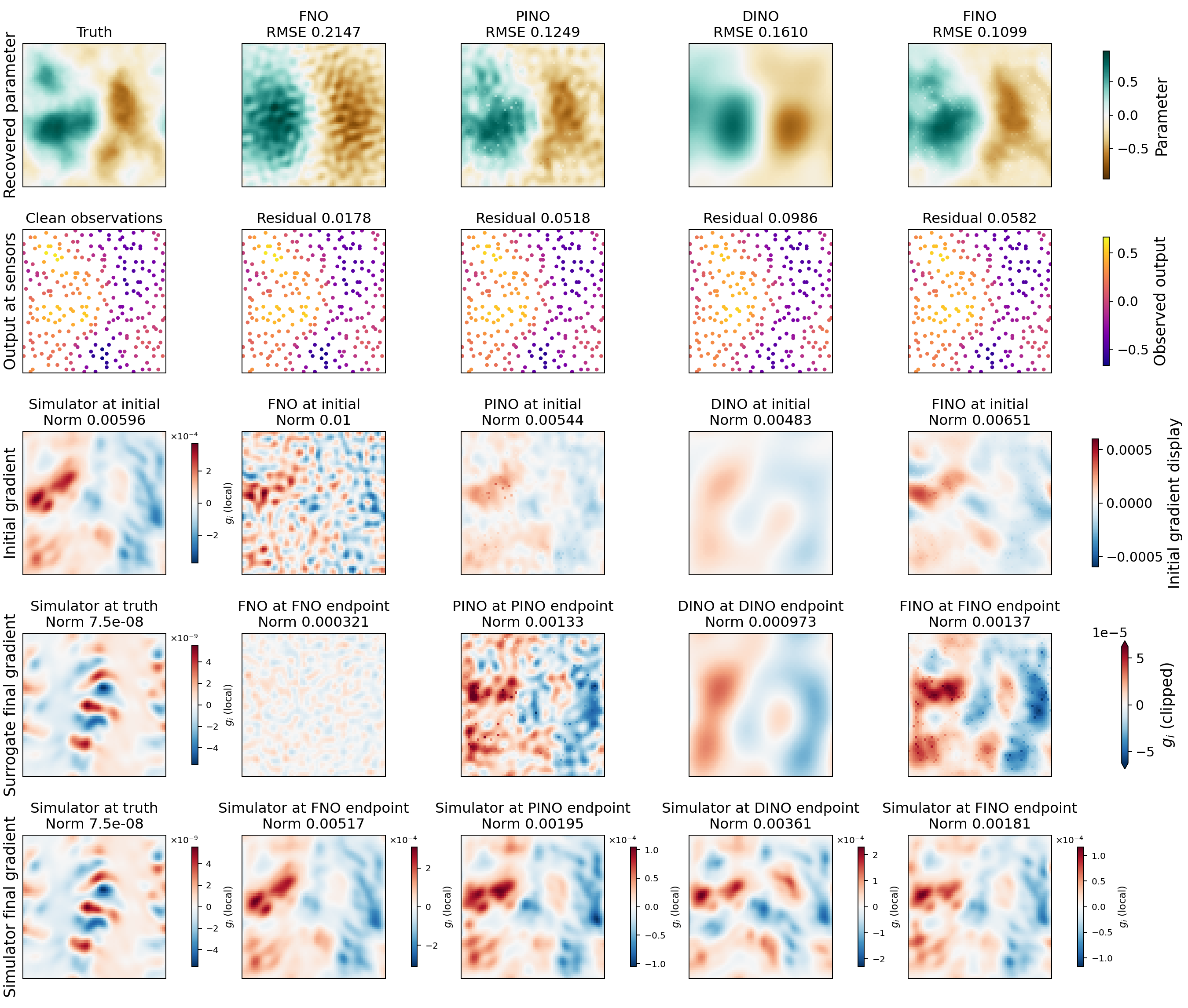}
    \caption{\textbf{Second Navier--Stokes inversion example.} Layout as in
    Figure~\ref{fig:app-main-fig}. The same pattern holds on a different
    target: FINO recovers the parameter best (RMSE 0.1099 versus 0.2147
    for FNO) while FNO again has the smallest data residual (0.0178). At
    the initial iterate, FNO's gradient norm (0.01) is nearly double the
    simulator's (0.00596) and is spatially noisy; FINO's (0.00651) tracks
    the simulator. At the endpoints, FNO's own gradient is 0.000321 but the
    simulator gradient there is 0.00517, the largest of all methods; at
    FINO's endpoint the surrogate and simulator gradients are 0.00137 and
    0.00181, the closest pair and the smallest simulator gradient.}
    \label{fig:app-ns-result2}
\end{figure}

\begin{figure}
    \centering
    \includegraphics[width=1\linewidth]{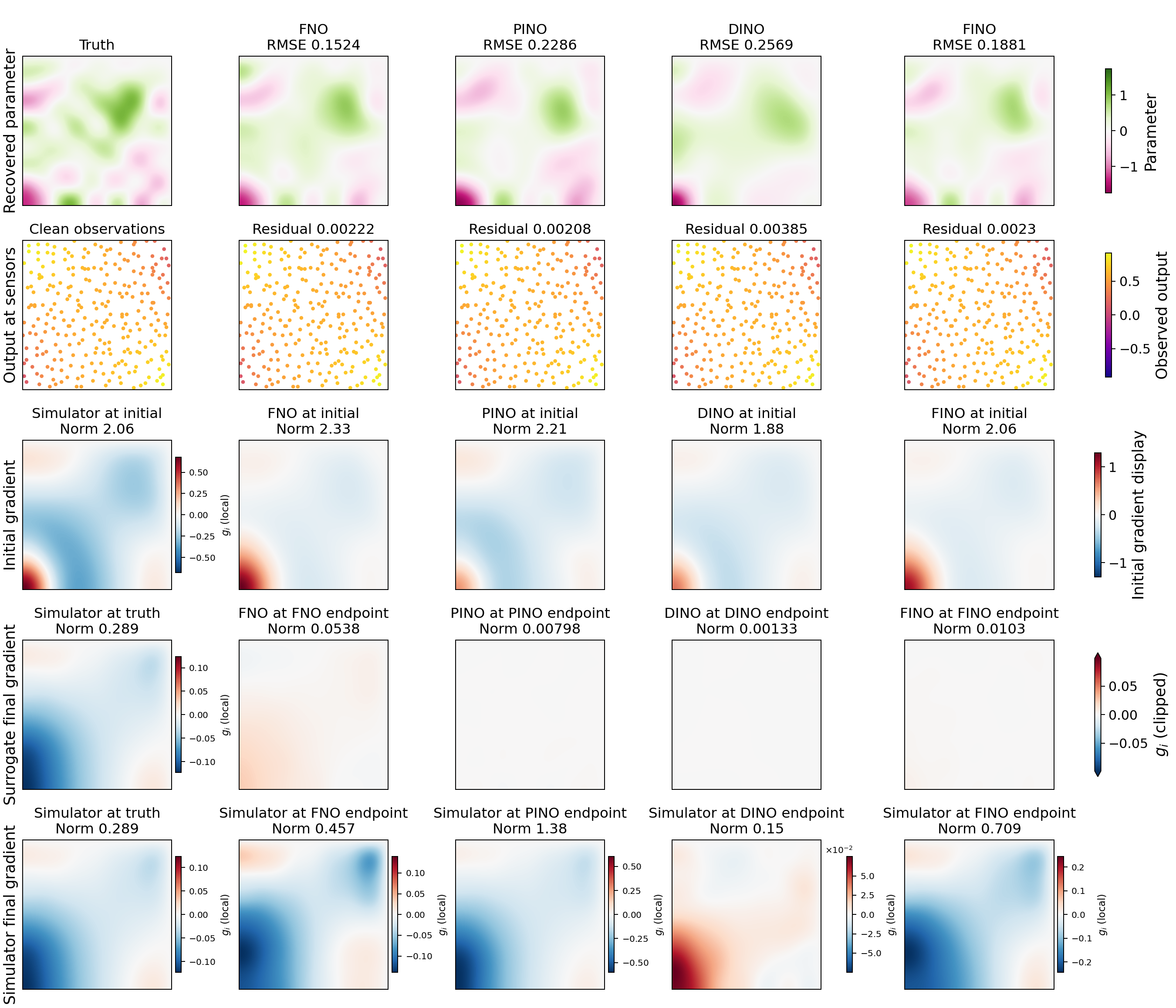}
    \caption{\textbf{Representative Darcy inversion.} Layout as in
    Figure~\ref{fig:app-main-fig}, with recovered log-permeability in
    row~1 and pressure at the 256 sensors in row~2; inversion optimizes
    the 64 KL coefficients. Unlike Navier--Stokes, FNO recovers the
    parameter best (RMSE 0.1524), and FNO, PINO, and FINO
    reach nearly the same data residual (0.0021 to 0.0023). All methods
    underestimate the amplitude of the truth. \emph{Row~3:} at the initial
    iterate every surrogate already reproduces the simulator gradient in
    spatial structure, and FINO's norm equals the simulator's (2.06):
    the leading observation-sensitive directions are captured by
    value-only training, so Fisher-directed supervision has little to
    add. \emph{Rows~4 and~5:} at each method's own endpoint the surrogate
    gradient has collapsed (0.0013 to 0.054) while the simulator gradient
    at the same point remains large (0.15 to 1.38) and exceeds its value
    at the truth. All four surrogates, FINO included, stop at points that
    are not stationary for the true likelihood, and FINO's endpoint
    gradient under the simulator (0.709) is not smaller than FNO's
    (0.457). Surrogate stationarity therefore does not certify recovery on
    this problem, and the remaining differences between methods are not
    explained by initial-gradient accuracy. Table~\ref{tab:main-results}
    reports means over 100 targets.}
    \label{fig:app-result-darcy}
\end{figure}

\begin{figure}
    \centering
    \includegraphics[width=1\linewidth]{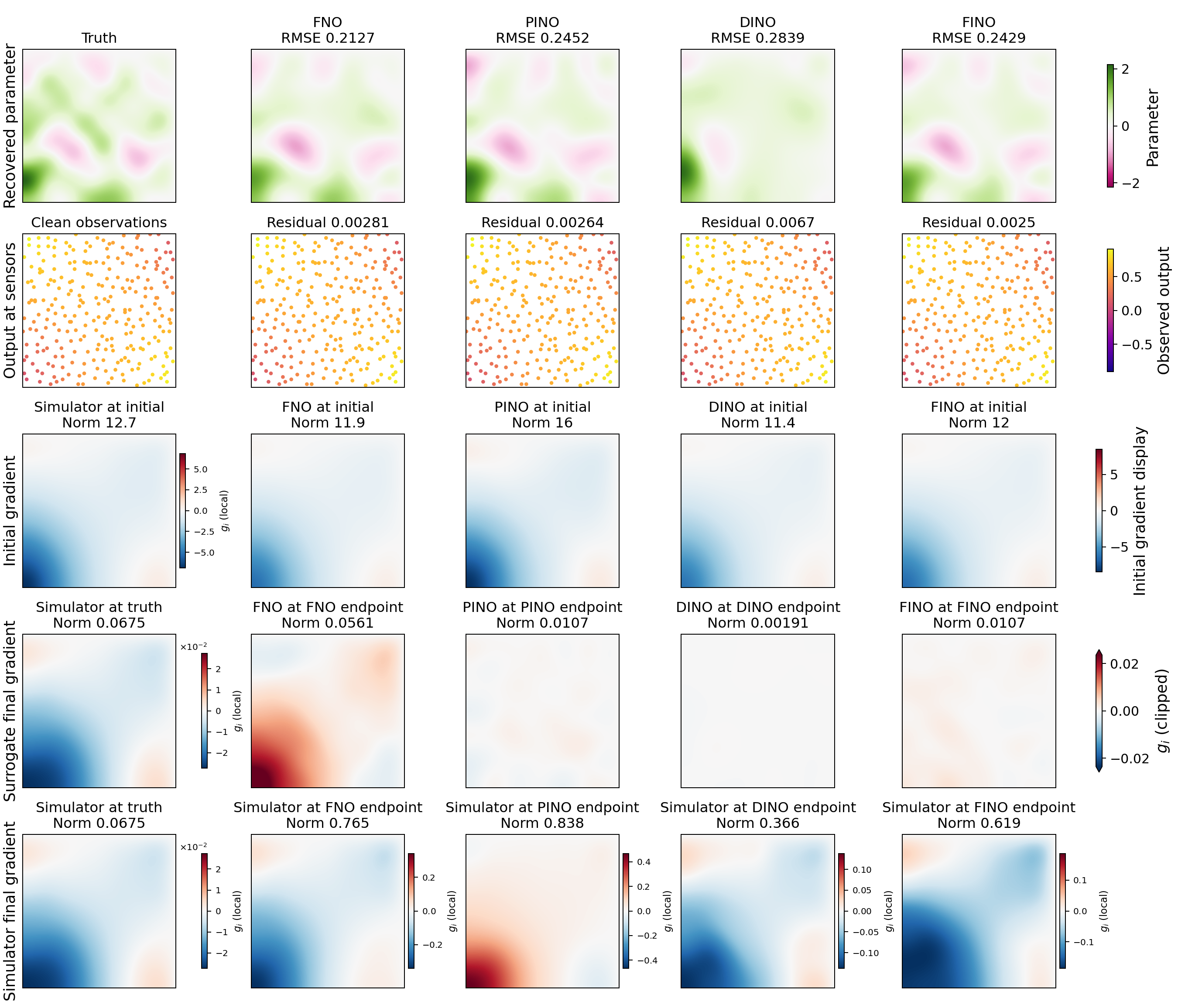}
    \caption{\textbf{Second Darcy inversion example.} Layout as in
    Figure~\ref{fig:app-result-darcy}. FNO again recovers the parameter
    best (RMSE 0.2127), with FINO attaining the smallest data
    residual (0.0025). The initial gradients of all surrogates match the
    simulator's (norms 11.4 to 16 against 12.7), and at every endpoint the
    surrogate gradient is small (0.0019 to 0.056) while the simulator
    gradient is large (0.37 to 0.84). The picture is the same as in
    Figure~\ref{fig:app-result-darcy}: derivative supervision changes
    neither the initial gradient agreement nor the endpoint mismatch.}
    \label{fig:app-result-darcy2}
\end{figure}

Figures~\ref{fig:app-main-fig}--\ref{fig:app-result-darcy2}
compare the parameters recovered by four surrogate methods and the
likelihood gradients evaluated at the initial and final inversion
iterates. The fourth and fifth rows evaluate the surrogate and
numerical-simulator gradients at the same method-specific final
iterate, thereby isolating gradient disagreement from differences in
the evaluation point.

\subsection{Spectral and inverse-trajectory diagnostics}
\label{app:mechanism-diagnostics}

\paragraph{Fisher spectral decay.}
Figure~\ref{fig:app-PDErank} compares Navier--Stokes and Darcy under a
common 64-sensor diagnostic. Under this shared observation and noise
model, the Navier--Stokes sensitivity spectrum decays more slowly,
indicating that inverse-relevant sensitivity is distributed across
more parameter directions. This diagnostic is separate from the
benchmark inversion configurations and is intended to compare
spectral structure rather than recovery performance directly.

Figure~\ref{fig:PDErank-recovery} isolates this mechanism using
synthetic maps with the same dimension, singular vectors, and null
space but different spectral decay. Relative to value-only training,
recovery improves through larger supervision ranks under slow decay,
whereas the steep-decay improvement is largest near $m=4$ and then
weakens. Likelihood-gradient error follows a different rank
dependence. Equation~\eqref{eq:spectral-gradient-benefit} explains
that improvements in directional derivative accuracy are weighted by
the corresponding Fisher eigenvalues, while
Theorem~\ref{thm:restricted-fisher-recovery} connects directional
error to likelihood-solution recovery. Neither result guarantees
monotone improvement with $m$, because forward error, weakly informed
directions, and optimization behavior may also change. Because the
experiment uses only three training seeds, its intervals support a
qualitative spectral-decay conclusion rather than a precise
optimal-rank claim.

\begin{figure}
    \centering
    \includegraphics[width=1\linewidth]{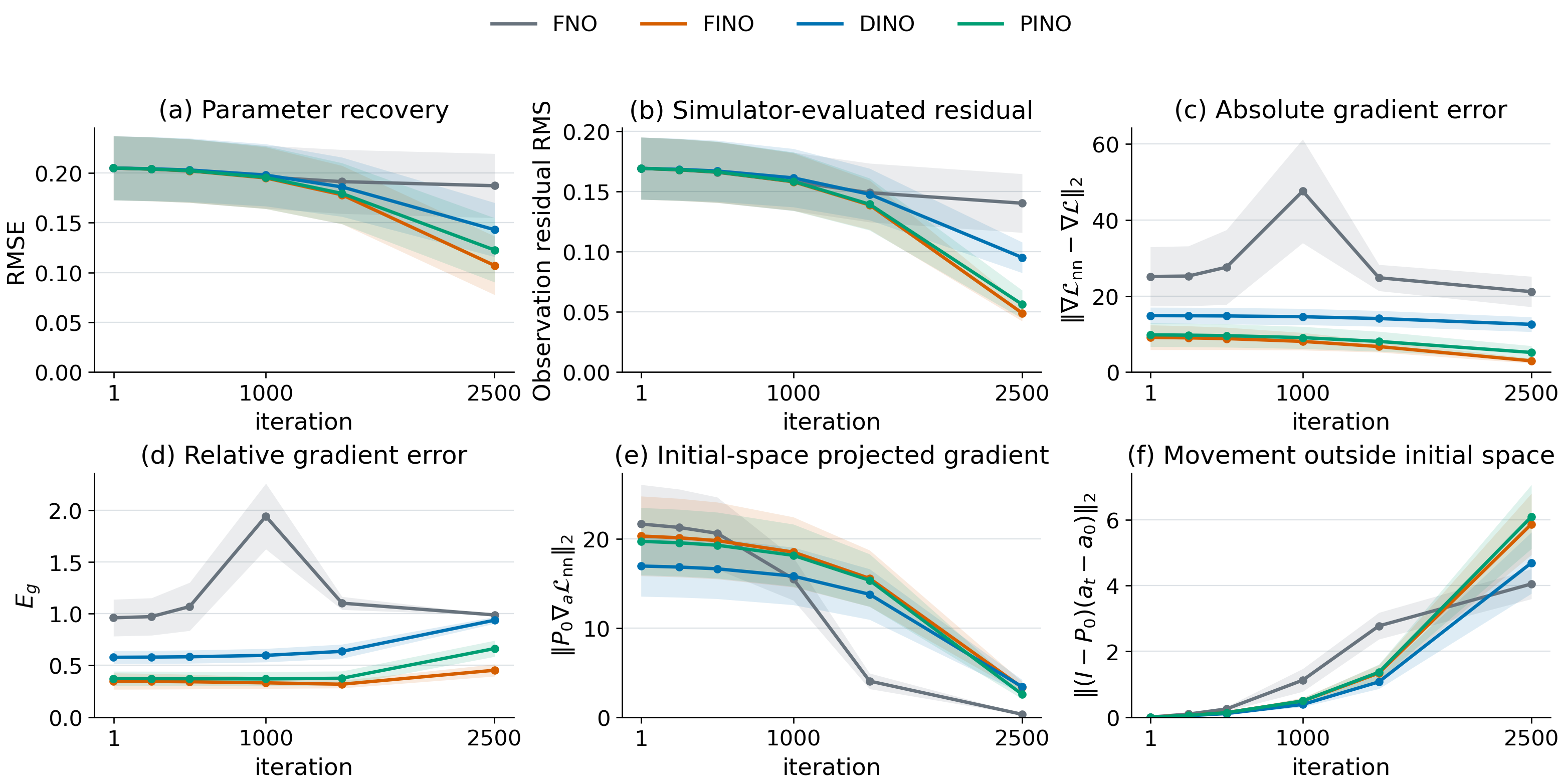}
    \includegraphics[width=1\linewidth]{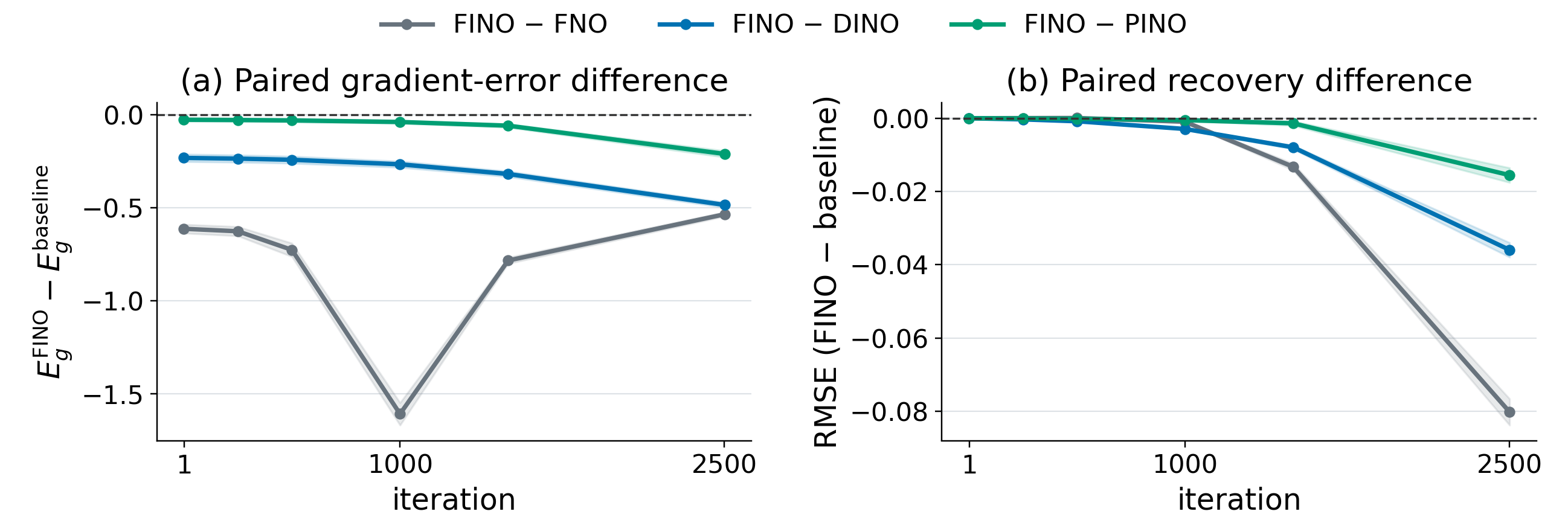}
    \includegraphics[width=1\linewidth]{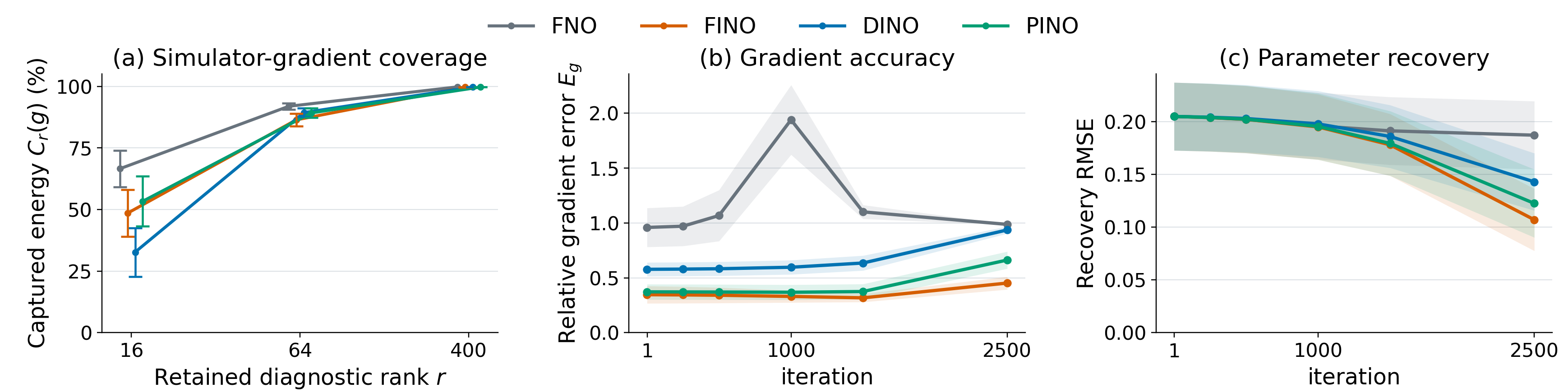}
    \caption{\textbf{Navier--Stokes inverse-trajectory diagnostics.}
The top block reports parameter RMSE, simulator-evaluated observation
residual, absolute and relative likelihood-gradient errors, gradient
magnitude in the rank-$16$ local Fisher space at initialization, and
movement outside that fixed space. FINO maintains the smallest
likelihood-gradient disagreement and attains the lowest recovery error,
whereas FNO develops substantially larger gradient error.
The middle block shows paired FINO-minus-baseline differences in
relative gradient error and recovery RMSE; negative values favor FINO.
The bottom block reports simulator-gradient energy captured by nested
ranks of the fixed FINO basis, together with the corresponding
gradient-error and recovery trajectories. The diagnostic rank is varied
only in post-processing and does not retrain any surrogate. These
nonlinear diagnostics are consistent with, but are not direct
measurements of, the affine recovery bound.}
\label{fig:ns-own-trajectories}
    \label{fig:app-all-ns}
\end{figure}

\begin{figure}
    \includegraphics[width=1\linewidth]{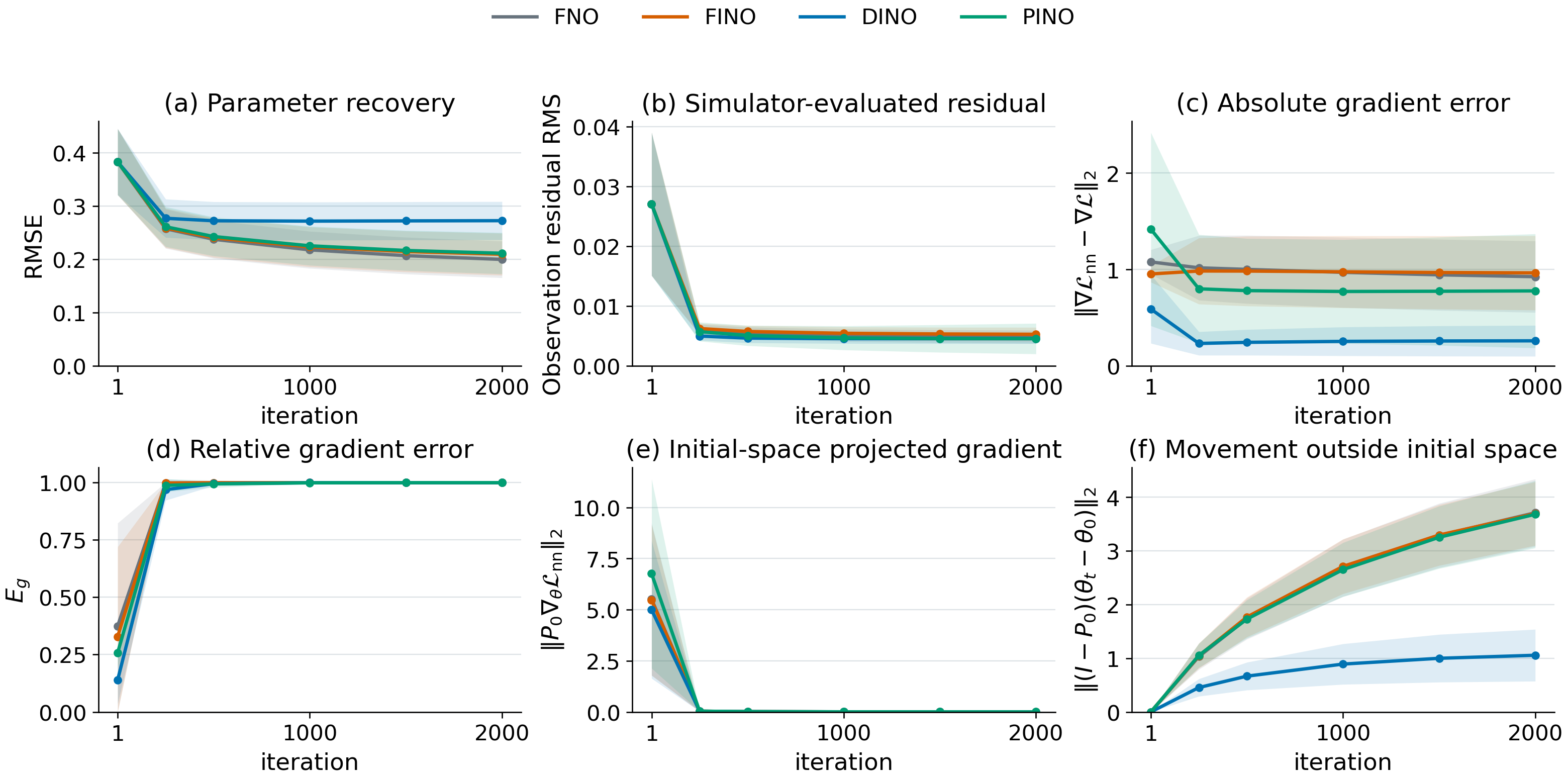}
    \includegraphics[width=1\linewidth]{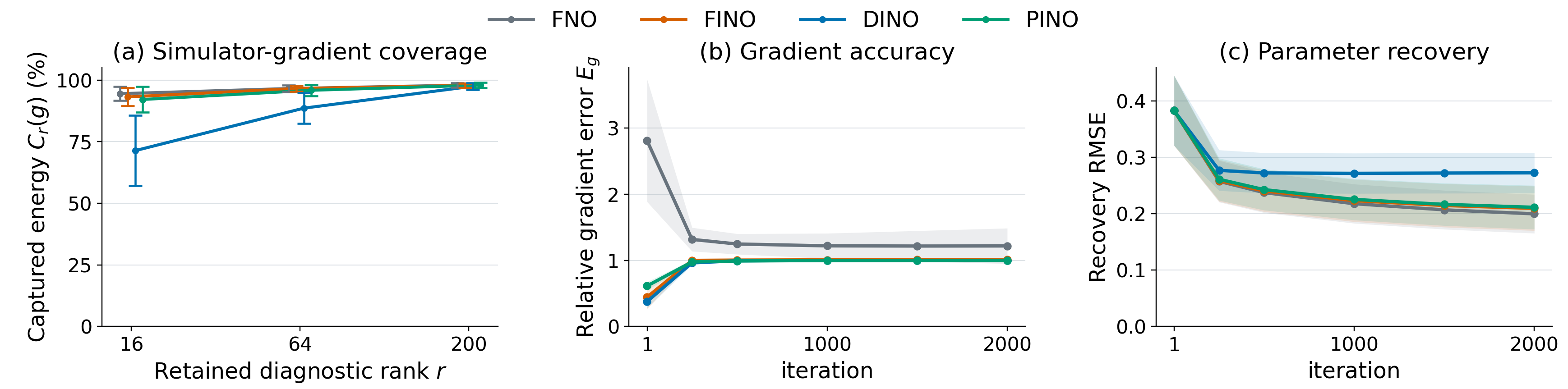}
    \includegraphics[width=1\linewidth]{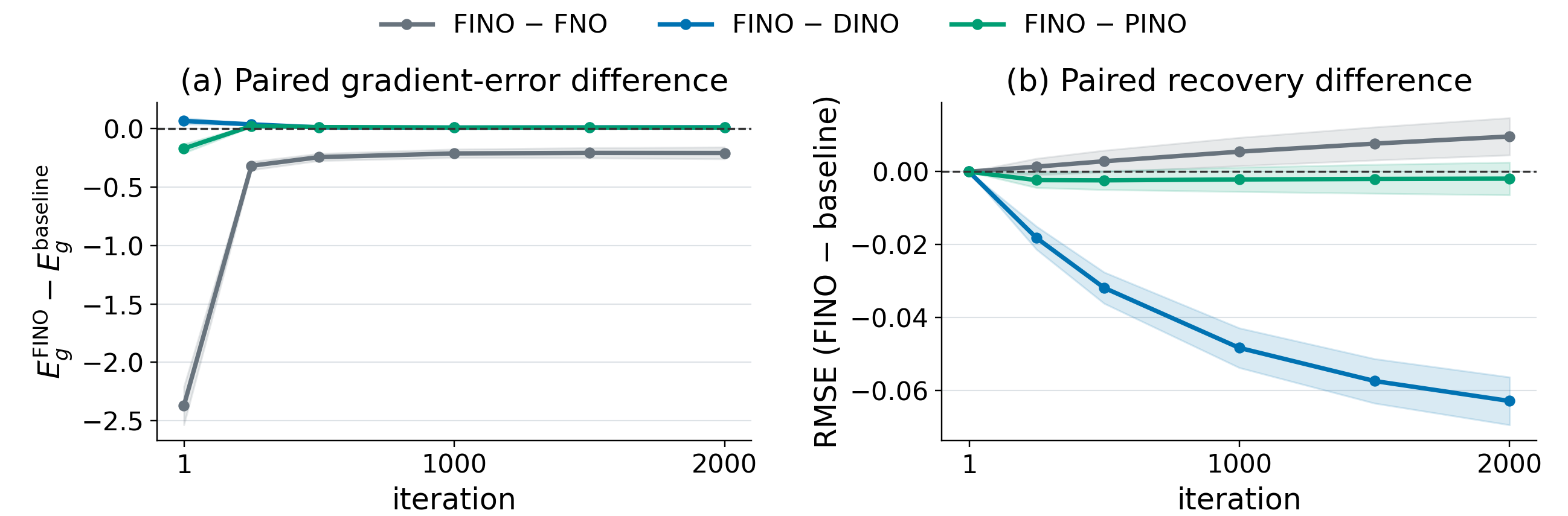}
    \caption{\textbf{Darcy inverse-trajectory diagnostics.}
The top block reports trajectory quantities in the
$64$-dimensional KL coordinates used during inversion: parameter RMSE,
simulator-evaluated observation residual, absolute and relative
likelihood-gradient errors, projected gradient magnitude, and movement
outside the fixed initial Fisher space. Although all methods rapidly
reduce their surrogate objectives, the relative simulator--surrogate
gradient error approaches one and the recovery ordering changes little.
The middle block gives physical-field diagnostics: simulator-gradient
energy captured by nested ranks of the fixed FINO field-space basis,
relative physical-field gradient error, and recovery RMSE. These
$128^2$-dimensional gradients are not the KL-coordinate gradients used
by the optimizer. The bottom block shows paired FINO-minus-baseline
differences in physical-field gradient error and recovery RMSE;
negative values favor FINO. High field-space subspace coverage alone
therefore does not imply accurate optimizer gradients or parameter
recovery.}
\label{fig:darcy-own-trajectories}
    \label{fig:app-all-darcy}
\end{figure}

\paragraph{Inverse trajectories.}
Figures~\ref{fig:app-all-ns} and~\ref{fig:app-all-darcy} evaluate each
surrogate and the numerical simulator at states along that
surrogate's own inverse trajectory. On Navier--Stokes, FINO's lower
recovery error accompanies smaller likelihood-gradient disagreement
than FNO's. On Darcy, the surrogate gradient can become small while
the simulator gradient remains nonzero; FINO does not obtain a
corresponding recovery gain. Figures~\ref{fig:app-all-ns}
and~\ref{fig:app-all-darcy} provide the corresponding
gradient-norm comparisons.

These diagnostics illustrate why surrogate stationarity or a low
data residual cannot alone certify parameter recovery. They probe the
nonlinear mechanisms represented by the full-space terms in
Theorem~\ref{thm:restricted-fisher-recovery}, but they are not direct
measurements of its affine bound. Because each method follows its own
trajectory, comparisons across methods are made at different
parameter states except at their common initialization.

\paragraph{Diagnostic conventions.}
All trajectory diagnostics summarize the same 100 paired inverse
targets using one fixed checkpoint per method. At each saved iterate,
the surrogate and numerical-simulator quantities are evaluated at the
same parameter state on that method's own trajectory. The initial
state is shared across methods, but subsequent states generally differ;
cross-method trajectory comparisons are therefore not fixed-state
ablations. Unless stated otherwise, curves show means and bands show
one sample standard deviation across targets. Paired-difference panels
instead show mean within-target differences with pointwise 95\%
Student-$t$ intervals; negative values favor FINO.

\begin{figure}
    \centering
    \includegraphics[width=1\linewidth]{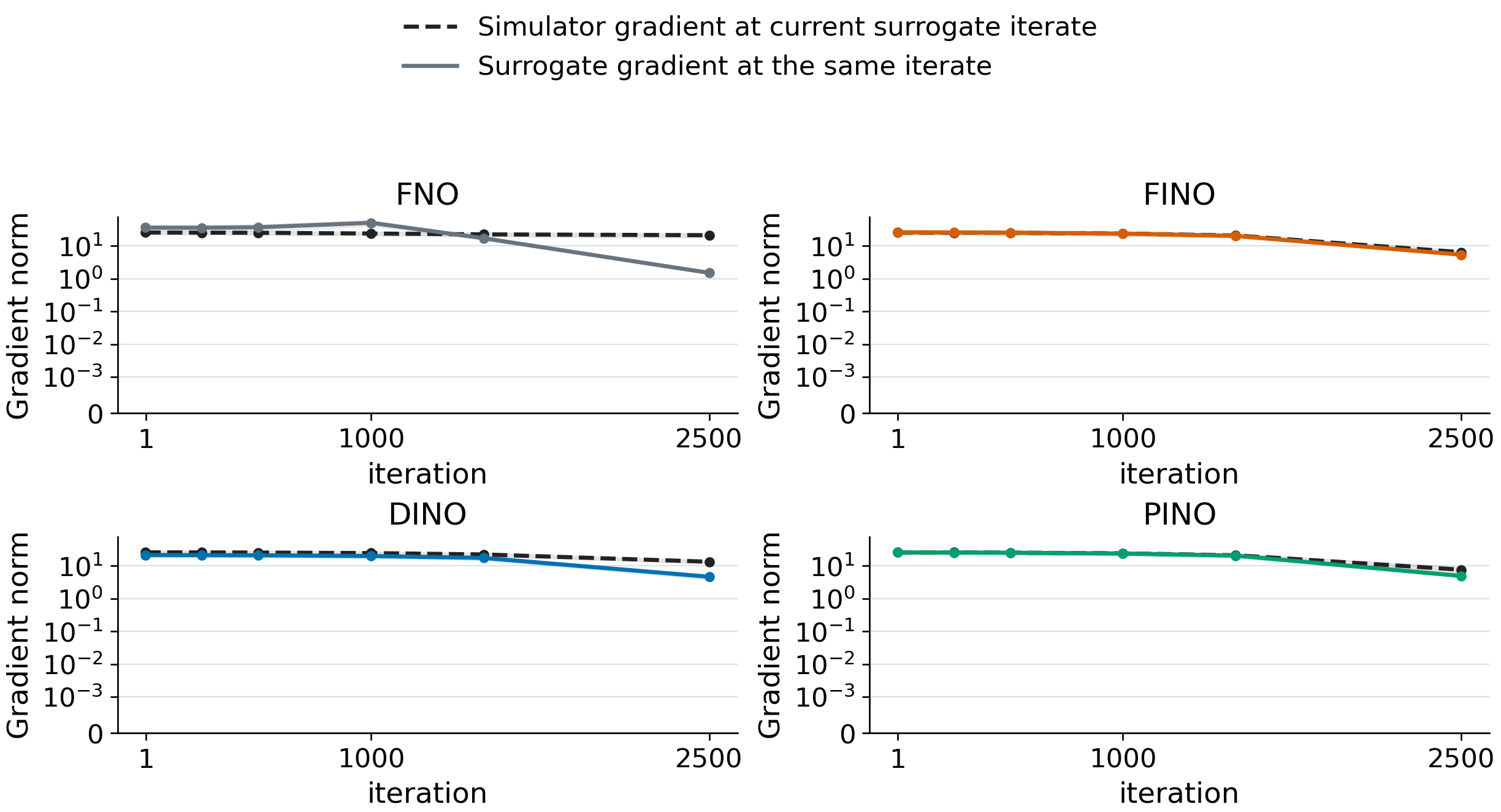}
    \caption{\textbf{Navier--Stokes simulator and surrogate gradient
norms.}
Dashed and solid curves respectively show the numerical-simulator and
surrogate likelihood-gradient norms evaluated at the same saved states
on each method's own inverse trajectory. FINO tracks the simulator
gradient throughout the trajectory, whereas the FNO surrogate gradient
falls well below the simulator gradient near termination. DINO and PINO
show smaller late-trajectory discrepancies. Curves and bands denote
mean $\pm$ sample standard deviation over 100 targets. Raw gradient
norms are diagnostic quantities rather than constrained optimality
residuals.}
\label{fig:ns-gradient-norms}
\end{figure}

\begin{figure}
    \centering
    \includegraphics[width=1\linewidth]{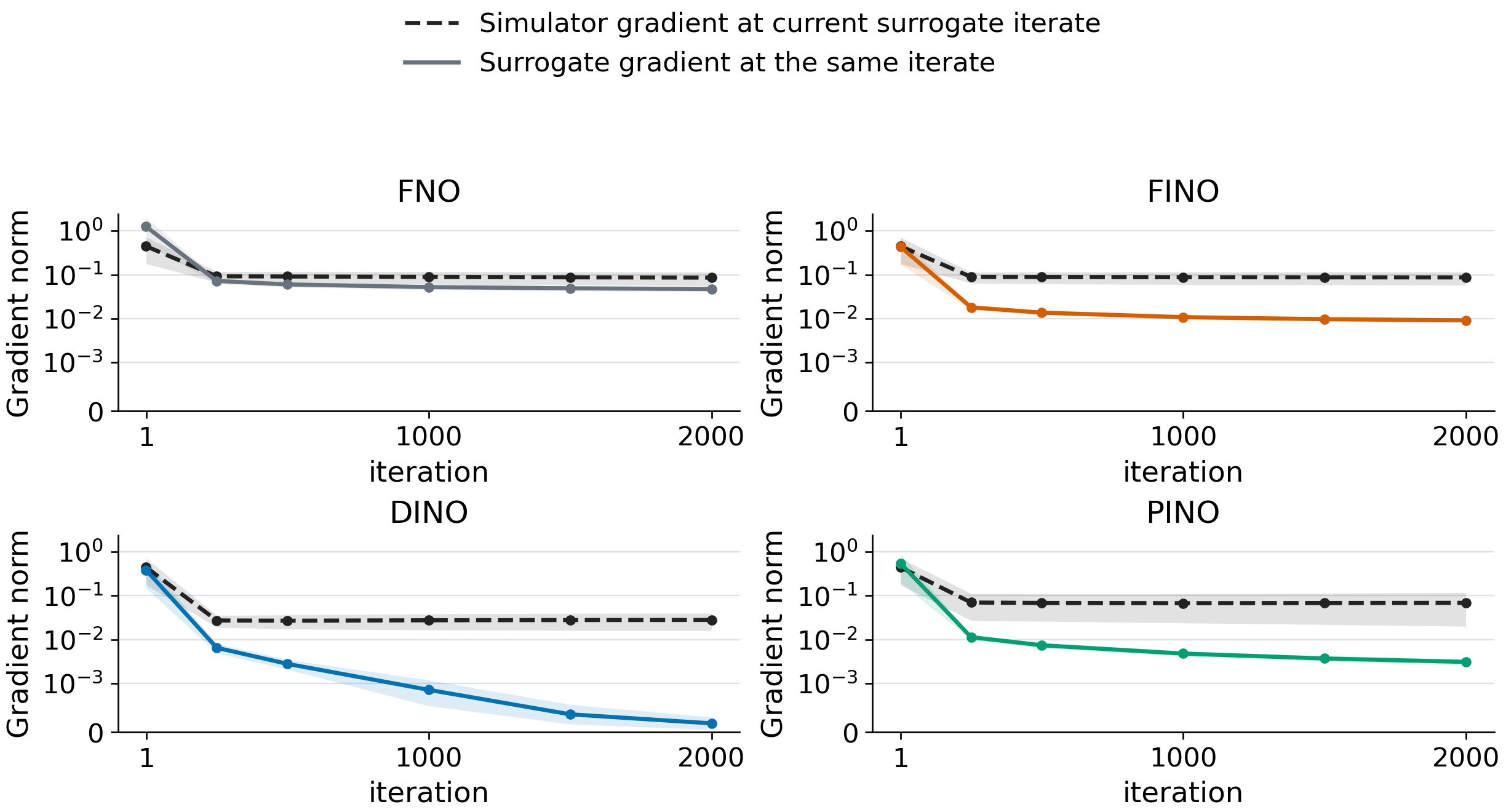}
    \caption{\textbf{Darcy physical-field gradient norms.}
Dashed and solid curves respectively show simulator and surrogate
likelihood-gradient norms with respect to the $128^2$ physical
log-permeability entries, evaluated at the same states on each method's
own trajectory. For FINO, DINO, and PINO, the surrogate field-gradient
norm becomes much smaller than the simulator gradient at the same
state, demonstrating that surrogate stationarity need not imply
simulator stationarity. These are field-space sensitivity diagnostics,
not the gradients used by the $64$-dimensional KL optimizer, which
satisfy
$\nabla_{\boldsymbol z}\mathcal L
 = \boldsymbol B^\top\nabla_{\boldsymbol a}\mathcal L$.
Curves and bands denote mean $\pm$ sample standard deviation over
100 targets.}
\label{fig:darcy-gradient-norms-physical}
\end{figure}

\subsection{Realistic Inverse Problem: Seismic Imaging}
\label{app:seismic}

We applied Fisher-guided derivative supervision to image-domain
seismic inversion, an exploration workflow that repeatedly evaluates wave-equation imaging operators \citep{park2026seismic}. The surrogate maps a velocity model and a smooth background model to a reverse-time-migration (RTM) image. The averaged Born Gauss--Newton matrix is used to construct the derivative label, which admits a Fisher interpretation under Gaussian noise. Let $\mathcal F_{\rm seis}(\boldsymbol m)$
map a discretized velocity model to seismic receiver data and let
$\boldsymbol B(\boldsymbol m)=D_{\boldsymbol m}
\mathcal F_{\rm seis}(\boldsymbol m)$ be the Born operator. The
reported direction matrix is
\[
\bar{\boldsymbol G}
:=\E_{\boldsymbol m\sim\mu}
\bigl[\boldsymbol B(\boldsymbol m)^\top
\boldsymbol B(\boldsymbol m)\bigr].
\]
For the Gaussian data model
$\boldsymbol d=\mathcal F_{\rm seis}(\boldsymbol m)+\boldsymbol\eta$
with $\boldsymbol\eta\sim\mathcal N(\boldsymbol0,\sigma_d^2
\boldsymbol I)$, the amortized seismic-data Fisher matrix is
$\sigma_d^{-2}\bar{\boldsymbol G}$. Thus the reported Gauss--Newton
and data-Fisher bases have identical eigenvectors under this
\emph{modeling interpretation}.

The Fisher matrix of an \emph{RTM-image} observation model is a
different construction. Write an RTM map with a model-dependent Born
operator as
$\mathcal G_{\rm RTM}(\boldsymbol m)
=\boldsymbol B(\boldsymbol m)^\top
[\boldsymbol d-\mathcal F_{\rm seis}(\boldsymbol m)]$.
With residual $\boldsymbol r=\boldsymbol d-
\mathcal F_{\rm seis}(\boldsymbol m)$, differentiation gives
\[
D_{\boldsymbol m}\mathcal G_{\rm RTM}
=\sum_i r_i\nabla^2_{\boldsymbol m}
(\mathcal F_{\rm seis})_i
-\boldsymbol B^\top\boldsymbol B
\approx-\boldsymbol B^\top\boldsymbol B,
\]
where the approximation drops the residual-dependent curvature term.
For a Gaussian image-error model with precision
$\boldsymbol\Sigma_{\rm img}^{-1}$, this leads to the approximate
amortized image-Fisher matrix
\[
\bar{\boldsymbol H}_{\rm img}
\approx\E_\mu\!\left[
(\boldsymbol B^\top\boldsymbol B)
\boldsymbol\Sigma_{\rm img}^{-1}
(\boldsymbol B^\top\boldsymbol B)\right].
\]
The accompanying derivation proposes probes
$\boldsymbol q=(\boldsymbol B^\top\boldsymbol B)
\boldsymbol W_{\rm img}\boldsymbol\epsilon$ with
$\boldsymbol\epsilon\sim\mathcal N(0,\boldsymbol I)$.
Their expected outer product equals the expression above when
$\boldsymbol W_{\rm img}\boldsymbol W_{\rm img}^\top
=\boldsymbol\Sigma_{\rm img}^{-1}$. If the image weight contains an
exact mute, it instead defines a positive-semidefinite weighted
sensitivity metric. In general,
$\E[\boldsymbol B^\top\boldsymbol B]$ and
$\E[(\boldsymbol B^\top\boldsymbol B)
\boldsymbol\Sigma_{\rm img}^{-1}
(\boldsymbol B^\top\boldsymbol B)]$
need not share eigenvectors.

We used $256\times256$ discretized subsurface velocity models, having 202 training samples, and 22 test samples. Its two derivative-trained FNOs supervised 8 and 64 directions, approximately $0.012\%$ and
$0.098\%$ of the 65,536 model coordinates. The finite-difference calculations and experiment set up was constructed using softwares such as Devito and JUDI \cite{judi, devito-api, devito-compiler}.

\begin{figure}[t]
    \centering

    \begin{subfigure}[t]{0.32\linewidth}
        \centering
        \includegraphics[width=\linewidth]
        {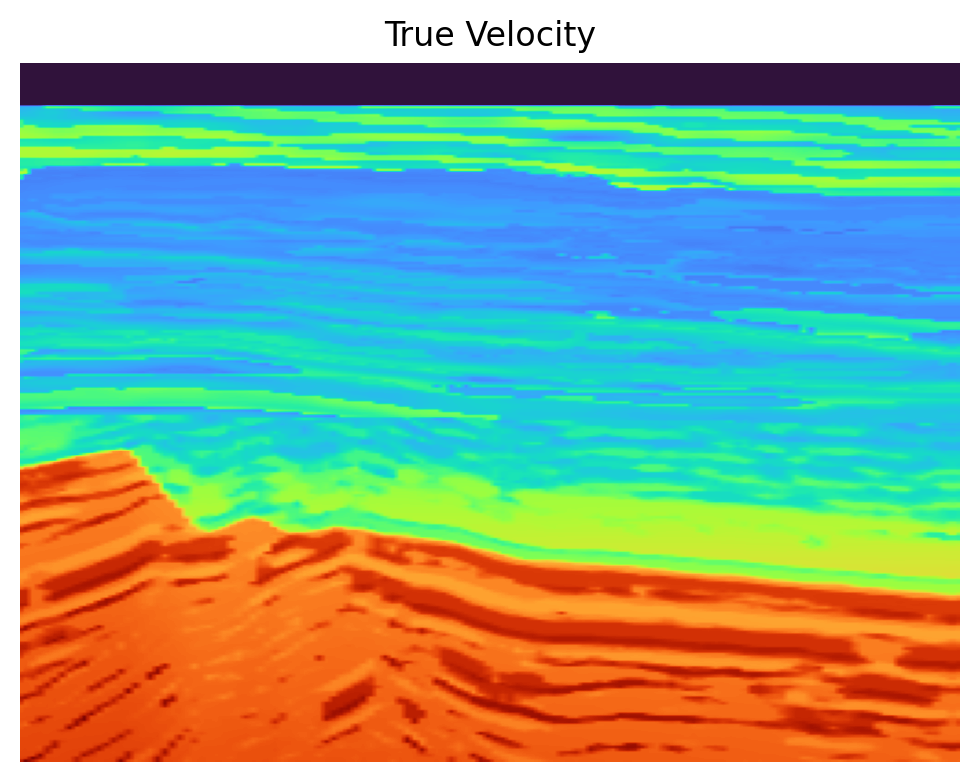}
        \caption{Ground truth subsurface velocity model}
    \end{subfigure}
    \hfill
    \begin{subfigure}[t]{0.32\linewidth}
        \centering
        \includegraphics[width=\linewidth]
        {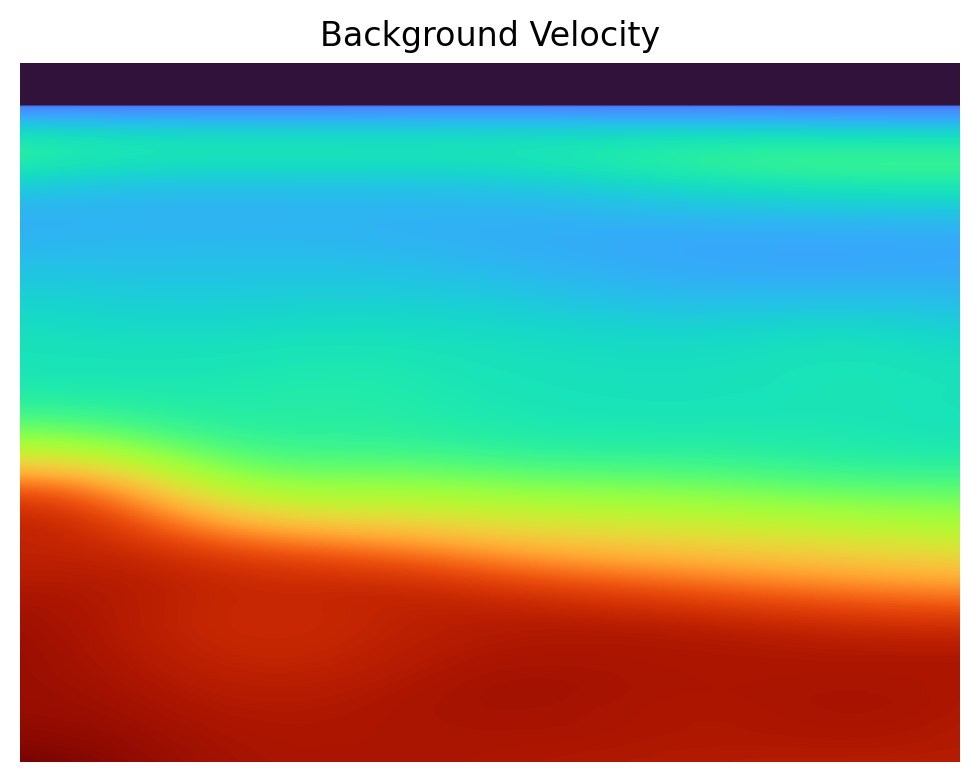}
        \caption{Background velocity model which we use as a starting parameter}
    \end{subfigure}
    \hfill
    \begin{subfigure}[t]{0.32\linewidth}
        \centering
        \includegraphics[width=\linewidth]
        {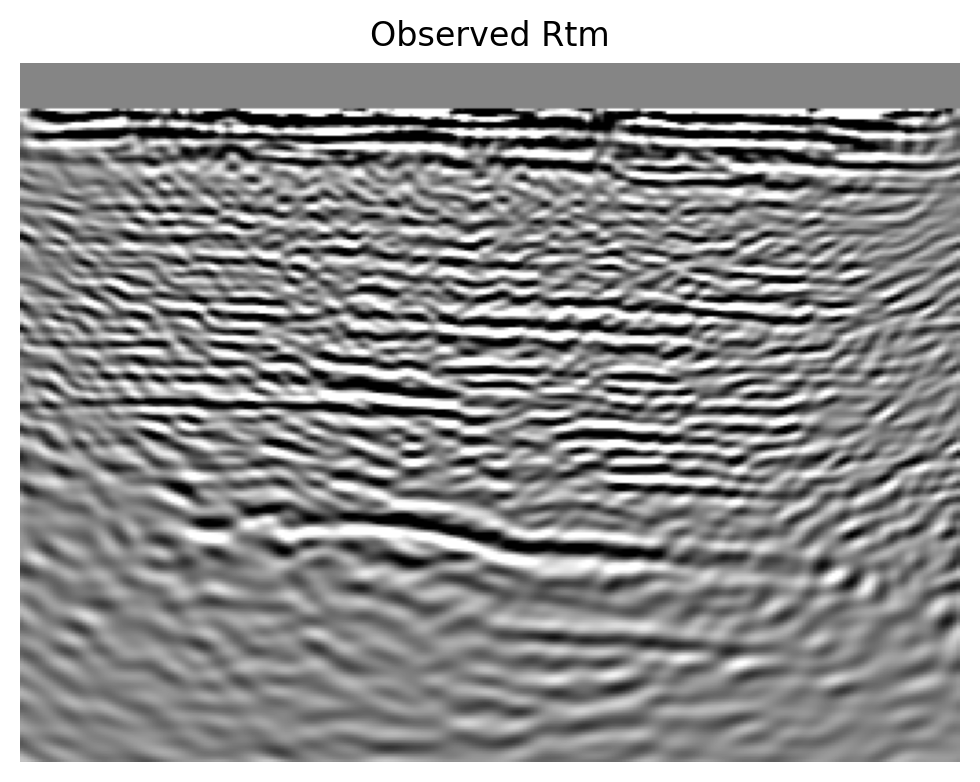}
        \caption{Reverse Time Migration image serving as observation}
    \end{subfigure}

    \vspace{0.5em}
    \begin{subfigure}[t]{0.32\linewidth}
        \centering
        \includegraphics[width=\linewidth]
        {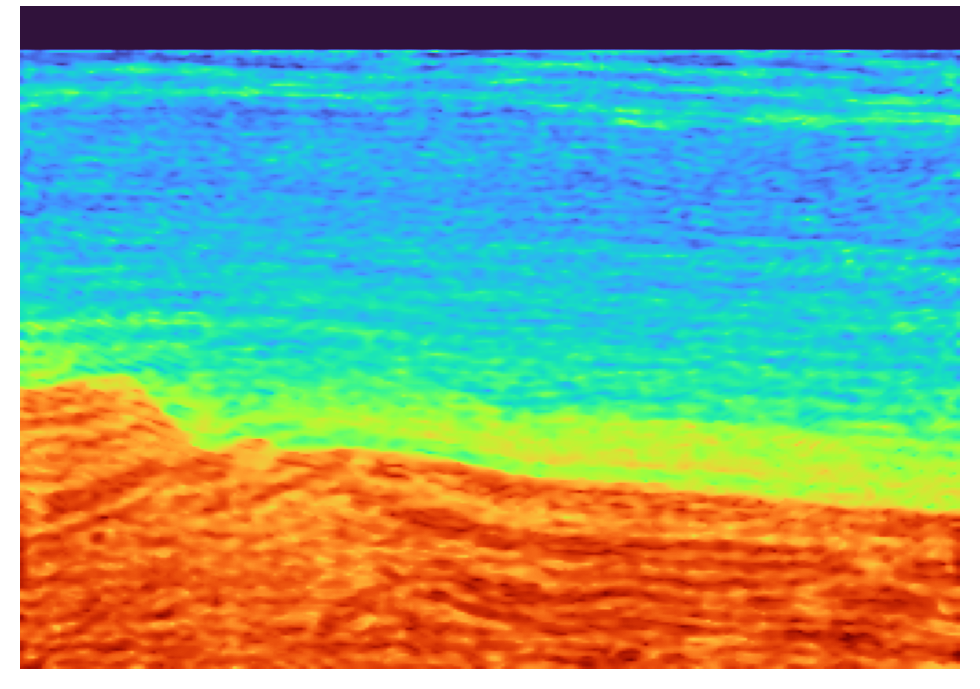}
        \caption{FINO reconstructed model}
    \end{subfigure}
    \hfill
    \begin{subfigure}[t]{0.32\linewidth}
        \centering
        \includegraphics[width=\linewidth]
        {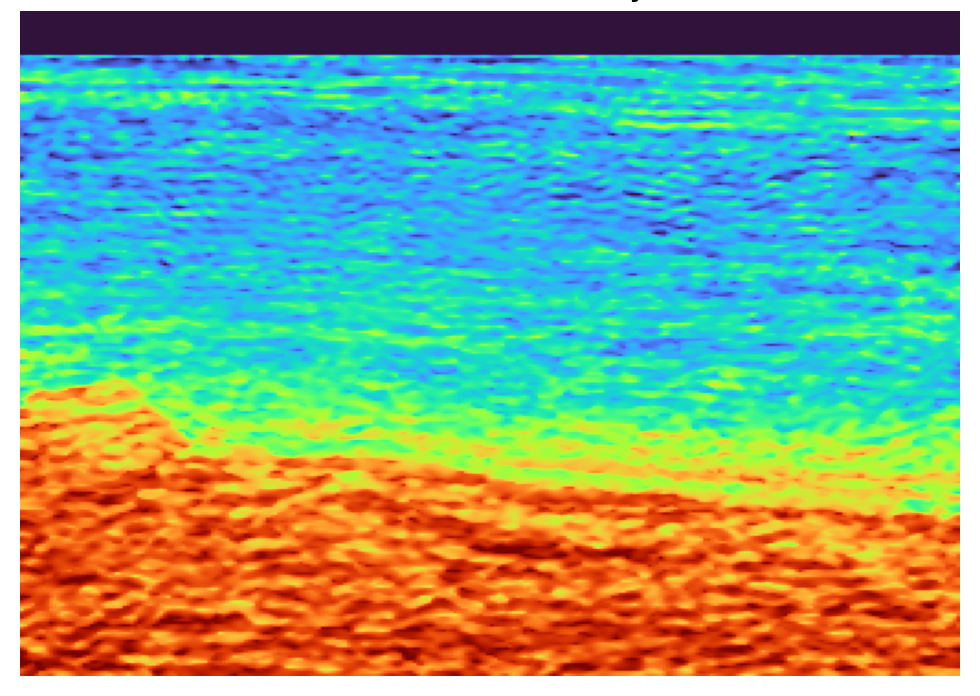}
        \caption{FNO reconstructed model}
    \end{subfigure}
    \hfill
    \begin{subfigure}[t]{0.32\linewidth}
        \centering
        \phantom{%
            \includegraphics[width=\linewidth]{fig/seismic/fino.png}%
        }
        \caption*{\phantom{FINO reconstructed model}}
    \end{subfigure}

    \caption{\textbf{Representative seismic image-domain inversion.}
    Ground-truth and background velocity models, the observed RTM
    image, and the corresponding FNO and FINO reconstructions.
    Results show one out of twenty test cases; quantitative metrics are reported in
    Table~\ref{tab:seismic-case}. FINO trained with 64 different directional-derivatives, which accounts for $0.1\%$ of parameter space, performed the best in inversion across all four metrics.}
    \label{fig:seismic-summary}
\end{figure}

During image-domain inversion, the background model was held fixed and the velocity model was updated for 1200 Adam steps from a smoothed version of the truth, subject to a total-variation constraint. For inversion, we randomly select 20 of the 22 held-out velocity
models. Table~\ref{tab:seismic-case} reports aggregate results over
these 20 targets, while Figure~\ref{fig:seismic-summary} shows a
representative reconstruction. FINO improves recovery relative to FNO
across all reported metrics.

\begin{table}[t]
\centering
\small
\caption{\textbf{Seismic image-domain inversion over 20 different unseen parameter samples}}
\label{tab:new-results}
\begin{tabular}{@{}lcccc@{}}
\toprule
Method
& \shortstack{Relative data\\residual $\downarrow$}
& SSIM $\uparrow$
& \shortstack{Relative model\\error $\downarrow$}
& \shortstack{Model RMSE\\$\downarrow$} \\
\midrule
FNO
& $0.3047 \pm 0.0262$
& $0.3914 \pm 0.0576$
& $0.0944 \pm 0.0061$
& $0.2766 \pm 0.0269$ \\

FINO ($m=8$)
& $0.2746 \pm 0.0281$
& $0.3955 \pm 0.0587$
& $0.0924 \pm 0.0073$
& $0.2707 \pm 0.0295$ \\

FINO ($m=64$)
& $\mathbf{0.2144 \pm 0.0272}$
& $\mathbf{0.4329 \pm 0.0677}$
& $\mathbf{0.0889 \pm 0.0075}$
& $\mathbf{0.2608 \pm 0.0315}$ \\
\bottomrule
\end{tabular}
\label{tab:seismic-case}
\end{table}

The study demonstrates the feasibility of sparse directional
supervision in a $256\times256$ wave-equation imaging workflow relevant to exploration. The RTM operator, total-variation constraint, and inversion initialization also differ from the PDE experiments in this paper.

\subsection{Comparison study}

\begin{table*}[t]
\centering
\caption{\textbf{Fisher- versus field-sensitivity-based derivative
supervision.}
Each method uses its best saved validation checkpoint. Within each PDE
and noise condition, the methods use identical inverse targets,
observations, initializations, and optimization budgets. Recovery
metrics are mean $\pm$ sample standard deviation over 100 targets for
fixed trained networks; simulator residuals are evaluated using the
numerical PDE solver. This is a separate matched direction-selection experiment and does not reuse the Table 1 checkpoints. Bold denotes the better mean
within each PDE and condition.}
\label{tab:fisher-field-comparison}

\setlength{\tabcolsep}{3.5pt}
\renewcommand{\arraystretch}{1.15}
\resizebox{\textwidth}{!}{%
\begin{tabular}{llc ccc ccc}
\toprule
&
&
&
\multicolumn{3}{c}{Clean observations}
&
\multicolumn{3}{c}{Noisy observations ($\sigma=0.01$)}
\\
\cmidrule(lr){4-6}
\cmidrule(lr){7-9}
PDE
&
Method
&
\shortstack{Test rel.\\$L^2$ error $\downarrow$}
&
\shortstack{Parameter\\RMSE $\downarrow$}
&
SSIM $\uparrow$
&
\shortstack{Simulator\\residual RMS $\downarrow$}
&
\shortstack{Parameter\\RMSE $\downarrow$}
&
SSIM $\uparrow$
&
\shortstack{Simulator\\residual RMS $\downarrow$}
\\
\midrule

\multirow{2}{*}{Navier--Stokes}
& FINO
& 0.03181
& \textbf{0.15294 $\pm$ 0.03377}
& \textbf{0.3819 $\pm$ 0.0962}
& \textbf{0.09687 $\pm$ 0.02218}
& \textbf{0.15292 $\pm$ 0.03377}
& \textbf{0.3818 $\pm$ 0.0963}
& \textbf{0.09688 $\pm$ 0.02217}
\\

& Field-JVP
& \textbf{0.01903}
& 0.17430 $\pm$ 0.03282
& 0.3149 $\pm$ 0.0835
& 0.12083 $\pm$ 0.02357
& 0.17431 $\pm$ 0.03281
& 0.3148 $\pm$ 0.0834
& 0.12086 $\pm$ 0.02353
\\

\midrule

\multirow{2}{*}{Darcy}
& FINO
& 0.00726
& 0.20860 $\pm$ 0.03905
& 0.5446 $\pm$ 0.0796
& 0.00386 $\pm$ 0.00104
& 0.22513 $\pm$ 0.04116
& 0.5012 $\pm$ 0.0848
& 0.00676 $\pm$ 0.00070
\\

& Field-JVP
& \textbf{0.00336}
& \textbf{0.18856 $\pm$ 0.03267}
& \textbf{0.5915 $\pm$ 0.0768}
& \textbf{0.00204 $\pm$ 0.00039}
& \textbf{0.20578 $\pm$ 0.03501}
& \textbf{0.5415 $\pm$ 0.0799}
& \textbf{0.00584 $\pm$ 0.00029}
\\

\bottomrule
\end{tabular}%
}
\end{table*}

\paragraph{Interpretation (field-sensitivity vs Fisher-sensitivity).}
Table~\ref{tab:fisher-field-comparison} illustrates that lower
full-field prediction error does not necessarily imply better inverse
recovery. On Navier--Stokes, Field-JVP attains a substantially lower
test relative $L^2$ error than FINO ($0.01903$ versus $0.03181$), yet
FINO reduces parameter RMSE by $12.3\%$ and simulator residual by
$19.8\%$, while increasing SSIM by approximately $0.07$ on the clean and noisy observations. This is consistent with the different roles of the two direction-selection metrics: Field-JVP prioritizes directions that strongly affect the complete solution field, whereas FINO prioritizes directions whose effects are visible through the observation operator and significant relative to the noise. The Darcy results show that this advantage is not universal:
when the field-sensitive directions already capture the inverse-relevant structure, FINO need not improve recovery.

\paragraph{Ablation test: random subspace vs Fisher subspace} Table~\ref{rev:tab:random-probe-ten} uses ten noiseless test samples. NS/Darcy Random training matches the stated FINO sample, update and direction counts (400/200 directions per update), but forward errors are not matched.
\begin{table*}[!htbp]

\centering\small
\setlength{\tabcolsep}{4pt}
\caption{\textbf{Inversion performance and random-subspace vs Fisher-subspace supervision} Training samples, updates, and direction counts are matched within the stated pairs, but forward accuracy is not matched. For more details, refer to Appendix~\ref{rev:app:protocols}}
\label{rev:tab:random-probe-ten}
\resizebox{\textwidth}{!}{%
\begin{tabular}{llcc|cc|ccc}
\toprule
PDE & Method & Targets & Directions & Validation $L^2\downarrow$ & Test $L^2\downarrow$ & RMSE $\downarrow$ & SSIM $\uparrow$ & Data residual $\downarrow$ \\
\midrule
Navier--Stokes & FINO & 10 & 400 & 0.05939 & 0.06148 & \textbf{0.09897} & \textbf{0.60564} & \textbf{0.04832} \\
 & Random & 10 & 400 & 0.05090 & 0.05355 & 0.11578 & 0.51643 & 0.05672 \\
\midrule
Darcy & FINO & 10 & 200 & 0.00922 & 0.00883 & \textbf{0.19969} & \textbf{0.55648} & 0.00493 \\
 & Random & 10 & 200 & 0.00967 & 0.00912 & 0.20221 & 0.54056 & \textbf{0.00455} \\
\midrule
Burgers & FINO & 10 & 32 & 0.03988 & 0.04071 & \textbf{0.18114} & 0.75645 & \textbf{0.02947} \\
 & Random & 10 & 32 & 0.03680 & 0.03827 & 0.18407 & \textbf{0.75876} & 0.03595 \\
\bottomrule
\end{tabular}%
}
\end{table*}

\subsection{Computational cost and amortization}
\label{app:cost}

Table~\ref{tab:cost-scaling} describes per-input leading-order costs.
Here $n$ is the number of grid points, $m$ and $r_o$ are input and
output basis sizes, $w$ is the hidden width of the reduced-basis DINO
network, and $K$ is the number of saved states in PINO's PDE-residual
loss. Input and output channel counts and the FNO width and depth are
fixed, so their discretized dimensions scale as $O(n)$. Memory entries
describe working arrays when all directions are processed together,
not measured peak GPU usage. The full-Jacobian row is only a scaling
reference. ``Linearized solves'' denotes tangent or adjoint
sensitivity solves after linearization, not measured simulator calls.
Basis construction is excluded from this table and included in the
recorded costs below.

\begin{table}[p]
\centering
\scriptsize\setlength{\tabcolsep}{4pt}
\caption{\textbf{Per-input cost scaling by loss term.}
FINO stores and trains on $m$ full-output directional labels rather than the complete input--output Jacobian. For PINO, the final column is the PDE-residual loss, not derivative-label supervision. These leading-order bounds do not imply equal wall-clock costs across methods.}
\begin{tabular}{@{}llcc@{}}
\toprule
Method & Cost & Output loss & Derivative or PDE-residual loss \\
\midrule
\multirow{3}{*}{Full Jacobian (reference)}
& Data generation & 1 PDE solve & $O(n)$ linearized solves \\
& Training memory & $O(n)$ & $O(n^2)$ \\
& Training computation & $O(n\log n)$ & $O(n^2\log n)$ \\
\midrule
\multirow{3}{*}{FNO}
& Data generation & 1 PDE solve & None \\
& Training memory & $O(n)$ & --- \\
& Training computation & $O(n\log n)$ & --- \\
\midrule
\multirow{3}{*}{DINO \citep{dino}}
& Data generation & 1 PDE solve & $\min\{m,r_o\}$ linearized solves \\
& Training memory & $O(m+r_o+w)$ & $O(mr_o+w(m+r_o))$ \\
& Training computation & $O(w(m+r_o)+mr_o)$ & $O(wmr_o)$ \\
\midrule
\multirow{3}{*}{DIFNO \citep{difno}}
& Data generation & 1 PDE solve & $\min\{m,r_o\}$ linearized solves \\
& Training memory & $O(n)$ & $O(mn)$ \\
& Training computation & $O(n\log n)$ & $O(mn\log n+nmr_o)$ \\
\midrule
\multirow{3}{*}{PINO \citep{li2024physics}}
& Data generation & 1 PDE solve ($K$ saved states) & None \\
& Training memory & $O(Kn)$ & $O(Kn)$ \\
& Training computation & $O(Kn\log n)$ & $O(Kn\log n)$ \\
\midrule
\multirow{3}{*}{FINO}
& Data generation & 1 PDE solve & $m$ linearized solves \\
& Training memory & $O(n)$ & $O(mn)$ \\
& Training computation & $O(n\log n)$ & $O(mn\log n)$ \\
\bottomrule
\end{tabular}

\label{tab:cost-scaling}
\end{table}

The measured study in Table~\ref{tab:offline-cost} is separate from Table~\ref{tab:main-results}: its Navier--Stokes cohort uses 400 training inputs and $m=400$, while the Helmholtz cohort uses 1024 inputs and $m=24$. Data, basis, label, and fit times are disjoint and charged once per training seed. Fit time includes checks, checkpoint writes, and evaluation overhead; Navier--Stokes fit time is cumulative across continuations. PINO needs no Fisher basis, but its label entry counts the saved physics trajectories used by the PDE-residual loss.

\begin{table}[p]
\centering
\scriptsize\setlength{\tabcolsep}{3pt}
\caption{\textbf{Recorded offline costs.} Mean $\pm$ sample SD
across three training seeds. NS denotes
initial-vorticity Navier--Stokes. Total is the per-seed sum of data, basis, label, and fit costs, with seconds converted to hours. These are standalone costs, not matched-budget comparisons.}
\begin{adjustbox}{max width=\linewidth}
\begin{tabular}{@{}llrrrrr@{}}
\toprule
Cohort & Method & Data (s) & Basis (s) & Labels (s)
& Fit (h) & Total (h) \\
\midrule
NS & FNO & $75.11\pm1.04$ & $0$ & $0$ & $0.298\pm0.039$ & $0.319\pm0.039$ \\
NS & DINO \citep{dino}& $75.11\pm1.04$ & $3287.21\pm8.83$ & $2352.22\pm8.36$ & $0.103\pm0.002$ & $1.691\pm0.001$ \\
NS & DIFNO \citep{difno}& $75.11\pm1.04$ & $3287.21\pm8.83$ & $2352.22\pm8.36$ & $12.103\pm3.971$ & $13.690\pm3.971$ \\
NS & PINO \citep{li2024physics}& $75.11\pm1.04$ & $0$ & $97.68\pm0.00$ & $0.525\pm0.014$ & $0.573\pm0.014$ \\
NS & FINO & $75.11\pm1.04$ & $2716.95\pm9.79$ & $10890.08\pm93.60$ & $16.342\pm6.336$ & $20.143\pm6.357$ \\
\bottomrule
\end{tabular}
\end{adjustbox}

\label{tab:offline-cost}
\end{table}

For $B$ inversions using one trained surrogate, let $C_{\rm offline}$
be its total offline time and $t_{\rm nn}$ and $t_{\rm sim}$ the mean
times per surrogate and simulator inversion. The first integer at
which surrogate use is no slower than direct simulation is
\[
B^*=
\begin{cases}
\left\lceil C_{\rm offline}/(t_{\rm sim}-t_{\rm nn})\right\rceil,
&t_{\rm nn}<t_{\rm sim},\\
\infty,&t_{\rm nn}\geq t_{\rm sim}.
\end{cases}
\]
Table~\ref{tab:break-even} applies this calculation to recorded
runtimes. Each entry is mean $\pm$ sample SD across three training-seed
means, each based on eight paired inverse targets. The Helmholtz and
Navier--Stokes cohorts have different inversion setups; the latter
uses zero initialization. The estimate assumes the same trained model
and observation design can be reused. It compares elapsed time, not
time to a common recovery error or convergence tolerance. Inversion
timing excludes model loading and simulator diagnostics.

\begin{table}[p]
\centering
\small\setlength{\tabcolsep}{5pt}
\caption{\textbf{Recorded inversion times and runtime break-even.}
$B^*$ amortizes offline work against the measured mean simulator
runtime; $\infty$ means no positive per-inversion time saving.
Parameter RMSE is shown to expose the accuracy tradeoff. These are
not equal-accuracy break-even guarantees or the main Table~\ref{tab:main-results}
checkpoints.}

\begin{tabular}{@{}lrrrr@{}}
\toprule
Method & Offline (h) & Inversion (s) & Parameter RMSE & $B^*$ \\
\midrule
\multicolumn{5}{@{}l}{\emph{Navier--Stokes, zero start}} \\
FNO & $0.319\pm0.039$ & $121.18\pm49.96$ & $0.1237\pm0.0041$ & 1 \\
RB-DINO & $1.691\pm0.001$ & $7.42\pm2.32$ & $0.1634\pm0.0097$ & 2 \\
DIFNO & $13.690\pm3.971$ & $79.29\pm25.21$ & $0.0790\pm0.0146$ & 15 \\
FINO & $20.143\pm6.357$ & $87.79\pm26.31$ & $0.0621\pm0.0018$ & 21 \\
PINO & $0.573\pm0.014$ & $119.19\pm1.47$ & $0.0812\pm0.0093$ & 1 \\
Simulator & --- & $3556.20\pm1050.49$ & $0.0608\pm0.0020$ & --- \\
\bottomrule
\end{tabular}

\label{tab:break-even}
\end{table}

\subsection{Probabilistic diffusion-prior-guided inversion. }
\label{rev:app:protocols}

{\paragraph{Diffusion-prior-guided inversion.}
\label{rev:app:ddis-pilot}
Several recent methods cast the parameter-recovery inverse problem in a Bayesian framework and draw samples from the posterior such as DiffusionPDE~\citep{rev:huang2024diffusionpde}, FunDPS~\citep{rev:yao2025fundps}, and DDIS~\citep{rev:lin2026ddis}. We emphasize that these methods address a different question than FINO: they sample a posterior given a learned prior using guidance formulation, whereas FINO concerns how the \emph{Jacobian} of that forward operator should be trained for gradient-based inversion. Therefore, these two ideas are complementary rather than competing and FINO can be used directly as a forward surrogate in guidance formulations. Among these methods, DDIS reports the strongest results on comparable PDE based inverse problems, improving over DiffusionPDE and FunDPS. Therefore, we adopt it for our comparison. DDIS is also particularly well suited to our question, as its decoupled architecture separates the unconditional diffusion prior from the neural-operator forward model, which enters only through likelihood guidance. This lets us exchange FNO and FINO as the guidance surrogate while holding the prior, Langevin-based Monte Carlo sampler, observations, and schedule fixed.

\paragraph{Setup.} We compare FNO and FINO as the forward surrogate within the DDIS framework on five Navier--Stokes test targets (initial vorticity on a $64\times64$ grid), each recovered from $256$ noiseless observations ($6.25\%$ of the grid), drawing $16$ posterior samples per method and target. All reported values are averaged over the five test targets. Following DDIS, guidance is performed with Decoupled Annealing Posterior Sampling (DAPS)~\citep{rev:zhang2025daps} over $100$ annealing levels, and we sweep the two per-level step budgets, $D\in\{2,3,4,5\}$ and $L\in\{1,2,4,5,10,15\}$, to isolate their effect on recovery. At each level, $D$ is the number of Heun steps used to integrate the prior's probability-flow ODE (a discretization budget for the denoiser) and $L$ is the number of Langevin steps taken against the surrogate data-misfit (an iteration budget for the data term); the guidance loss weights (the misfit weight and $\tau=10^{-3}$) are held fixed throughout the study, so $L$ and $D$ are step counts rather than loss weights. Only the neural surrogate differs between the two arms, which share the prior, latent noise, observations, Langevin sampler, and schedule.

We report four quantities for each target and average them over the five targets. The \emph{ensemble-mean RMSE} is the physical-parameter RMSE of the posterior mean over the $16$ samples; \emph{SSIM} and the simulator-evaluated \emph{data residual} follow the definitions in Section~5 and are computed on the posterior mean. We additionally report the \emph{ensemble standard deviation}, obtained by taking the per-pixel standard deviation of the recovered field across the $16$ samples and averaging it spatially; it quantifies the dispersion of the sampler's reconstructions.

\begin{table}[H]
\centering\small
\caption{DDIS guidance comparison, ensemble-mean RMSE (lower is better). Rows vary the Langevin budget $L$; column blocks vary the denoiser budget $D$. Bold marks the better surrogate in each pair. Values are averaged over five Navier--Stokes test targets; the sweep varies the guidance budget, not the test targets.}
\label{rev:tab:ddis-rmse}
\setlength{\tabcolsep}{4pt}
\begin{tabular}{c cc cc cc cc}
\toprule
 & \multicolumn{2}{c}{$D=2$} & \multicolumn{2}{c}{$D=3$} & \multicolumn{2}{c}{$D=4$} & \multicolumn{2}{c}{$D=5$}\\
\cmidrule(lr){2-3}\cmidrule(lr){4-5}\cmidrule(lr){6-7}\cmidrule(lr){8-9}
$L$ & FNO & FINO & FNO & FINO & FNO & FINO & FNO & FINO\\
\midrule
1  & 0.0722 & \textbf{0.0567} & 0.0645 & \textbf{0.0619} & 0.0646 & \textbf{0.0633} & 0.0645 & \textbf{0.0635}\\
2  & 0.0706 & \textbf{0.0433} & 0.0485 & \textbf{0.0438} & 0.0463 & \textbf{0.0441} & 0.0459 & \textbf{0.0442}\\
4  & 0.0507 & \textbf{0.0360} & 0.0383 & \textbf{0.0355} & 0.0371 & \textbf{0.0355} & 0.0369 & \textbf{0.0355}\\
5  & 0.0486 & \textbf{0.0342} & 0.0375 & \textbf{0.0339} & 0.0360 & \textbf{0.0339} & 0.0357 & \textbf{0.0339}\\
10 & 0.0378 & \textbf{0.0303} & 0.0322 & \textbf{0.0302} & 0.0313 & \textbf{0.0302} & 0.0310 & \textbf{0.0302}\\
15 & 0.0411 & \textbf{0.0296} & 0.0318 & \textbf{0.0295} & 0.0303 & \textbf{0.0295} & 0.0300 & \textbf{0.0295}\\
\bottomrule
\end{tabular}
\end{table}

\begin{table}[H]
\centering\small
\caption{DDIS guidance comparison, SSIM of the posterior mean (higher is better). Same protocol as Table~\ref{rev:tab:ddis-rmse}; bold marks the better surrogate.}
\label{rev:tab:ddis-ssim}
\setlength{\tabcolsep}{4pt}
\begin{tabular}{c cc cc cc cc}
\toprule
 & \multicolumn{2}{c}{$D=2$} & \multicolumn{2}{c}{$D=3$} & \multicolumn{2}{c}{$D=4$} & \multicolumn{2}{c}{$D=5$}\\
\cmidrule(lr){2-3}\cmidrule(lr){4-5}\cmidrule(lr){6-7}\cmidrule(lr){8-9}
$L$ & FNO & FINO & FNO & FINO & FNO & FINO & FNO & FINO\\
\midrule
1  & 0.5677 & \textbf{0.6378} & 0.6161 & \textbf{0.6291} & 0.6216 & \textbf{0.6266} & 0.6228 & \textbf{0.6261}\\
2  & 0.5792 & \textbf{0.7298} & 0.6991 & \textbf{0.7262} & 0.7163 & \textbf{0.7257} & 0.7194 & \textbf{0.7255}\\
4  & 0.6893 & \textbf{0.7858} & 0.7654 & \textbf{0.7848} & 0.7745 & \textbf{0.7849} & 0.7763 & \textbf{0.7848}\\
5  & 0.6941 & \textbf{0.7976} & 0.7688 & \textbf{0.7969} & 0.7818 & \textbf{0.7969} & 0.7847 & \textbf{0.7968}\\
10 & 0.7675 & \textbf{0.8282} & 0.8085 & \textbf{0.8280} & 0.8172 & \textbf{0.8280} & 0.8194 & \textbf{0.8279}\\
15 & 0.7528 & \textbf{0.8376} & 0.8159 & \textbf{0.8375} & 0.8280 & \textbf{0.8374} & 0.8310 & \textbf{0.8374}\\
\bottomrule
\end{tabular}
\end{table}

\begin{table}[H]
\centering\small
\caption{DDIS guidance comparison, simulator-evaluated data residual of the posterior mean (lower is better). Same protocol as Table~\ref{rev:tab:ddis-rmse}; bold marks the better surrogate.}
\label{rev:tab:ddis-residual}
\setlength{\tabcolsep}{4pt}
\begin{tabular}{c cc cc cc cc}
\toprule
 & \multicolumn{2}{c}{$D=2$} & \multicolumn{2}{c}{$D=3$} & \multicolumn{2}{c}{$D=4$} & \multicolumn{2}{c}{$D=5$}\\
\cmidrule(lr){2-3}\cmidrule(lr){4-5}\cmidrule(lr){6-7}\cmidrule(lr){8-9}
$L$ & FNO & FINO & FNO & FINO & FNO & FINO & FNO & FINO\\
\midrule
1  & 0.2275 & \textbf{0.1576} & 0.1910 & \textbf{0.1802} & 0.1916 & \textbf{0.1869} & 0.1912 & \textbf{0.1878}\\
2  & 0.2285 & \textbf{0.1010} & 0.1215 & \textbf{0.0998} & 0.1103 & \textbf{0.1010} & 0.1085 & \textbf{0.1013}\\
4  & 0.1450 & \textbf{0.0720} & 0.0793 & \textbf{0.0673} & 0.0739 & \textbf{0.0671} & 0.0730 & \textbf{0.0672}\\
5  & 0.1380 & \textbf{0.0658} & 0.0780 & \textbf{0.0626} & 0.0705 & \textbf{0.0625} & 0.0692 & \textbf{0.0625}\\
10 & 0.0913 & \textbf{0.0547} & 0.0600 & \textbf{0.0531} & 0.0558 & \textbf{0.0530} & 0.0549 & \textbf{0.0530}\\
15 & 0.1118 & \textbf{0.0533} & 0.0600 & \textbf{0.0524} & 0.0529 & \textbf{0.0524} & \textbf{0.0516} & 0.0523\\
\bottomrule
\end{tabular}
\end{table}

\begin{table}[H]
\centering\small
\caption{DDIS guidance comparison, ensemble standard deviation (spatial mean of the per-pixel standard deviation over the $16$ samples; lower means a tighter ensemble). Same protocol as Table~\ref{rev:tab:ddis-rmse}; bold marks the lower value.}
\label{rev:tab:ddis-std}
\setlength{\tabcolsep}{4pt}
\begin{tabular}{c cc cc cc cc}
\toprule
 & \multicolumn{2}{c}{$D=2$} & \multicolumn{2}{c}{$D=3$} & \multicolumn{2}{c}{$D=4$} & \multicolumn{2}{c}{$D=5$}\\
\cmidrule(lr){2-3}\cmidrule(lr){4-5}\cmidrule(lr){6-7}\cmidrule(lr){8-9}
$L$ & FNO & FINO & FNO & FINO & FNO & FINO & FNO & FINO\\
\midrule
1  & 0.1120 & \textbf{0.0865} & 0.0809 & \textbf{0.0759} & 0.0766 & \textbf{0.0745} & 0.0757 & \textbf{0.0743}\\
2  & 0.0886 & \textbf{0.0529} & 0.0589 & \textbf{0.0505} & 0.0548 & \textbf{0.0505} & 0.0538 & \textbf{0.0503}\\
4  & 0.0646 & \textbf{0.0380} & 0.0447 & \textbf{0.0381} & 0.0421 & \textbf{0.0382} & 0.0413 & \textbf{0.0381}\\
5  & 0.0660 & \textbf{0.0350} & 0.0439 & \textbf{0.0354} & 0.0404 & \textbf{0.0355} & 0.0395 & \textbf{0.0354}\\
10 & 0.0501 & \textbf{0.0292} & 0.0372 & \textbf{0.0301} & 0.0351 & \textbf{0.0301} & 0.0344 & \textbf{0.0300}\\
15 & 0.0484 & \textbf{0.0271} & 0.0366 & \textbf{0.0280} & 0.0341 & \textbf{0.0280} & 0.0332 & \textbf{0.0279}\\
\bottomrule
\end{tabular}
\end{table}

\paragraph{Analysis.} The results reveal a consistent and interpretable pattern. Aggregated over the $24$ $(L,D)$ settings, FINO produces the better reconstruction on nearly every metric and configuration: lower ensemble-mean RMSE in all $24$ settings (Table~\ref{rev:tab:ddis-rmse}), higher SSIM in all $24$ (Table~\ref{rev:tab:ddis-ssim}), lower simulator data residual in $23$ (Table~\ref{rev:tab:ddis-residual}), and lower ensemble standard deviation in all $24$ (Table~\ref{rev:tab:ddis-std}).

The advantage of FINO is most pronounced when the guidance budget is limited. It is largest at the smallest denoiser budget, $D{=}2$, where FINO lowers ensemble-mean RMSE by $20$--$39\%$ for every $L$ (e.g., $0.0433$ vs.\ $0.0706$ at $L{=}2$). FINO is also nearly insensitive to $D$: for $L\geq2$ its ensemble-mean RMSE varies by at most $2.1\%$ across $D{=}2$--$5$, whereas that of FNO varies by $22$--$54\%$. For $D\geq3$, the gap is largest at moderate Langevin budgets ($L{=}2$--$5$). At $D{=}4,L{=}5$, FINO lowers RMSE by $5.8\%$ ($0.0339$ vs.\ $0.0360$) and the simulator residual by $11.3\%$ ($0.0625$ vs.\ $0.0705$), and FINO at $L{=}10$ already matches FNO at $L{=}15$ ($0.0302$ vs.\ $0.0303$)---the same accuracy at two-thirds of the Langevin budget. This is precisely the regime in which the surrogate gradient, rather than the prior or a large number of guidance iterations, carries the reconstruction, and it is where derivative supervision is expected to matter: a guidance direction that is more faithful to the simulator makes each Langevin update better spent. This behavior is consistent with the recovery decomposition of Theorem~1, in which the directional-derivative error, not the forward error, dominates when observations are sparse.

As the Langevin budget grows, the two surrogates \emph{saturate and converge} when the denoiser budget is sufficient. By $L{=}15$ their ensemble-mean RMSE differs by at most $2.6\%$ at $D{=}4,5$, and FNO is marginally ahead on the simulator residual at $D{=}5$ ($0.0516$ vs.\ $0.0523$). Intuitively, once many Langevin iterations have been spent against a fixed likelihood weight the data term is nearly satisfied regardless of the exact gradient direction, so the accuracy of the surrogate gradient becomes less decisive and the shared prior increasingly governs the outcome; the small residual differences at $L{=}15$ are within the variability expected over five targets. The practical reading is that FINO's derivative accuracy translates into improved \emph{budget efficiency}, which is the operationally relevant property when guidance evaluations are the dominant inference cost. This matters most for high-dimensional problems, where each Langevin step and each denoising step requires a pass through the surrogate or the denoiser, so sampling with large $L$ and $D$ quickly becomes expensive. FINO shifts part of this cost to training: derivative supervision is a one-time, upfront cost that is amortized over every subsequent inversion and every posterior sample. In other words, FINO trades a higher training cost for a lower sampling cost.

We note the scope of these observations. They are descriptive comparisons averaged over five test targets under a diffusion-prior checkpoint, and are not a claim about calibrated posterior uncertainty; the reported standard deviations summarize sampler dispersion only. Within this scope, they show that FINO is, at limited guidance budget, a more accurate surrogate for diffusion-prior-guided inversion, with its advantage concentrated exactly where the surrogate gradient does the reconstruction---in line with the mechanism our theory predicts.}

{
\subsection{Burgers point recovery under observation noise}
\label{rev:app:burgers-noise}
For each target, each draw is scaled to the two noise levels and reused across methods (Table~\ref{rev:tab:burgers-noise-results}). Forward-surrogate checkpoints stay fixed; NIO uses a noise-matched checkpoint at each level. The reported data scale is 1\% for clean inversion and matches the noise scale for noisy inversion. Inversion follows the Burgers protocol above.
\begin{table*}[!htbp]

\centering\small
\setlength{\tabcolsep}{3pt}
\caption{\textbf{Burgers point recovery under 1\% and 5\% observation noise.} Mean $\pm$ target standard deviation over the same 100 targets, paired across methods and these two noise levels. Percentages refer to the training-observation RMS. Bold marks the best reported neural mean, and the simulator is included as a reference. Data residuals are evaluated with the simulator against the corresponding noisy observations. For more details, refer to Appendix~\ref{rev:app:protocols}.}
\label{rev:tab:burgers-noise-results}
\resizebox{\textwidth}{!}{%
\begin{tabular}{lccc|ccc}
\toprule
& \multicolumn{3}{c|}{1\% noise} & \multicolumn{3}{c}{5\% noise} \\
\cmidrule(lr){2-4}\cmidrule(lr){5-7}
Method & RMSE $\downarrow$ & SSIM $\uparrow$ & Residual $\downarrow$ & RMSE $\downarrow$ & SSIM $\uparrow$ & Residual $\downarrow$ \\
\midrule
FNO & $0.2454 \pm 0.0330$ & $0.5719 \pm 0.0554$ & $0.0709 \pm 0.0248$ & $0.2060 \pm 0.0141$ & $0.6142 \pm 0.0482$ & $0.0645 \pm 0.0088$ \\
DINO & $0.4142 \pm 0.0905$ & $0.1396 \pm 0.0685$ & $0.2211 \pm 0.0603$ & $0.4026 \pm 0.0795$ & $0.1450 \pm 0.0700$ & $0.2168 \pm 0.0540$ \\
PINO & $0.3003 \pm 0.0609$ & $0.4921 \pm 0.0629$ & $0.0994 \pm 0.0465$ & $0.2184 \pm 0.0182$ & $0.5740 \pm 0.0533$ & $0.0722 \pm 0.0123$ \\
FINO & $0.1879 \pm 0.0227$ & $0.7263 \pm 0.0411$ & $\mathbf{0.0304} \pm 0.0101$ & $\mathbf{0.1682} \pm 0.0095$ & $\mathbf{0.7337} \pm 0.0425$ & $\mathbf{0.0409} \pm 0.0028$ \\
Random-JVP & $\mathbf{0.1792} \pm 0.0239$ & $\mathbf{0.7457} \pm 0.0437$ & $0.0307 \pm 0.0101$ & $0.1691 \pm 0.0097$ & $0.7316 \pm 0.0441$ & $0.0411 \pm 0.0036$ \\
NIO & $0.3861 \pm 0.0399$ & $0.0265 \pm 0.0196$ & $0.2101 \pm 0.0304$ & $0.3904 \pm 0.0406$ & $0.0213 \pm 0.0151$ & $0.2180 \pm 0.0309$ \\
Simulator & $0.1324 \pm 0.0075$ & $0.8417 \pm 0.0297$ & $0.0061 \pm 0.0004$ & $0.1570 \pm 0.0089$ & $0.7639 \pm 0.0431$ & $0.0331 \pm 0.0018$ \\
\bottomrule
\end{tabular}%
}
\end{table*}
}

{
\subsection{Gaussian probing of a fixed empirical Fisher matrix}
\label{rev:app:empirical-fisher-budget}

\paragraph{Fixed reference and protocol.}
We use nonlinear Navier--Stokes on a $64\times64$ grid, with $\mathrm{Re}=100$, $T=2$, and timestep $0.01$: 4,096 physical initial-vorticity coordinates without prior whitening, and 256 fixed sensors. Full observed Jacobians $J_i\in\mathbb R^{256\times4096}$ were cached in float64 for the first 16 archived training fields. The leading 64 eigenvectors of $H_{16}=16^{-1}\sum_{i=1}^{16}J_i^\top J_i$ were computed by a dense float64 eigensolve; the reported reference eigenpair residual is $1.33\times10^{-15}$.

For each probe budget $\ell$, independent standard Gaussian observation-space probes form $\Omega_{i,\ell}\in\mathbb R^{256\times\ell}$ and
\[
\widehat H_{16,\ell}=\frac1{16\ell}\sum_{i=1}^{16}
J_i^\top\Omega_{i,\ell}\Omega_{i,\ell}^{\top}J_i.
\]
The estimated rank is always 64. Three seeds use nested probe prefixes across budgets, making budget comparisons paired. Standard deviations describe probe-seed variation conditional on the same inputs. Products use cached Jacobians; no neural training or new inversion occurs.

\paragraph{Energy metric.}
For an orthonormal estimated basis $Q\in\mathbb R^{4096\times64}$, define
\[
\rho_{64}(Q)=
\frac{\operatorname{tr}(Q^\top H_{16}Q)}
{\sum_{j=1}^{64}\lambda_j(H_{16})}.
\]
Its denominator is the optimal rank-64 capture, not the total trace. The optimal rank-64 subspace captures $57.46\%$ of total Fisher energy, so total-energy capture is approximately $0.5746\rho_{64}(Q)$: $36.30\%$ and $56.27\%$ at the two endpoint budgets.

\begin{table}[htbp]

\centering
\caption{Gaussian-probe approximation of the fixed 16-input NS Fisher reference. Energy capture is relative to the optimal rank-64 capture; higher is better. Entries are percentage capture (mean $\pm$ sample SD over three probe seeds).}
\label{rev:tab:empirical-fisher-budget}
\begin{tabular}{rrc}
\toprule
Probes per input $\ell$ & Logical probes $16\ell$ & $100\rho_{64}$ \\
\midrule
4   & 64    & $63.17\pm0.34$ \\
8   & 128   & $72.71\pm0.36$ \\
16  & 256   & $81.10\pm0.36$ \\
32  & 512   & $87.81\pm0.18$ \\
64  & 1,024 & $93.00\pm0.17$ \\
256 & 4,096 & $97.93\pm0.04$ \\
\bottomrule
\end{tabular}
\end{table}

\paragraph{Interpretation.}
Appendix~\ref{rev:app:fisher-estimation} gives $\mathbb E_\Omega\|\widehat H_{16,\ell}-H_{16}\|_F^2=O(\ell^{-1})$ for fixed Jacobians. The table measures a different quantity, subspace energy capture. Gaussian probes at $\ell=256$ are not an orthogonal observation basis, so the estimate is not exact. At that budget, mean overlap is $92.6\%$ but the largest-angle sine is approximately $0.974$.

}

{
\subsection{Common-state Navier--Stokes alignment and gradients}
\label{rev:app:ns-gradient-pilot}
Both surrogates are evaluated at the same initial, intermediate, and final parameter states along FINO inversion trajectories for three held-out targets (Figure~\ref{rev:fig:ns-gradient-pilot} and Table~\ref{rev:tab:ns-gradient-pilot}). For the whitened simulator and surrogate outputs $\boldsymbol{u},\boldsymbol{u}_\theta$ and common data $\boldsymbol{y}$, write $\boldsymbol{r}=\boldsymbol{u}-\boldsymbol{y}$, $\boldsymbol{e}=\boldsymbol{u}_\theta-\boldsymbol{u}$, $\boldsymbol{g}=\boldsymbol{J}^\top \boldsymbol{r}$, and $\boldsymbol{g}_\theta=\boldsymbol{J}_\theta^\top(\boldsymbol{r}+\boldsymbol{e})$. Actual relative gradient error is $\|\boldsymbol{g}_\theta-\boldsymbol{g}\|/\|\boldsymbol{g}\|$. The common-residual comparison replaces $\boldsymbol{g}_\theta$ by $\boldsymbol{J}_\theta^\top \boldsymbol{r}$ and therefore isolates the derivative action $(\boldsymbol{J}_\theta-\boldsymbol{J})^\top \boldsymbol{r}$.

\begin{table}[htbp]

\centering
\caption{Reported mean relative gradient errors over three held-out NS targets, with both models evaluated at common FINO trajectory states. Final mean signed gradient cosine is $0.591$ for FNO and $0.945$ for FINO. }
\label{rev:tab:ns-gradient-pilot}
\begin{tabular}{lcc}
\toprule
Trajectory stage & FNO & FINO \\
\midrule
Initial & 0.634 & \textbf{0.201} \\
Intermediate & 0.652 & \textbf{0.203} \\
Final & 1.259 & \textbf{0.327} \\
\bottomrule
\end{tabular}
\end{table}

\begin{figure}[p]

\centering
\includegraphics[width=\linewidth]{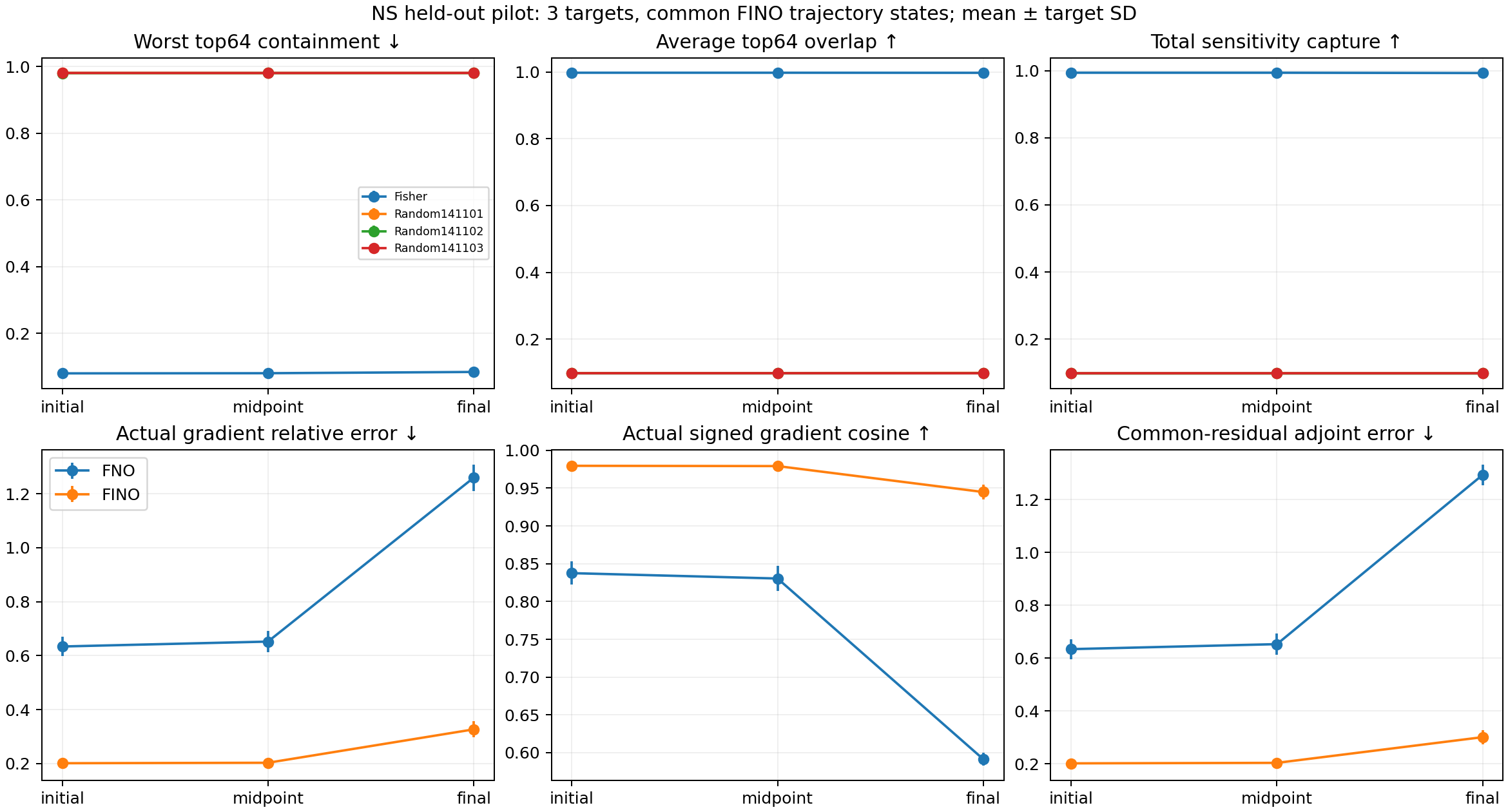}
\caption{Three-target NS diagnostic at common FINO trajectory states. Top: local top-64 worst-direction containment, average overlap, and captured squared observed-Jacobian energy. The Fisher basis captures $99.3$--$99.4\%$ of this energy, versus approximately $9.8\%$ for rank-matched random bases. Random curves are geometric basis controls, distinct from the trained random-direction models in Table~\ref{rev:tab:random-probe-ten}. Bottom: actual gradient relative error, signed cosine, and common-residual adjoint error. Error bars denote mean $\pm$ target SD.}
\label{rev:fig:ns-gradient-pilot}
\end{figure}

For an orthonormal supervision basis $\boldsymbol{W}_m$ and local basis $\boldsymbol{V}_{64}$, the plotted quantities are $\|(\boldsymbol{I}-\boldsymbol{W}_m\boldsymbol{W}_m^\top)\boldsymbol{V}_{64}\|_{\rm op}$, $\|\boldsymbol{W}_m^\top \boldsymbol{V}_{64}\|_F^2/64$, and $\|\boldsymbol{J}\boldsymbol{W}_m\|_F^2/\|\boldsymbol{J}\|_F^2$. The first tests worst-direction containment and the last measures Fisher trace capture.
}

{
\subsection{Forward--inverse tradeoffs}
\label{rev:app:pareto}
A configuration is nondominated if no displayed alternative is at least as accurate in both metrics and strictly better in one (Figure~\ref{rev:fig:mect-forward-inverse}). Among the four plotted methods, FINO is the only nondominated Burgers configuration. On NS, FINO dominates FNO, while FINO and PINO trade inverse and forward accuracy. On Darcy, FNO outperforms FINO in both metrics.

\begin{figure}[htbp]

\centering
\includegraphics[width=\linewidth]{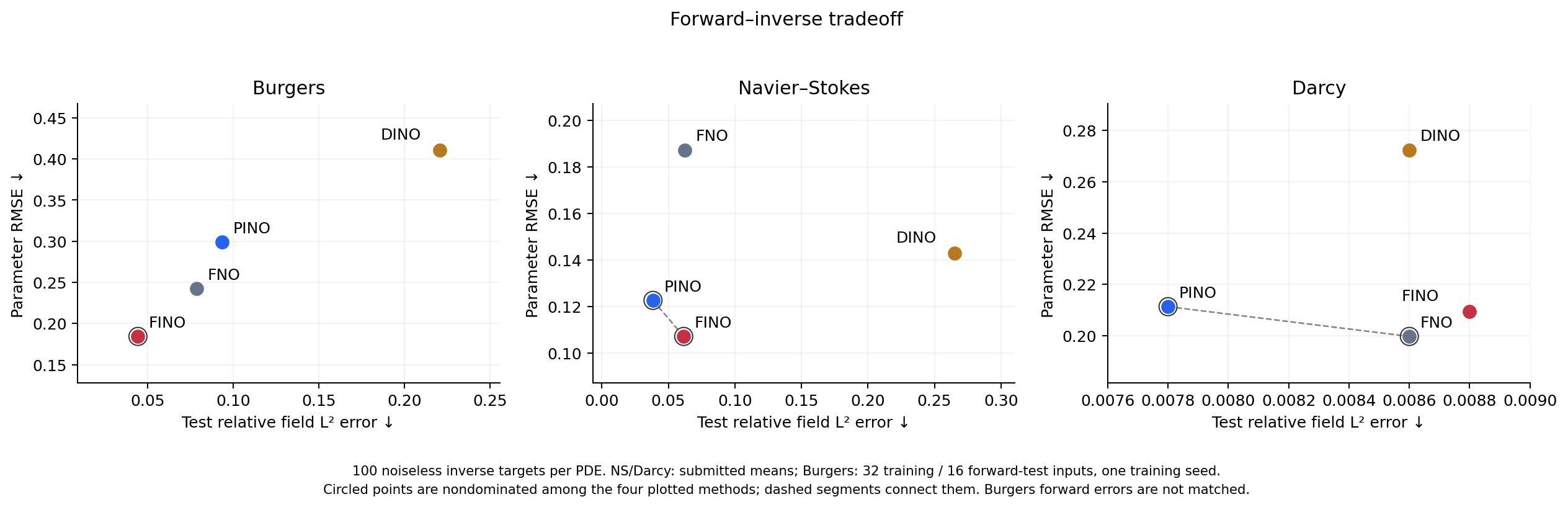}
\caption{Forward test relative $L^2$ error versus mean reconstruction RMSE over 100 noiseless inverse targets per PDE; lower is better. Circled points are nondominated among the four plotted methods; dashed segments are visual guides, not evaluated intermediate models or significance tests. NIO has no forward-error coordinate, and Random-JVP is reported separately.}
\label{rev:fig:mect-forward-inverse}
\end{figure}
}

{
\clearpage
\subsection{RTM directional-derivative comparison}
\label{rev:app:rtm-jvp}
\label{rev:app:vszl-seismic-gradients}
We compare FNO and FINO-64 JVPs against stored test derivative labels for a test sample, using the same velocity, migration background, and first three ground-truth input directions. For direction $\boldsymbol w_k$, write $\boldsymbol t_k$ for the stored label and $\boldsymbol q_{\theta,k}=\boldsymbol J_\theta\boldsymbol w_k$ for the surrogate JVP. Relative error is $\|\boldsymbol q_{\theta,k}-\boldsymbol t_k\|_2/\|\boldsymbol t_k\|_2$; signed cosine is their normalized inner product.

\begin{table}[htbp]

\centering\small
\caption{Alignment between ground-truth directional derivative and learned directional derivative on a test sample. The final row averages the three directional metrics.}
\label{rev:tab:rtm-jvp}
\begin{tabular}{lrrrr}
\toprule
& \multicolumn{2}{c}{Relative JVP error $\downarrow$} & \multicolumn{2}{c}{Signed cosine $\uparrow$} \\
\cmidrule(lr){2-3}\cmidrule(lr){4-5}
Direction & FNO & FINO-64 & FNO & FINO-64 \\
\midrule
0 & 2.5975 & \textbf{1.6682} & 0.1458 & \textbf{0.4034} \\
1 & 1.4735 & \textbf{1.0659} & 0.0979 & \textbf{0.5129} \\
2 & 1.1450 & \textbf{0.5526} & 0.0497 & \textbf{0.8335} \\
\midrule
Mean & 1.7387 & \textbf{1.0956} & 0.0978 & \textbf{0.5833} \\
\bottomrule
\end{tabular}
\end{table}

FINO-64 improves both metrics in all three leading directions, reducing mean relative error by $37.0\%$ and increasing mean signed cosine from $0.098$ to $0.583$.

\begin{figure}[htbp]

\centering
{\footnotesize\hspace*{0.02\linewidth}\makebox[0.30\linewidth]{Ground-truth test JVP label}\makebox[0.30\linewidth]{FNO JVP}\makebox[0.30\linewidth]{FINO-64 JVP}\par}
\includegraphics[width=\linewidth,]{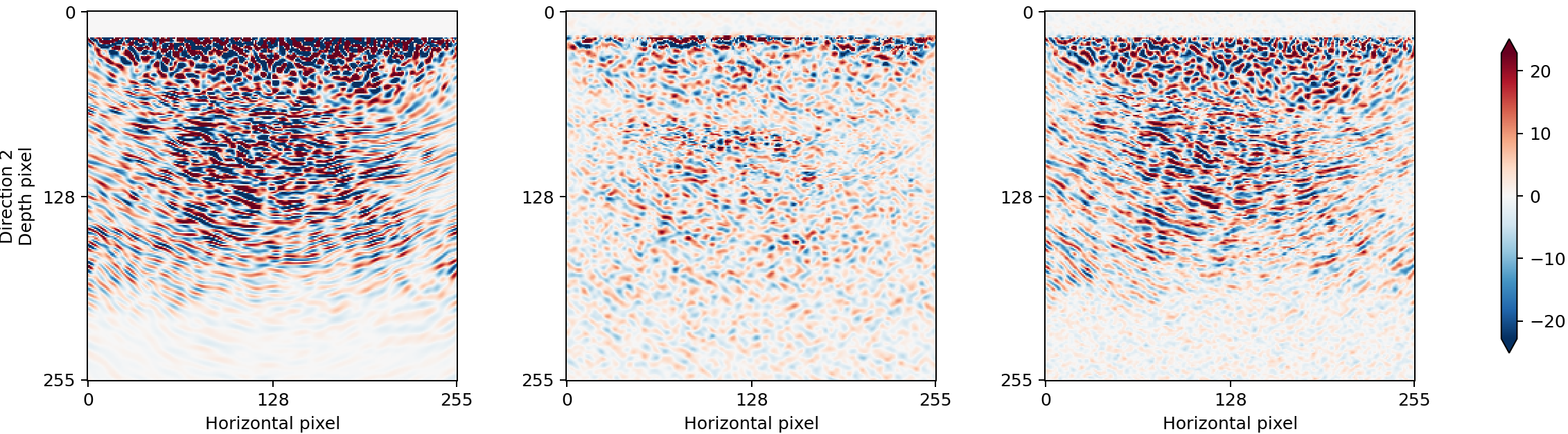}
\caption{Direction 2 of a test sample, showing the strongest FINO agreement among the three evaluated directions; Table~\ref{rev:tab:rtm-jvp} reports all three.}
\label{rev:fig:rtm-jvp-direction2}
\end{figure}

\par}

\section{General sensitivity constructions}
\label{app:sensitivity-constructions}

Let $\mathcal G:\R^{d_{\rm in}}\to\R^p$ be differentiable and let
$\boldsymbol W\succeq0$ satisfy
$\E_\mu\|\boldsymbol W^{1/2}D\mathcal G\|_F^2<\infty$. Define
\[
\boldsymbol H[\mathcal G,\boldsymbol W;\mu]
:=\E_{\boldsymbol a\sim\mu}
\left[D\mathcal G(\boldsymbol a)^\top
\boldsymbol W D\mathcal G(\boldsymbol a)\right].
\]
For every direction $\boldsymbol v$,
\[
\boldsymbol v^\top\boldsymbol H[\mathcal G,\boldsymbol W;\mu]
\boldsymbol v
=\E_\mu\|\boldsymbol W^{1/2}
D\mathcal G(\boldsymbol a)\boldsymbol v\|_2^2,
\]
so the leading eigenvectors identify input directions with large average
response in the chosen output metric \citep{zahm2020vectoractive}.

This construction includes scalar subspaces
($p=1$, $\boldsymbol W=1$) \citep{constantine2014active}; fixed-data
misfit subspaces ($\mathcal G=\mathcal L$)
\citep{constantine2016mcmc}; unweighted observation subspaces
($\mathcal G=\mathcal R\mathcal F$, $\boldsymbol W=\boldsymbol I$);
the full-field metric
($\mathcal G=\mathcal F$, $\boldsymbol W=\boldsymbol M_{\rm out}$);
and the noise-weighted metric
($\mathcal G=\mathcal R\mathcal F$,
$\boldsymbol W=\boldsymbol\Sigma_{\rm obs}^{-1}$). DE-DeepONet uses the
full-field output geometry to select reduced input directions and then
supervises the corresponding full-field directional derivatives
\citep{dedeep}; DIFNO likewise targets derivatives of the PDE solution
operator \citep{difno}.

For completeness, under the Gaussian observation model,
\[
\nabla_{\boldsymbol a}\log p(\boldsymbol y\mid\boldsymbol a)
=\widetilde{\boldsymbol J}(\boldsymbol a)^\top
\boldsymbol\Sigma_{\rm obs}^{-1/2}
(\boldsymbol y-\mathcal R\mathcal F(\boldsymbol a)).
\]
Taking its conditional second moment gives
\[
\E_{\boldsymbol y\mid\boldsymbol a}
\left[\nabla\log p\,\nabla\log p^\top\right]
=\widetilde{\boldsymbol J}(\boldsymbol a)^\top
\widetilde{\boldsymbol J}(\boldsymbol a)
=\boldsymbol H_{\rm F}(\boldsymbol a),
\]
and averaging over $\mu$ gives $\bar{\boldsymbol H}_{\rm F}$. An
unweighted observation subspace uses
$\E_\mu[\boldsymbol J_{\mathcal F}^\top\mathcal R^\top\mathcal R
\boldsymbol J_{\mathcal F}]$; it has the same eigenvectors when
$\boldsymbol\Sigma_{\rm obs}=\sigma^2\boldsymbol I$, but may differ for
heteroscedastic or correlated noise. Unlike a fixed-data misfit subspace,
$\bar{\boldsymbol H}_{\rm F}$ is independent of the realized residual.

\section{A two-mode advection--diffusion example}
\label{app:selection-example}

We isolate the choice of one derivative-supervision direction in a
periodic initial-condition inverse problem. On $x\in[0,2\pi)$, let
\[
\partial_tu+b\partial_xu=\kappa\partial_{xx}u,
\qquad
u(0,x)=a_1\phi_1(x)+a_2\phi_4(x),
\qquad
\phi_j(x):=\frac{\cos(jx)}{\sqrt{\pi}}.
\]
The modes are orthonormal in $L^2(0,2\pi)$. Writing
$s_j:=e^{-\kappa j^2T}$ and
$\psi_j(x):=\phi_j(x-bT)$, the full solution field at time $T$ is
\[
\mathcal F(\boldsymbol a)(x)
=s_1a_1\psi_1(x)+s_4a_2\psi_4(x).
\]
Choose $\kappa T=\log(10)/15$, so $s_1=10s_4$. A sensor at
$x_s=bT+\pi/2$ with $\mathcal Ru:=\sqrt{\pi}\,u(x_s)$ observes
\[
y=\mathcal R\mathcal F(\boldsymbol a)+\eta
=s_4a_2+\eta,
\qquad \eta\sim\mathcal N(0,\tau^2).
\]
The first mode dominates the full-field $L^2$ response but vanishes
at the sensor. With the $L^2$ field metric, the constant-Jacobian
sensitivity matrices are
\[
\boldsymbol H_{\rm field}
=\operatorname{diag}(s_1^2,s_4^2),
\qquad
\bar{\boldsymbol H}_{\rm F}
=\operatorname{diag}(0,s_4^2/\tau^2).
\]
Thus rank-one field sensitivity selects $\boldsymbol e_1$, whereas
Fisher sensitivity selects $\boldsymbol e_2$. Their full-output JVP
targets are $s_1\psi_1$ and $s_4\psi_4$, respectively.

To make the training effect explicit, use the same surrogate family
$\mathcal F_{\nn}(\boldsymbol a;x)
=ka_1\psi_1(x)+ca_2\psi_4(x)$ for both selections. Let $\mu$
assign equal probability to independent
$a_1\in\{-1,1\}$ and $a_2\in\{-0.2,0.2\}$, and minimize the same
simplified quadratic objective, changing only the unit direction
$\boldsymbol v$:
\[
\mathcal J_{\boldsymbol v}(k,c)
:=\E_\mu\|\mathcal F_{\nn}-\mathcal F\|_{L^2}^2
+\lambda_D\|(D\mathcal F_{\nn}-D\mathcal F)
\boldsymbol v\|_{L^2}^2+\rho(k^2+c^2).
\]
The common value term is $(k-s_1)^2+0.04(c-s_4)^2$; the JVP term is
$\lambda_D(k-s_1)^2$ for $\boldsymbol v=\boldsymbol e_1$ and
$\lambda_D(c-s_4)^2$ for $\boldsymbol v=\boldsymbol e_2$. Hence
\[
\begin{aligned}
(k_{\rm field},c_{\rm field})
&=\left(\frac{(1+\lambda_D)s_1}{1+\lambda_D+\rho},
\frac{0.04s_4}{0.04+\rho}\right),\\
(k_{\rm F},c_{\rm F})
&=\left(\frac{s_1}{1+\rho},
\frac{(0.04+\lambda_D)s_4}{0.04+\lambda_D+\rho}\right).
\end{aligned}
\]
For $\lambda_D=0.9$ and $\rho=0.06$, these are approximately
$(0.9694s_1,0.4s_4)$ and $(0.9434s_1,0.94s_4)$. Because
$s_1=10s_4$, the expected squared forward-field errors are
$0.108s_4^2$ and $0.321s_4^2$, respectively: field-sensitivity
supervision has the better forward-field fit.

Nevertheless, take $\boldsymbol a^\star=(0,0.2)^\top$ and a
zero-noise realization $y=0.2s_4$. Starting from $a_1=0$, surrogate
maximum-likelihood inversion leaves the unobserved coordinate at zero
and yields $\widehat a_2=y/c$. Therefore
\[
\widehat a_{2,{\rm field}}=0.5,
\qquad
\widehat a_{2,{\rm F}}\approx0.213,
\qquad
|\widehat a_{2,{\rm field}}-a_2^\star|=0.300,
\quad
|\widehat a_{2,{\rm F}}-a_2^\star|\approx0.0128.
\]
Both surrogate observation residuals vanish, while their
simulator-evaluated residuals are $s_4$ times the displayed recovery
errors. At the shared initialization, relative likelihood-gradient
errors in the $a_2$ direction are $|1-c/s_4|=0.60$ and $0.06$.
For nonzero observation noise, the error remains explicit:
\[
\E_\eta(\widehat a_2-a_2^\star)^2
=\left(\frac{s_4}{c}-1\right)^2(a_2^\star)^2
+\frac{\tau^2}{c^2}.
\]
For example, at $\tau=0.01s_4$, the two root-mean-squared recovery
errors are approximately $0.301$ and $0.0166$.

This construction is illustrative, not the numerical FINO training
protocol. Its diagonal two-mode map, exactly nodal sensor, and explicit
weight decay make the mechanism transparent. Shifting the sensor by
$\delta$ changes its two sensitivities to
$-s_1\sin\delta$ and $s_4\cos(4\delta)$; thus the Fisher direction
remains close to $\boldsymbol e_2$ when
$10|\sin\delta|\ll|\cos(4\delta)|$, without an exact null.
If $\rho=0$, both surrogates fit this affine map exactly and their
inversions coincide; the example does not assert universal FINO
superiority.

\section{Field--measurement geometry}
\label{app:field-measurement}

\begin{lemma}[Field--measurement composition]
\label{lem:field-measurement-composition}
If $\boldsymbol\Sigma_{\rm obs}\succ0$, then
\[
\begin{aligned}
\operatorname{rank}\boldsymbol H_{\rm F}
&=\operatorname{rank}(\mathcal R\boldsymbol J_{\mathcal F})\\
&=\operatorname{rank}\boldsymbol J_{\mathcal F}
-\dim(\operatorname{range}\boldsymbol J_{\mathcal F}
\cap\ker\mathcal R)
\leq\min\{\operatorname{rank}\boldsymbol J_{\mathcal F},
\operatorname{rank}\mathcal R\}.
\end{aligned}
\]
Moreover, with
$\mathcal R_{\rm w}=\boldsymbol\Sigma_{\rm obs}^{-1/2}\mathcal R$,
\[
\lambda_{i+j-1}(\boldsymbol H_{\rm F})
\leq\sigma_i(\mathcal R_{\rm w})^2
\sigma_j(\boldsymbol J_{\mathcal F})^2,
\qquad i,j\geq1,\quad i+j-1\leq d_{\rm in}.
\]
The singular values of the factors alone do not determine the Fisher
spectrum; their singular-vector alignment also matters.
\end{lemma}

\begin{proof}
Let $\boldsymbol B=\mathcal R_{\rm w}\boldsymbol J_{\mathcal F}$.
Because $\boldsymbol H_{\rm F}=\boldsymbol B^\top\boldsymbol B$,
$\operatorname{rank}\boldsymbol H_{\rm F}=\operatorname{rank}\boldsymbol B$.
Whitening is invertible, so
$\ker\mathcal R_{\rm w}=\ker\mathcal R$. Rank--nullity applied to the
restriction of $\mathcal R$ to
$\operatorname{range}\boldsymbol J_{\mathcal F}$ proves the rank identity.
The spectral inequality follows from
$\lambda_k(\boldsymbol H_{\rm F})=\sigma_k(\boldsymbol B)^2$ and the
multiplicative singular-value inequality \citep{horn1991topics}.

For alignment problem between $\boldsymbol{J}_\mathcal{F}$ and $\mathcal{R}_W$, take
$\mathcal R_{\rm w}=[1\;0]$ and
\[
\boldsymbol J_1=\begin{bmatrix}1&0\\0&0\end{bmatrix},
\qquad
\boldsymbol J_2=\begin{bmatrix}0&0\\0&1\end{bmatrix}.
\]
The two Jacobians have identical singular values, but
$\mathcal R_{\rm w}\boldsymbol J_1=[1\;0]$ whereas
$\mathcal R_{\rm w}\boldsymbol J_2=\boldsymbol0$, giving Fisher ranks
one and zero.
\end{proof}

\section{Inverse rank and the bias--variance tradeoff}
\label{app:rank-selection}

\subsection{Proof of Proposition~\ref{prop:fisher-stability-subspace}}
\label{app:stability-proof}
Because
$\|\widetilde{\boldsymbol J}\boldsymbol v\|_2^2
=\boldsymbol v^\top\boldsymbol H_{\rm F}\boldsymbol v$, the proposition
is the Courant--Fischer characterization of $\lambda_r$
\citep{golub2013matrix}. Repeated eigenvalues at the truncation boundary
may make the maximizing subspace nonunique.

In the affine model, the noise-induced variance of the retained
coefficient along $\boldsymbol v_i$ is $\lambda_i^{-1}$. A tolerated
coordinate standard error $u$ therefore suggests retaining
$\lambda_i\geq u^{-2}$, with $u$ interpreted in the chosen coordinate
scaling. A percentage-energy rule instead chooses the smallest $r$ with
\[
\frac{\sum_{i=1}^r\lambda_i}
     {\sum_{i=1}^{d_{\rm in}}\lambda_i}\geq\eta.
\]
The first criterion controls estimation uncertainty; the second only
measures spectral concentration.

\begin{corollary}[Retained rank and expected recovery]
\label{cor:rank-recovery-tradeoff}
Let $\widehat{\boldsymbol a}_{{\rm MLE},r}$ be the affine simulator MLE
restricted to the first $r$ Fisher eigenvectors. For
$1\leq r<s\leq\operatorname{rank}\widetilde{\boldsymbol J}$,
\begin{equation}
\begin{aligned}
&\E_{\boldsymbol\xi}
\|\widehat{\boldsymbol a}_{{\rm MLE},s}-\boldsymbol a^\star\|_2^2
-\E_{\boldsymbol\xi}
\|\widehat{\boldsymbol a}_{{\rm MLE},r}-\boldsymbol a^\star\|_2^2\\
&\qquad=\sum_{i=r+1}^{s}
\left[\lambda_i^{-1}
-|\boldsymbol v_i^\top
(\boldsymbol a^\star-\boldsymbol a_{\rm ref})|^2\right].
\end{aligned}
\label{eq:rank-recovery-difference}
\end{equation}
Thus increasing the rank improves expected recovery if and only if the
newly recovered truth energy exceeds $\sum_{i=r+1}^s\lambda_i^{-1}$.
\end{corollary}

\begin{proof}
Equation~\eqref{eq:restricted-truth-identity} and the Fisher eigenbasis
give
\[
\E_{\boldsymbol\xi}
\|\widehat{\boldsymbol a}_{{\rm MLE},r}-\boldsymbol a^\star\|_2^2
=\sum_{i>r}|\boldsymbol v_i^\top
(\boldsymbol a^\star-\boldsymbol a_{\rm ref})|^2
+\sum_{i=1}^r\lambda_i^{-1}.
\]
Subtracting the expressions for $s$ and $r$ proves the result.
\end{proof}

If $r=\operatorname{rank}\widetilde{\boldsymbol J}$, the restricted
solution is the simulator MLE closest to $\boldsymbol a_{\rm ref}$; for
smaller $r$, it minimizes the likelihood only within the selected affine
space.

\section{Proof of the recovery theorem}
\label{app:recovery-proof}

Let
$\boldsymbol A:=\widetilde{\boldsymbol J}\boldsymbol V$ and
$\boldsymbol B:=\widetilde{\boldsymbol J}_{\nn}\boldsymbol V$.
Because $\lambda_r>0$, $\boldsymbol A$ has full column rank and
$\sigma_{\min}(\boldsymbol A)=\sqrt{\lambda_r}$.

\paragraph{Part (i).}
Write
$\boldsymbol z^\star=\boldsymbol V^\top
(\boldsymbol a^\star-\boldsymbol a_{\rm ref})$. Then
$\boldsymbol a^\star=\boldsymbol a_{\rm ref}
+\boldsymbol V\boldsymbol z^\star+\boldsymbol t_{\rm trunc}$. Along the
restricted space, the whitened simulator residual is
\[
\boldsymbol r(\boldsymbol z)
=\boldsymbol A(\boldsymbol z-\boldsymbol z^\star)
-\widetilde{\boldsymbol J}\boldsymbol t_{\rm trunc}
-\boldsymbol\xi.
\]
Since $\boldsymbol V$ is a Fisher eigenbasis and
$\boldsymbol t_{\rm trunc}\in\operatorname{range}\boldsymbol Q$,
$\boldsymbol A^\top\widetilde{\boldsymbol J}
\boldsymbol t_{\rm trunc}=\boldsymbol0$. The normal equations therefore
give
$\widehat{\boldsymbol z}_{\rm MLE}-\boldsymbol z^\star
=\boldsymbol A^\dagger\boldsymbol\xi$. Orthogonality of
$\operatorname{range}\boldsymbol V$ and
$\operatorname{range}\boldsymbol Q$ yields
\eqref{eq:restricted-truth-identity}.

\paragraph{Part (ii).}
Let
$\boldsymbol E:=\boldsymbol B-\boldsymbol A$. By definition,
$\|\boldsymbol E\|_{\op}\leq\varepsilon_{\rm nn,Fisher}$, so Weyl's
inequality gives
$\sigma_{\min}(\boldsymbol B)\geq\delta_r>0$. At the simulator MLE,
write the surrogate residual as
$\boldsymbol r_{\nn}=\boldsymbol r+\boldsymbol e$, where
$\|\boldsymbol e\|_2\leq\varepsilon_{\rm nn,forward}$ and
$\boldsymbol A^\top\boldsymbol r=\boldsymbol0$. The surrogate normal
equations give
\[
\widehat{\boldsymbol z}_{\nn}-\widehat{\boldsymbol z}
=-(\boldsymbol B^\top\boldsymbol B)^{-1}
\boldsymbol B^\top(\boldsymbol r+\boldsymbol e).
\]
The $\boldsymbol e$ term is bounded by
$\varepsilon_{\rm nn,forward}/\delta_r$. Moreover,
$\boldsymbol B^\top\boldsymbol r
=(\boldsymbol B-\boldsymbol A)^\top\boldsymbol r$, so the residual term
is bounded by
$\varepsilon_{\rm nn,Fisher}\varepsilon_{\rm sim}/\delta_r^2$.
This proves~\eqref{eq:restricted-surrogate-error}.

\paragraph{Part (iii).}
Set $\boldsymbol D:=\widetilde{\boldsymbol J}_{\nn}\boldsymbol Q$.
For a fixed complementary displacement $\boldsymbol q$, the conditional
surrogate minimizer in retained coordinates differs from the restricted
surrogate minimizer by
$-\boldsymbol B^\dagger\boldsymbol D\boldsymbol q$ and hence by at most
$c_r\|\boldsymbol q\|_2$. At an arbitrary point $\boldsymbol a_t$, the
distance in retained coordinates to this conditional minimizer is at most
$g_{\rm F,t}/\sigma_{\min}(\boldsymbol B)^2
\leq g_{\rm F,t}/\delta_r^2$. Combining these two bounds with part (ii)
and
$\|\widehat{\boldsymbol z}-\boldsymbol z^\star\|_2
=\|\boldsymbol A^\dagger\boldsymbol\xi\|_2$ gives the retained-coordinate
term in~\eqref{eq:full-space-recovery}. The complementary error is
$\boldsymbol q_t-\boldsymbol t_{\rm trunc}$ and is orthogonal to the
retained error, proving the squared bound.

For fidelity to the restricted simulator MLE rather than to
$\boldsymbol a^\star$, the same argument replaces
$\|\boldsymbol q_t-\boldsymbol t_{\rm trunc}\|_2^2$ by
$\|\boldsymbol q_t\|_2^2$ and omits the simulator-noise term.

\begin{corollary}[Consistency with the simulator-based estimator]
\label{cor:surrogate-MLE}
Suppose that the retained observed Jacobian is uniformly identifiable,
with $\sqrt{\lambda_r}>\epsilon_{\rm Fisher}$, and let
$\widehat{\boldsymbol a}$ and
$\widehat{\boldsymbol a}_{\rm nn}$ denote the simulator- and
surrogate-based maximum-likelihood solutions in the retained Fisher
coordinates. If
\[
\epsilon_{\rm forward}\longrightarrow 0,
\qquad
\epsilon_{\rm Fisher}\longrightarrow 0,
\]
then
\[
\|\widehat{\boldsymbol a}_{\rm nn}
  -\widehat{\boldsymbol a}\|_2
\longrightarrow 0.
\]
If the retained Fisher coordinates span the complete
positive-eigenvalue Fisher subspace, this limit agrees with the
observation-identifiable component of a full-space simulator-based
maximum-likelihood solution.
\end{corollary}

\section{Why value fitting is insufficient}
\label{app:value-derivatives}

\begin{corollary}[Value matching does not control retained derivatives]
\label{cor:value-only-derivatives}
Fix finitely many distinct inputs, a point $\boldsymbol a_c$, and an
orthonormal $\boldsymbol V\in\R^{d_{\rm in}\times r}$ with $r\geq1$.
If $\boldsymbol\Sigma_{\rm obs}\succ0$ and
$\mathcal R\neq\boldsymbol0$, then for every $K>0$ there exists a ReLU
surrogate that matches $\mathcal F$ at those inputs and at
$\boldsymbol a_c$, while
\[
\|[\widetilde{\boldsymbol J}_{\nn}(\boldsymbol a_c)
-\widetilde{\boldsymbol J}(\boldsymbol a_c)]\boldsymbol V\|_{\op}=K.
\]
\end{corollary}

\begin{proof}
Proposition~1 of \citet{czarnecki2017sobolev} implies that, for a finite
set of interpolation constraints, a sufficiently expressive ReLU network
can match the prescribed values while independently prescribing a
directional derivative at $\boldsymbol a_c$. Choose a nonzero direction
in $\operatorname{range}\boldsymbol V$ and an output direction not
annihilated by $\mathcal R$. Adding the resulting zero-value interpolant
to a value-matching network leaves every prescribed value unchanged.
Scaling this perturbation sets the whitened observed directional error to
any $K>0$.
\end{proof}

This is an existence statement, not a claim that every value-trained
network has inaccurate derivatives. It shows only that value error alone
cannot provide the derivative control required by
Theorem~\ref{thm:restricted-fisher-recovery}.

\section{Additional spectral consequences}
\label{app:spectral-results}

The derivative--residual contribution in
\eqref{eq:restricted-surrogate-error} exceeds the forward contribution
exactly when
\[
\varepsilon_{\rm nn,Fisher}\varepsilon_{\rm sim}
>\varepsilon_{\rm nn,forward}
(\sqrt{\lambda_r}-\varepsilon_{\rm nn,Fisher}).
\]
This compares terms in an upper bound, not their realized contributions.

\begin{proposition}[Spectral weighting of derivative improvements]
\label{prop:spectral-gradient-benefit}
At a point where the baseline and derivative-trained surrogates match the
observed simulator value, hold their Jacobians fixed and average over
standardized residuals
$\E[\boldsymbol\rho\boldsymbol\rho^\top]=\boldsymbol I$. With
$e_{b,i}$ and $\mathcal G_b$ defined in Section~\ref{sec:theory},
\[
\mathcal G_{\rm base}-\mathcal G_{\rm deriv}
=\sum_{i=1}^r\lambda_i
(e_{\rm base,i}^2-e_{\rm deriv,i}^2).
\]
\end{proposition}

\begin{proof}
Observed value matching makes the two losses share the same standardized
residual. Hence the retained gradient discrepancy for surrogate $b$ is
$\boldsymbol V\boldsymbol V^\top
(\widetilde{\boldsymbol J}_b-\widetilde{\boldsymbol J})^\top
\boldsymbol\rho$. Taking its squared norm and expectation gives
\[
\mathcal G_b
=\sum_{i=1}^r
\|(\widetilde{\boldsymbol J}_b-\widetilde{\boldsymbol J})
\boldsymbol v_i\|_2^2
=\sum_{i=1}^r\lambda_i e_{b,i}^2.
\]
Subtracting the two expressions proves the claim.
\end{proof}

Thus, for common nonnegative improvements
$\Delta_i=e_{\rm base,i}^2-e_{\rm deriv,i}^2$, a coordinatewise larger
retained spectrum produces a larger reduction in projected gradient
error. If the methods agree on the first $r_0$ directions and have
errors $\alpha>\beta$ on the remaining directions, then
\[
\mathcal G_{\rm base}-\mathcal G_{\rm deriv}
=(\alpha^2-\beta^2)\sum_{i=r_0+1}^r\lambda_i.
\]
This isolates the Fisher spectral tail. For a common gradient step size
$\eta$, the corresponding one-step squared update improvement is scaled
by $\eta^2$.

\begin{proposition}[Surrogate cross-coupling]
\label{prop:cross-coupling}
Let
$\varepsilon_{\rm nn,\perp}:=
\| (\widetilde{\boldsymbol J}_{\nn}-\widetilde{\boldsymbol J})
\boldsymbol Q\|_{\op}$ and
$\delta_r=\sqrt{\lambda_r}-\varepsilon_{\rm nn,Fisher}>0$. Then
\[
c_r\leq
\frac{\varepsilon_{\rm nn,\perp}}{\delta_r}
+\frac{\varepsilon_{\rm nn,Fisher}\sqrt{\lambda_{r+1}}}{\delta_r^2},
\qquad \lambda_{d_{\rm in}+1}:=0.
\]
\end{proposition}

\begin{proof}
Set $\boldsymbol A=\widetilde{\boldsymbol J}\boldsymbol V$,
$\boldsymbol B=\widetilde{\boldsymbol J}_{\nn}\boldsymbol V$, and
$\boldsymbol C=\widetilde{\boldsymbol J}\boldsymbol Q$. The Fisher
eigenbasis gives $\boldsymbol A^\top\boldsymbol C=0$ and
$\|\boldsymbol C\|_{\op}=\sqrt{\lambda_{r+1}}$. Therefore
\[
\begin{aligned}
\|\boldsymbol B^\dagger
\widetilde{\boldsymbol J}_{\nn}\boldsymbol Q\|_{\op}
&\leq
\|\boldsymbol B^\dagger
(\widetilde{\boldsymbol J}_{\nn}-\widetilde{\boldsymbol J})
\boldsymbol Q\|_{\op}
+\|\boldsymbol B^\dagger\boldsymbol C\|_{\op}\\
&\leq\frac{\varepsilon_{\rm nn,\perp}}{\delta_r}
+\frac{\varepsilon_{\rm nn,Fisher}\sqrt{\lambda_{r+1}}}{\delta_r^2},
\end{aligned}
\]
where the second term uses
$\boldsymbol B^\top\boldsymbol C
=(\boldsymbol B-\boldsymbol A)^\top\boldsymbol C$.
\end{proof}

If the retained space contains every observable direction,
$\lambda_{r+1}=0$ and the second cross-coupling term vanishes. These
spectral results describe gradient and stability mechanisms; parameter
recovery still also depends on forward, truncation, noise, complementary,
and optimization errors.

\section{From amortized training to local accuracy}
\label{app:training-transfer}

Let
$\widehat{\boldsymbol P}=\hat{\boldsymbol V}_m
\hat{\boldsymbol V}_m^\top$ and
$\boldsymbol P=\boldsymbol V\boldsymbol V^\top$, with $m=r$, and set
$\delta_V=\|\widehat{\boldsymbol P}-\boldsymbol P\|_{\op}$.
At the recovery point, suppose
\[
\|\Delta\boldsymbol J\hat{\boldsymbol V}_m\|_F\leq\varepsilon_D,
\qquad
\|\Delta\boldsymbol J\|_{\op}\leq\varepsilon_{\rm all},
\quad
\Delta\boldsymbol J
:=\boldsymbol J_{\mathcal F,\nn}-\boldsymbol J_{\mathcal F}.
\]
Then~\eqref{eq:training-to-local-derivative} holds.

\begin{proof}
Using $\boldsymbol P\boldsymbol V=\boldsymbol V$,
\[
\Delta\boldsymbol J\boldsymbol V
=\Delta\boldsymbol J\widehat{\boldsymbol P}\boldsymbol V
+\Delta\boldsymbol J(\boldsymbol P-\widehat{\boldsymbol P})
\boldsymbol V.
\]
The first term is bounded by
$\|\Delta\boldsymbol J\hat{\boldsymbol V}_m\|_F$, and the second by
$\varepsilon_{\rm all}\delta_V$. Left multiplication by
$\boldsymbol\Sigma_{\rm obs}^{-1/2}\mathcal R$ proves the result.
\end{proof}

The mismatch admits the diagnostic decomposition
\[
\|\widehat{\boldsymbol P}-\boldsymbol P(\boldsymbol a)\|_{\op}
\leq
\|\boldsymbol P(\boldsymbol a)-\bar{\boldsymbol P}\|_{\op}
+\|\bar{\boldsymbol P}-\boldsymbol P_M\|_{\op}
+\|\boldsymbol P_M-\widehat{\boldsymbol P}\|_{\op},
\]
where the terms correspond to amortization across inputs, Monte Carlo
estimation, and randomized eigensolver error. Spectral gaps convert matrix
perturbation bounds into projector bounds \citep{yu2015davis}. The FINO
loss controls an empirical average of $\varepsilon_D$ at labeled training
inputs, whereas recovery requires local control along the inverse
trajectory; this motivates the held-out derivative and alignment
diagnostics in Section~\ref{sec:experiments}.

{Here $\boldsymbol P_M$ denotes the exact leading projector of the finite-input, finite-probe Fisher estimate, and the last term measures numerical approximation of its eigenspace; it is zero for exact factorization. The Monte Carlo term therefore includes both input sampling and probing. Appendix~\ref{rev:app:fisher-estimation} quantifies their separate matrix-error contributions.\par}

{
\section{Finite Fisher-estimation budgets}
\label{rev:app:fisher-estimation}
For the estimator in Eq.~\eqref{eq:score-probe-estimator}, abbreviate
$H(a)=\widetilde J(a)^\top\widetilde J(a)$,
$\bar H=\E H(a)$, and $H_M=M^{-1}\sum_iH(a_i)$.
Assume independent inputs and independent standard Gaussian probes,
independent also of the inputs, with
$\E[(\operatorname{tr}H)^2]<\infty$.

\paragraph{Exact mean-square error.}
The finite-input, finite-probe estimate satisfies
\begin{equation}
\begin{aligned}
\E\|\widehat H-\bar H\|_F^2
&=\frac{A}{M}+\frac{B}{M\ell},\\
A&=\E\|H-\bar H\|_F^2,\qquad
B=\E[(\operatorname{tr}H)^2+\|H\|_F^2].
\end{aligned}
\label{rev:eq:fisher-mse}
\end{equation}
Indeed, conditionally on $a_i$,
$q_{ik}=\widetilde J(a_i)^\top z_{ik}$ is Gaussian with covariance
$H_i=H(a_i)$. Its fourth moments give
\[
\E_z\|q_{ik}q_{ik}^\top-H_i\|_F^2
=(\operatorname{tr}H_i)^2+\|H_i\|_F^2.
\]
Conditional independence and centering imply
\[
\E[\|\widehat H-H_M\|_F^2\mid a_1,\ldots,a_M]
=\frac1{M^2\ell}\sum_i[(\operatorname{tr}H_i)^2+\|H_i\|_F^2],
\]
and the expected cross term with $H_M-\bar H$ vanishes.
Since $\E\|H_M-\bar H\|_F^2=A/M$, the identity follows.
Probes sharing an input are generally dependent after marginalizing
that input; treating all $M\ell$ columns as independent population
samples would incorrectly discard $A/M$.

At fixed $M$, increasing $\ell$ converges in mean square to the empirical
input average $H_M$, leaving population error $A/M$.
At fixed $\ell\geq1$, increasing $M$ gives mean-square consistency for
$\bar H$. For a globally affine observed map, $A=0$.
At fixed total probe count $N=M\ell$, the error is $A/M+B/N$;
spreading probes across more inputs reduces its first term, but
input-solve costs and batching also affect runtime.

\paragraph{Transfer to subspace and energy accuracy.}
Let $\bar P_r$ and $\widehat P_r$ be exact leading rank-$r$ projectors,
$\epsilon=\|\widehat H-\bar H\|_{\op}$, and
$g=\lambda_r(\bar H)-\lambda_{r+1}(\bar H)>0$.
The Davis--Kahan and Weyl bounds give \citep{yu2015davis}
\begin{equation}
\|\widehat P_r-\bar P_r\|_{\op}
\leq\min\{1,2\epsilon/g\}.
\label{rev:eq:projector-bound}
\end{equation}
Markov's inequality yields
$\epsilon\leq\sqrt{(A/M+B/(M\ell))/\alpha}$
with probability at least $1-\alpha$, for $0<\alpha<1$.
Without a gap, variational optimality instead gives
\[
0\leq\operatorname{tr}[(\bar P_r-\widehat P_r)\bar H]
\leq\operatorname{tr}[(\bar P_r-\widehat P_r)(\bar H-\widehat H)]
\leq2r\epsilon.
\]
These bounds concern exact sampled eigenspaces; numerical factorization
error remains separate, as in Appendix~\ref{app:training-transfer}.
Neither matrix consistency nor energy capture guarantees monotone
reconstruction improvement, and increasing $M,\ell$ does not remove
the amortized-to-local mismatch already identified there.
\par}

{
\section{How derivative accuracy controls local nonlinear recovery}
\label{rev:app:nonlinear-stability}
The forward--derivative distinction extends beyond affine maps.
For nonlinear least-squares inversion, forward and derivative errors
remain separate sources of gradient error. Local curvature converts
this gradient error into a bound on the difference between surrogate
and simulator reconstructions. The result below makes this connection
explicit in the retained Fisher coordinates.

\paragraph{Local recovery bound.}
Fix orthonormal $V\in\R^{d\times r}$ and coordinates
$a=a_{\rm ref}+Vz$. Write $g(z),g_{\nn}(z)\in\R^p$ for the
simulator and surrogate noise-whitened observed maps, and $y_w$ for
whitened data. Define
$f(z)=\tfrac12\|g(z)-y_w\|_2^2$ and
$f_{\nn}(z)=\tfrac12\|g_{\nn}(z)-y_w\|_2^2$.
Let a convex neighborhood $K$ in these fixed coordinates contain
the simulator and surrogate estimates $z_{\rm sim},z_{\nn}$.
Consider unconstrained inversion or estimates interior to the feasible set.
Suppose $f$ is differentiable and $\mu$-strongly convex on $K$,
$\mu>0$, $\nabla f(z_{\rm sim})=0$, and
$\|\nabla f_{\nn}(z_{\nn})\|_2\leq\tau$.
At $z_{\nn}$, suppose
\[
\|g_{\nn}-g\|_2\leq\epsilon_f,\quad
\|Dg_{\nn}-Dg\|_{\op}\leq\epsilon_D,\quad
\|g-y_w\|_2\leq R,\quad \|Dg_{\nn}\|_{\op}\leq B.
\]
Then
\begin{equation}
\|a_{\nn}-a_{\rm sim}\|_2
=\|z_{\nn}-z_{\rm sim}\|_2
\leq\frac{R\epsilon_D+B\epsilon_f+\tau}{\mu}.
\label{rev:eq:nonlinear-stability}
\end{equation}
Here $R\epsilon_D$ is the residual-weighted derivative contribution,
$B\epsilon_f$ is the forward contribution, $\tau$ measures incomplete
optimization, and $\mu$ measures local stability. With $R,B$ bounded
and $\mu$ bounded away from zero, vanishing forward, derivative, and
optimization errors recover the simulator estimate in these coordinates.

\paragraph{Proof.}
At a common point, the exact nonlinear gradient identity is
\begin{equation}
\nabla f_{\nn}-\nabla f
=(Dg_{\nn}-Dg)^\top(g-y_w)
+(Dg_{\nn})^\top(g_{\nn}-g).
\label{rev:eq:common-state-gradient}
\end{equation}
Its norm at $z_{\nn}$ is at most $R\epsilon_D+B\epsilon_f$.
Strong convexity and stationarity give
$\mu\|z_{\nn}-z_{\rm sim}\|_2
\leq\|\nabla f(z_{\nn})\|_2$; the triangle inequality proves
Eq.~\eqref{rev:eq:nonlinear-stability}.

\paragraph{How Fisher information enters the nonlinear result.}
For twice differentiable $g$,
$\nabla^2 f=(Dg)^\top Dg+\sum_j(g-y_w)_j\nabla^2g_j$.
If, uniformly on $K$,
\[
(Dg)^\top Dg\succeq s^2I_r,\quad
\|g-y_w\|_2\leq R_K,\quad
\|D^2g[u,v]\|_2\leq\beta\|u\|_2\|v\|_2,
\]
and $s^2>\beta R_K$, one may take $\mu=s^2-\beta R_K$.
The retained Fisher curvature supplies a stability lower bound $s^2$,
while the nonlinear correction can reduce it by at most $\beta R_K$.
When $s^2>\beta R_K$, forward and derivative accuracy
control local reconstruction accuracy through
Eq.~\eqref{rev:eq:nonlinear-stability}. At fixed other bounds,
reducing derivative error tightens this recovery guarantee;
Eq.~\eqref{eq:training-to-local-derivative} connects this error to
FINO's supervision and subspace alignment.

\paragraph{Connection to the experiments.}
The common-state Navier--Stokes diagnostics in
Appendix~\ref{rev:app:ns-gradient-pilot} measure gradient accuracy for
the nonlinear simulator and isolate derivative action using a shared
residual. They evaluate the mechanism in
Eq.~\eqref{rev:eq:common-state-gradient}; the parameter-recovery bound
assumes the stated local curvature and common neighborhood.
\par}

\end{document}